\documentclass[10pt]{article}
\usepackage[preprint]{tmlr}

\usepackage{amsmath,amsfonts,bm}

\def\eqref#1{equation~\ref{#1}}

\def\1{\bm{1}}

\def\vh{{\bm{h}}}

\def\vw{{\bm{w}}}

\DeclareMathAlphabet{\mathsfit}{\encodingdefault}{\sfdefault}{m}{sl}
\SetMathAlphabet{\mathsfit}{bold}{\encodingdefault}{\sfdefault}{bx}{n}

\usepackage{hyperref}
\usepackage{url}
\usepackage{graphicx}
\usepackage{booktabs}
\usepackage{tikz}
\usetikzlibrary{positioning,arrows.meta,calc}
\usepackage{siunitx}

\newcommand{\lib}{\texttt{probehead}}

\title{Many Heads, One Pass: When Are Calibrated LLM Probes Worth Their Cost?}

\author{\begin{tabular}[t]{c}\name Vivek Singh\\ \addr Independent Researcher\end{tabular}\hspace{0.6in}
\begin{tabular}[t]{c}\name Weijia Chen\\ \addr Independent Researcher\end{tabular}}

\usepackage{timeslook}
\hypersetup{pdftitle={Many Heads, One Pass: When Are Calibrated LLM Probes Worth Their Cost?},pdfauthor={Vivek Singh, Weijia Chen}}

\begin{document}
\maketitle

\begin{abstract}
Many applications need several classification decisions about the same input. One natural approach is to run a frozen large language model (LLM) once and train a small classifier on its hidden states for each decision. It is unclear when this is worth the cost of running the LLM.

We study banks of calibrated linear probes, mainly on text, with small stress tests on images and video. We ask how accurate they are, how many labels they need and what they cost to run. How much a shared pass saves depends on whose quality must be protected. In exploratory experiments, stopping every probe at one shared layer cut estimated inference time by 38--48\% when the average validation area under the ROC curve (AUROC) was allowed to drop by at most 0.005. When every probe had to stay within that limit, the saving was only 0--16\%.

With 48 labelled records per probe, always using the same full-depth representation gave a higher average AUROC than our rule for choosing the layer and pooling on all three benchmarks we tested. This holds for samples that could be split for training, selection and calibration, and leaves out labels with too few usable samples. The fixed probe did not consistently beat zero-shot prompting. With full supervision, fine-tuned encoders reached a similar observed AUROC on two multi-label benchmarks at a much lower inference cost.
\end{abstract}

\section{Introduction}
\label{sec:intro}
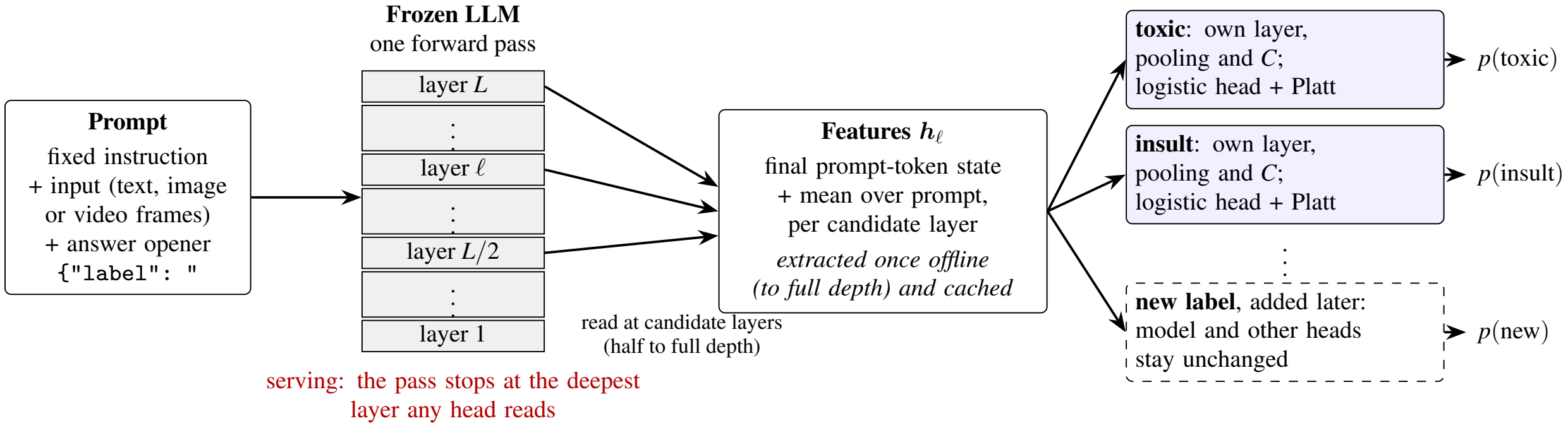
\begin{figure}[t]
\centering
\resizebox{\linewidth}{!}{\begin{tikzpicture}[
  font=\footnotesize, >=Stealth,
  box/.style={draw, rounded corners=2pt, align=center, inner sep=4pt},
  layer/.style={draw, fill=black!6, minimum width=2.1cm, minimum height=0.36cm, inner sep=0pt},
  head/.style={draw, rounded corners=2pt, fill=blue!6, align=left, text width=3.45cm, inner sep=3pt},
  arr/.style={->, thick}]

\node[box, text width=2.55cm] (in) at (0, 0) {\textbf{Prompt}\\[2pt] fixed instruction\\ + input (text, image\\ or video frames)\\ + answer opener\\ \texttt{\{"label": "}};

\foreach \i/\t in {0/layer 1, 1/{\vphantom{l}$\vdots$}, 2/{layer $L/2$}, 3/{\vphantom{l}$\vdots$}, 4/layer $\ell$, 5/{\vphantom{l}$\vdots$}, 6/layer $L$} {
  \node[layer] (L\i) at (3.75, -1.6 + 0.48*\i) {\t};
}
\node[above=1pt of L6, align=center] (llmlabel) {\textbf{Frozen LLM}\\ one forward pass};
\draw[arr] (in.east) -- (in.east -| L3.west);

\node[box, text width=3.5cm, right=2.0cm of L3] (feat) {\textbf{Features} $\vh_\ell$\\[2pt] final prompt-token state\\ + mean over prompt,\\ per candidate layer\\[2pt] \emph{extracted once offline}\\ \emph{(to full depth) and cached}};
\draw[arr] (L2.east) -- ([yshift=-8pt]feat.west);
\draw[arr] (L4.east) -- (feat.west);
\draw[arr] (L6.east) -- ([yshift=8pt]feat.west);
\node[align=center, font=\scriptsize, anchor=west] at ([xshift=0.3cm]L0.east) {read at candidate layers\\ (half to full depth)};

\node[head, right=0.9cm of feat, yshift=1.75cm] (h1) {\textbf{toxic}: own layer,\\ pooling and $C$;\\ logistic head + Platt};
\node[head, below=0.18cm of h1] (h2) {\textbf{insult}: own layer,\\ pooling and $C$;\\ logistic head + Platt};
\node[below=-0.05cm of h2] (hd) {$\vdots$};
\node[head, below=-0.05cm of hd, dashed, fill=white] (h3) {\textbf{new label}, added later:\\ model and other heads\\ stay unchanged};
\foreach \h in {h1, h2, h3} { \draw[arr] (feat.east) -- (\h.west); }

\foreach \h/\p in {h1/{$p(\text{toxic})$}, h2/{$p(\text{insult})$}, h3/{$p(\text{new})$}} {
  \node[right=0.25cm of \h] (o\h) {\p};
  \draw[arr] (\h.east) -- (o\h.west);
}

\node[below=0.1cm of L0, align=center, text width=5.2cm, red!70!black] {serving: the pass stops at the deepest\\ layer any head reads};
\end{tikzpicture}}
\caption{A probe bank. Offline, the frozen model reads each prompt once: candidate extraction runs to full depth, and the final prompt-token state (the answer-token state) and the mean over the prompt are cached at several candidate layers. Each label has its own logistic head on one layer and pooling, chosen on val, followed by Platt calibration fitted on calib. At inference time, all heads share a single forward pass that stops at the deepest layer required by any head, determining the backbone computation for the entire bank.}
\label{fig:pipeline}
\end{figure}

Many classification problems in practice share their inputs. A moderation system scores the same comment for toxicity, insults and identity attacks; a media library tags the same image or clip with many labels. Each label needs a probability that a product can threshold. Open-weight language and vision-language models already compute representations of every input they read, so a natural recipe is to run one frozen model once and attach a small calibrated head per label. We call the collection of heads that share one backbone pass a \emph{probe bank} (Figure~\ref{fig:pipeline}).

Reading labels off hidden states is not new \citep{alain2016probes,belinkov2022probing}: logistic regression on the hidden states of small LLMs is a strong few-shot classifier \citep{buckmann2024tensofshot}, intermediate layers often carry better features than the last one \citep{skean2025layerbylayer,jiao2024spin}, and probes on the serving model are used as inexpensive safety monitors \citep{cunningham2026ccpp,kramar2026gemini,mckenzie2025highstakes}. What is missing is a careful offline account of such probes as deployable classifiers, with separate data for each step, strong baselines, paired intervals over disjoint test folds and common failure modes.

This paper provides that account. Each head reads the hidden state at the final prompt token (the last token of a fixed answer opener; no answer is generated), the mean of the hidden states over the prompt tokens, or both. We fit an L2 logistic head per label, choose the layer and pooling on validation data with a bootstrap heuristic that prefers shallower layers, and calibrate on a separate split; within each fold, test records stay out of head fitting, selection and calibration. The protocol, with one job per split, is released as an open library (\lib). We ask three questions about banks used as \emph{standalone} classifiers, which pay for their own backbone pass. Applications that already run the same forward pass could reuse its hidden states; we did not evaluate this setting. \textbf{Q1}, choosing a classifier: how do probe banks compare with lexical models, sentence embeddings, prompting and fine-tuning, in ranking and in the quality of their probabilities, under full and limited supervision (Sections~\ref{sec:main}, \ref{sec:e3} and~\ref{sec:budget})? \textbf{Q2}, choosing the representation: when does selecting the layer and pooling on validation data improve on a fixed choice, and when does it hurt (Section~\ref{sec:failures})? \textbf{Q3}, choosing the depth: how much time can stopping the shared pass save when the quality limit applies to the average label or to every label (Section~\ref{sec:cost})? The main benchmark pools five text datasets into 11 labels, each evaluated on its own source; on GoEmotions and ECtHR (European Court of Human Rights; legal case facts) every record carries every label. Irony, image and video tasks test the selection procedure further.

\paragraph{Contributions.} Every component of the method is established (prompted hidden-state features, logistic heads, Platt scaling), and we do not claim that probing itself is new. The contribution is a controlled comparison and three findings, summarised as a checklist in Section~\ref{sec:checklist}. Table~\ref{tab:design} gives the evidence level of each analysis.
\begin{itemize}\setlength{\itemsep}{1pt}\setlength{\parskip}{0pt}
  \item \textbf{With plenty of labels, a shared fine-tuned encoder is a much faster standalone alternative; with few labels, a probe bank is competitive.} With full supervision the bank beats TF-IDF and zero-shot prompting on the main benchmark but not, significantly, bge-large embeddings or per-source encoders (primary comparisons); LoRA fine-tuning of the backbone \citep{hu2022lora} scores higher there and on GoEmotions (exploratory). Where every record carries every label, one encoder comes close to the bank at 5\% to 7\% of its batched time (exploratory). With 48 labelled records per label, a probe fixed at full depth on Qwen3-4B leads bge-large, also on two new datasets (planned replication), but not consistently zero-shot prompting; on Granite 2B it only matches bge-large (exploratory).
  \item \textbf{Automatic selection of the layer and pooling did not pay off with our rule on Qwen3-4B, and hurt when validation scores tied.} It gave no significant AUROC gain on four text benchmarks and lost to the fixed probe on a saturated video subset and at 48 labels per head, where averages exclude invalid draws and labels with insufficient coverage (replicated on the new data and, exploratory, on two Granite models). The defaults of the selector matter: preferring deep layers on ties recovers most of the loss, and cross-validating the layer nearly all of it (exploratory).
  \item \textbf{How much a shared pass can save depends on whether every label must be protected.} A bank runs to its deepest head, so with our selection rule a layer per head saved no backbone compute on three multi-head benchmarks. One shared depth saves much more time when the quality limit applies to the mean over heads than when it applies to every head, but then, on Qwen3-4B, more labels lose AUROC than we would expect from test-sample noise with the fitted heads held fixed. Validation noise makes the stricter rule hard to pass, and fixed intermediate layers lie between the two (exploratory). These savings compare rules applied to validation data; neither rule guarantees quality on new data.
\end{itemize}

\section{Related work}
\label{sec:related}
\paragraph{Probing classifiers.} Linear probes were introduced to study what intermediate layers represent \citep{alain2016probes}; \citet{belinkov2022probing} reviews their pitfalls. \citet{buckmann2024tensofshot} show that logistic regression on the hidden states of small LLMs gives strong ``tens-of-shot'' classifiers and that a task prompt helps, and PromptEOL \citep{jiang2023prompteol} shows that a prompt turns the last token's hidden state into a sentence embedding. Linear probes also work on the first-token logits of vision-language models \citep{zhao2024firsttoknow} and on a linearised decoder \citep{desenneville2026decoder}. PING \citep{berkowitz2025probing} learns calibrated predictions from frozen LLM states. We fit a separate Platt map per label and study the cost of serving all labels together.

\paragraph{Intermediate layers.} Intermediate layers often outperform the last layer on embedding tasks \citep{skean2025layerbylayer}, and SPIN \citep{jiao2024spin} combines sparsified neurons from several layers for text classification. \citet{meyoyan2026bertology} learn probes over all tokens and layers of one generation pass. We compare selecting a layer and pooling per head with fixed ones, and measure what this does to the cost of the whole bank.

\paragraph{Early exit and truncation.} Early-exit classifiers stop at a different layer for each input \citep{xin-etal-2020-deebert,zhou2020bert,schuster2022confident}, and pretrained encoders can lose their top layers with little loss on many tasks \citep{sajjad2023effect}. \citet{jazbec2024fast} calibrate input-dependent exit thresholds to control predictive risk. We choose one depth for all inputs using validation AUROC, averaged over labels or checked per label. This heuristic provides no statistical risk guarantee.

\paragraph{LLM states versus fine-tuned encoders.} \citet{zhang2025bertlike} compare LLM internal-state methods with BERT-like encoders, and \citet{yousefiramandi2025causal} fine-tune a last-token head with LoRA. We compare frozen probes with fine-tuned ModernBERT-base \citep{warner2024modernbert} and, in exploratory experiments, with LoRA fine-tuning of the same LLM, on the same splits.

\paragraph{Probes as monitors.} Probes on the serving model are used as inexpensive safety classifiers \citep{anthropic2025cheapmonitors,cunningham2026ccpp,kramar2026gemini,mckenzie2025highstakes,hu2024muli,jiao2026siren}, or with a training-free nearest-neighbour rule \citep{abdelfattah2026knnguard}; \citet{shu2026streaming} use hidden-state probes for streaming moderation of model outputs, and linear probes detect machine-generated text with fewer labels than supervised detectors \citep{quaremba2026mgt}. Most of these studies target safety labels; we study general labels on open models.

\section{Method and protocol}
\label{sec:method}

\paragraph{Read-out.} A frozen chat model receives a fixed instruction, the input (text, an image, or sampled video frames) and the start of an assistant answer, the \emph{answer opener} \texttt{\{"label": "}. For an illustrative SMS the model sees the following (\texttt{[user]} and \texttt{[assistant]} stand for the chat template's role markers):

\medskip
\noindent\fbox{\parbox{\dimexpr\linewidth-2\fboxsep-2\fboxrule\relax}{\small\ttfamily
[user]\\
Read the following text and classify it.\\[\baselineskip]
Text:\\
Congratulations! You have won a free holiday. Text CLAIM now to collect your prize.\\[0.5ex]
[assistant]\\
\{"label": "}}

\medskip

The instruction names no label (with full supervision, other wordings changed the Fixed probe's mean AUROC on the main benchmark by about 0.007 or less; Appendix~\ref{app:prompt}), and no answer is generated: one forward pass over this prompt serves every head. The probe feature $\vh_\ell$ is the raw residual-stream state after decoder layer $\ell$, before the model's final normalisation. We call the state at the final prompt token, the last token of the opener, the \emph{answer-token state}; it would predict the first answer token. For a prompt asking for YES or NO, the model's YES-minus-NO logit gap is linear in the final normalised state at this position, which motivates a linear head (Appendix~\ref{app:readout}).

\paragraph{Pooling.} Each head reads the answer-token state (\emph{last}), the mean over prompt tokens (\emph{mean}), or their concatenation (\emph{last+mean}). Last and mean are extracted for all candidate layers in one full-depth forward pass. Candidate layers are six depths from half to full depth. The answer-token state is one of the three options, not the whole read-out: on the main text benchmark, mean pooling was chosen for 20 of the 55 heads (11 heads $\times$ 5 folds).

\begin{table}[b]
\centering
\caption{Probe variants. Every variant fits one logistic head per label on train and Platt calibration on calib; they differ only in what is fixed in advance and what is chosen on val. $C$ (inverse regularisation strength) is chosen per head in every variant. Chosen and Layer-only pick each head's layer with the per-head bootstrap bound; Shared layer instead takes the shallowest layer whose mean val AUROC over the heads is at most 0.005 below that of full depth.}
\label{tab:variants}
\small
\begin{tabular}{llll}
\toprule
Variant & Layer & Pooling & What val chooses \\
\midrule
Fixed & full depth & last+mean & $C$ only \\
Chosen & per head & per head & $C$, layer and pooling \\
Layer-only & per head & last+mean & $C$ and layer (ablation; exploratory) \\
Shared layer & one for the whole bank & last+mean & per-head $C$; one layer for the bank (exploratory) \\
\bottomrule
\end{tabular}
\end{table}

Table~\ref{tab:variants} names the probe variants. We report the Chosen and the Fixed probe on every dataset of the main evaluation. The Shared layer probe, also called the shared depth cap, was tested on the main benchmark, GoEmotions and ECtHR (Section~\ref{sec:cost}).

\paragraph{Heads.} Each label gets an L2-regularised logistic regression on standardised features, with the inverse regularisation $C \in \{10^{-5}, \dots, 10\}$ chosen by validation AUROC. Exact ties go to the smallest (most strongly regularised) $C$.

\paragraph{Splits.} Each split has one job: \emph{train} fits the heads, \emph{val} chooses $C$, layer and pooling, \emph{calib} fits calibration and the decision threshold, and \emph{test} is used only for reporting: once the label set is defined, no test label enters head fitting, selection or calibration. Validation AUROC is computed on the raw head logits; test AUROC on the calibrated probabilities. An increasing calibration map preserves the ranking in exact arithmetic, except when calibration falls back to a constant (Appendix~\ref{app:platt}); numerical saturation can still create ties.

\paragraph{Layer selection.} For each pooling, we compute $\Delta$AUROC as the validation AUROC of each candidate layer minus that of the full-depth layer under the same pooling. We select the shallowest layer whose paired 95\% bootstrap confidence interval has a lower bound of at least $-0.005$. Across poolings, the highest val AUROC (rounded to $10^{-4}$) wins, then the shallower layer, then the order last, mean, last+mean (details in Appendix~\ref{app:selection}). The rule is a validation heuristic, not a statistical guarantee: $C$, layer and pooling are all chosen on the same val labels, and the per-candidate bootstrap bounds are not adjusted for that selection. The bootstrap also resamples individual records, not groups, so wherever a split holds grouped records (near-duplicate texts, GoEmotions threads, video clips from one group) its intervals ignore within-group dependence; for video, where groups are large, they are likely too narrow.

\paragraph{Calibration and thresholds.} Platt scaling \citep{platt1999} fits a logistic map from head logits to probabilities on calib, with only a slope and an intercept. The head's own probabilities come from a regularised fit on its training labels and need not match observed frequencies; Platt scaling estimates a calibration mapping using held-out labels (details and fallbacks in Appendix~\ref{app:platt}). The decision threshold maximises F1 on calib (other rules, such as a target precision, are supported). Both inherit the calib split's label prevalence; the expected calibration error (ECE) and F1 we report are measured on test, at its prevalence.

\paragraph{Study design.} The evaluation was iterative: several comparisons, including every comparison between the Chosen and the Fixed probe except the planned replication on two new datasets, were added after earlier results on the same or overlapping records. Appendix~\ref{app:history} describes how the study developed and gives the reporting category of each analysis (Table~\ref{tab:design}).

\section{Experimental setup}
\label{sec:setup}
\paragraph{Text: main benchmark.} 11 binary labels from five public datasets (Table~\ref{tab:labels} in Appendix~\ref{app:labels}), 8,960 records after removing exact duplicates: SMS Spam \citep{almeida2011sms} (1,462 messages; \texttt{sms\_spam}), Enron spam \citep{metsis2006enron} (1,499 emails; \texttt{email\_spam}), Civil Comments \citep{borkan2019civil} (2,999 comments sampled to be balanced on toxicity; \texttt{toxic}, \texttt{insult}, \texttt{obscene}, \texttt{identity\_attack}), SST-2 \citep{socher2013sst} (1,500 sentences; \texttt{positive}) and AG News \citep{zhang2015agnews} (1,500 articles; four one-vs-rest topics). It is a collection of binary tasks, each evaluated on its own source dataset, not a jointly annotated 11-label corpus: heads share labelled examples only within Civil Comments and within AG News. Inputs to the probed model and to the fine-tuned encoder are truncated to 256 tokens.

\paragraph{Text: three further datasets.} GoEmotions \citep{demszky2020goemotions}: 6,000 Reddit comments sampled at random from all official splits, one head for each of the 18 labels (including \emph{neutral}) with at least 2\% prevalence in the whole sample, so the label set depends on the sample (all labels: Appendix~\ref{app:labels}; the same holds for ECtHR). ECtHR task A from LexGLUE \citep{chalkidis2021ecthr,chalkidis2022lexglue} predicts from a case's facts which articles of the European Convention on Human Rights the court found violated; we use 3,000 case-fact descriptions sampled from all official splits, one head per Convention article with at least 2\% prevalence (seven articles) and one for any violation. The descriptions have a median of 1,043 words, so the 2,048-token limit we use for the probed model and the encoder cuts many of them. TweetEval irony \citep{barbieri2020tweeteval,vanhee2018irony}: all 4,601 tweets, one head. TREC question types \citep{li-roth-2002-learning} and TweetEval emotion \citep{mohammad-etal-2018-semeval} serve only to test the small-budget results on new data (Section~\ref{sec:budget}).

\paragraph{Images and video.} Two small vision sets serve only as stress tests of the selection procedure: 3,000 CIFAR-10 images \citep{krizhevsky2009cifar} with 11 heads, and a public 10-action subset of UCF101 \citep{soomro2012ucf101} (405 clips, ten heads; details in Appendix~\ref{app:vision}).

\paragraph{Models.} Text: Qwen3-4B-Instruct-2507 \citep{yang2025qwen3} for every text dataset, and IBM Granite 3.3 Instruct at 2B and 8B \citep{granite2025v33,granite2025v33b2}, a matched pair from one release, for the main benchmark. Vision: Qwen3-VL-2B-Instruct \citep{bai2025qwen3vl}. These models run in fp16 on NVIDIA T4 GPUs, the 8B model on two. Appendix~\ref{app:qwen4} repeats three text datasets with a larger backbone, Qwen4-35B-A3B \citep{qwen2026qwen4}.

\paragraph{Folds.} In the main evaluation, each dataset is split into five folds whose test sets are disjoint and together cover the data. Records are first grouped so that a group never straddles two splits: near-duplicate texts (found approximately, by MinHash), GoEmotions comments from one Reddit thread, and UCF101 clips from one source group. Groups are dealt by a hash of their identifier to the five test folds, and the remaining groups of each fold are divided among train, val and calib, about 70\%, 15\% and 15\% of the non-test records. On the main text benchmark each fold has about 5,000 train, 1,080 val, 1,080 calib and 1,790 test records. Appendix~\ref{app:folds} gives the grouping thresholds and video split sizes and describes the released fold-audit script.

\paragraph{Baselines.} In the five-fold comparisons, probes and baselines follow the same split specification (Appendix~\ref{app:compute} gives the audit and its limits for the encoder). Each method except ICL fits its own Platt calibration map and F1-maximising threshold per label on the calibration split. They are complete pipelines under the stated recipes, with different validation choices and input lengths (Table~\ref{tab:search} in Appendix~\ref{app:search}); the comparisons are between pipelines, not a controlled test of representation quality.
\emph{TF-IDF} reads the whole input, as \emph{basic} (word 1--2-grams) or \emph{tuned} (word 1--2-grams and character 2--5-grams, with $C$ and class weighting chosen jointly on val). \emph{Sentence embeddings}: frozen bge-large-en-v1.5 \citep{xiao2023bge} (512 tokens) with the same logistic head, $C$ grid and calibration as the probes. \emph{Fine-tuned encoder}: ModernBERT-base \citep{warner2024modernbert}, as one model per label (\emph{per label}, 11 models on the main benchmark), one multi-task model per source dataset (\emph{per source}, five models), or (main benchmark) one model shared by all five sources (\emph{joint}, one model), trained with one fixed full-supervision recipe and the best epoch chosen on val AUROC. On the further datasets we ran the multi-task model (GoEmotions, ECtHR) or the per-label model (irony). \emph{CLIP probe} for images and video: frozen CLIP ViT-L/14 embeddings \citep{radford2021clip}, averaged over frames for video, with the same head. \emph{Calibrated zero-shot prompting} of the same model asks one YES/NO question per label (Appendix~\ref{app:prompts}), scored by the logit gap between the two answer tokens; on GoEmotions only the eight most frequent labels have questions, and ECtHR has none. We evaluate \emph{in-context learning} (ICL) by AUROC only, on fold 0 for four main-benchmark labels, with 8 or 32 demonstrations. We also fine-tuned Qwen3-4B itself with LoRA \citep{hu2022lora} (exploratory), as one model for all labels of the main benchmark, of GoEmotions and of irony, and as one model per label at small budgets. Appendices~\ref{app:baselines} and~\ref{app:lora} give the recipes.

\paragraph{Metrics and intervals.} For the main comparisons we compute, per head, AUROC, PR-AUC (average precision), F1 at the calibrated threshold, ECE and Brier score (log-loss is in the result files). ECE uses ten equal-width bins \citep{guo2017calibration}. Within a fold, metrics are averaged over heads; top-1 is a bank-level statistic. Tables give means over the five folds, with sample standard deviations where shown. Paired differences between methods are fold-level differences with Nadeau--Bengio corrected 95\% intervals \citep{nadeau2003inference}, an approximation to the dependence that overlapping training sets induce, not an exact coverage guarantee; borderline secondary results depend on its denominator (formula and sensitivity in Appendix~\ref{app:robust}). The intervals are not adjusted for multiplicity. Our primary comparisons, a reporting family and not a preregistered one, are the four main-benchmark AUROC contrasts of the Chosen probe against the tuned TF-IDF, zero-shot prompting, bge-large and the per-source encoder; among the method comparisons only these get Holm-adjusted $p$-values (the prompt ablation has its own, Appendix~\ref{app:prompt}). Comparisons involving the Fixed probe, the joint encoder or LoRA and all video results are exploratory (Table~\ref{tab:design} in Appendix~\ref{app:history}), except for the planned replication of the Fixed probe against the Chosen probe and bge-large at 48 labels on TREC and TweetEval emotion. Because the mean over the 11 main-benchmark labels gives Civil Comments and AG News eight of the eleven weights, we also report a macro average over the five source datasets.

\paragraph{Timing.} We timed Qwen3-4B, ModernBERT-base and bge-large-en-v1.5 in fp16 on one otherwise idle T4, on three random samples of 512 main-benchmark texts with the benchmark's source mix. We report \emph{backbone time}: batch-amortised wall time of tokenisation, transfer to the GPU and the forward pass (for the probe also the copy of the features to the CPU), not request latency or the serving of a whole bank. Separately, we timed trained systems end to end, in batches and one record at a time. Costs use an illustrative \$0.35 per T4 GPU-hour (Appendix~\ref{app:baselines}).

\section{Results}
\label{sec:results}
Unless noted, results are five-fold means with corrected, unadjusted 95\% intervals (Section~\ref{sec:setup}; probes in Table~\ref{tab:variants}).

\subsection{Q1: the main text benchmark with full supervision}
\label{sec:main}
Table~\ref{tab:text} gives the 11-label benchmark. The Chosen probe on frozen Qwen3-4B states reaches a mean test AUROC of $0.945 \pm 0.006$. It is ahead of the tuned TF-IDF by 0.042 [0.020, 0.065] and of calibrated zero-shot prompting of the same model by 0.061 [0.047, 0.074] (Holm-adjusted $p = 0.019$ for tuned TF-IDF, $0.001$ for zero-shot). Against sentence embeddings with the same head (bge-large-en-v1.5) the probe's advantage is 0.009 [$-$0.005, 0.024]; against a fine-tuned ModernBERT-base it is $-$0.003 [$-$0.019, 0.012] for one model per label (11 models) and $-$0.005 [$-$0.018, 0.007] for one multi-task model per source (5 models). These three differences are not significant, but the intervals do not establish equivalence. The ModernBERT variants have the higher observed PR-AUC and F1 (intervals in Appendix~\ref{app:robust}). Among the frozen probes and ModernBERT variants, the joint encoder has the highest label-mean AUROC, 0.955: it is ahead of the Chosen probe by 0.010 [$-$0.001, 0.020] and of the Fixed probe by 0.010 [0.008, 0.013] (unadjusted). That lead depends on the weighting: without the rare label \texttt{obscene} it shrinks to 0.001 over the Chosen probe, and with equal weight per source dataset the order reverses. The encoders' observed AUROC leads come from Civil Comments (Appendix~\ref{app:robust}).

\paragraph{Fine-tuning the probed model.} A later comparison (exploratory) fine-tunes Qwen3-4B: LoRA adapters and one linear output per label at the same answer-token position, trained as one model for all 11 labels on the same prompts and folds (Appendix~\ref{app:lora}). It reached 0.971, ahead of the Chosen probe by 0.026 [0.014, 0.038], of the Fixed probe by 0.027 [0.016, 0.037] and of the joint encoder by 0.016 [0.006, 0.027]. In follow-up runs whose questions were fixed beforehand, the advantage held with a second seed and on GoEmotions ($+$0.032 [0.025, 0.038]) but not on irony ($+$0.014 [$-$0.001, 0.029]), and at 48 labelled records per head the Fixed probe was ahead of per-label LoRA (0.921 against 0.912).

\begin{table}[!h]
\centering
\caption{Main text benchmark, 11 heads, Qwen3-4B-Instruct-2507: mean $\pm$ standard deviation over five disjoint test folds of the mean over heads. $\Delta$: method minus the Chosen probe (Table~\ref{tab:variants}), AUROC, with a Nadeau--Bengio corrected 95\% interval.}
\label{tab:text}
\small\setlength{\tabcolsep}{3.5pt}
\begin{tabular}{lcccccc}
\toprule
Method & AUROC & PR-AUC & F1 & ECE $\downarrow$ & Brier $\downarrow$ & $\Delta$ AUROC \\
\midrule
Probe, Chosen & $0.945 \pm 0.006$ & 0.836 & 0.789 & 0.031 & 0.055 & -- \\
Probe, Fixed & $0.944 \pm 0.006$ & 0.839 & 0.794 & 0.031 & 0.054 & $-0.001$ [$-0.012$, $0.011$] \\
ModernBERT, per label (11 models) & $0.948 \pm 0.008$ & 0.858 & 0.807 & 0.033 & 0.055 & $+0.003$ [$-0.012$, $0.019$] \\
ModernBERT, per source (5 models) & $0.950 \pm 0.008$ & 0.860 & 0.810 & 0.034 & 0.055 & $+0.005$ [$-0.007$, $0.018$] \\
ModernBERT, joint (1 model) & $0.955 \pm 0.007$ & 0.864 & 0.805 & 0.033 & 0.054 & $+0.010$ [$-0.001$, $0.020$] \\
Qwen3-4B + LoRA (1 model) & $0.971 \pm 0.003$ & 0.898 & 0.843 & 0.031 & 0.041 & $+0.026$ [$0.014$, $0.038$] \\
bge-large + head & $0.936 \pm 0.006$ & 0.821 & 0.771 & 0.034 & 0.058 & $-0.009$ [$-0.024$, $0.005$] \\
TF-IDF, tuned & $0.903 \pm 0.011$ & 0.799 & 0.739 & 0.038 & 0.082 & $-0.042$ [$-0.065$, $-0.020$] \\
TF-IDF, basic & $0.882 \pm 0.011$ & 0.766 & 0.716 & 0.040 & 0.090 & $-0.063$ [$-0.085$, $-0.040$] \\
Zero-shot, calibrated & $0.884 \pm 0.004$ & 0.733 & 0.696 & 0.042 & 0.085 & $-0.061$ [$-0.074$, $-0.047$] \\
\bottomrule
\end{tabular}
\end{table}

\paragraph{Heads on other sources.}
\label{sec:crosssource}
On the test records of the other four sources, whose labels for it are unknown, a head fires (predicts positive) on 23\% on average, and \texttt{email\_spam} on 71\% of non-Enron texts; the other methods behave alike (Appendix~\ref{app:robust}). A bank's precision on a mixed stream needs labelled samples of that stream.

\paragraph{Other backbones.} On IBM Granite 3.3 the main benchmark keeps the ordering of probe, tuned TF-IDF and zero-shot prompting (Appendix~\ref{sec:size}), and a Chosen probe on the much larger Qwen4-35B-A3B also had a lower observed mean than the joint encoder (exploratory; Appendix~\ref{app:qwen4}).

\subsection{Q1: three further text datasets}
\label{sec:e3}
Table~\ref{tab:e3} gives the results on GoEmotions, ECtHR and irony. On GoEmotions, with 18 heads on one input, the Chosen probe and the multi-task encoder show no significant AUROC difference ($+$0.003 [$-$0.010, 0.016] in the probe's favour). The Chosen probe is ahead of the embeddings by 0.021 [0.013, 0.028] and of the tuned TF-IDF by 0.060 [0.039, 0.082]; on the eight labels with zero-shot questions it is ahead of zero-shot prompting by 0.095 [0.079, 0.111]. On irony the Chosen probe has the highest mean AUROC in the table; it is ahead of the embeddings by 0.090 [0.067, 0.113] and of the tuned TF-IDF by 0.122 [0.097, 0.147], and its AUROC advantage over the fine-tuned encoder, 0.0225 [$-$0.0027, 0.0477], is positive in all five folds but not significant, while its PR-AUC advantage, 0.025 [0.006, 0.045], excludes zero. ECtHR is the one benchmark where the tuned TF-IDF is ahead of the Chosen probe, by 0.011 [0.006, 0.016]. It is not significantly ahead of the Fixed probe (0.004 [$-$0.006, 0.014]), nor of the Chosen probe when refitted on the 2,048 tokens that the probe reads (exploratory; 0.004 [$-$0.004, 0.012]). Appendix~\ref{app:safety} compares the Chosen probe with a guard model on three safety datasets.

\begin{table}[!h]
\centering
\caption{Three further text datasets, Qwen3-4B-Instruct-2507: mean test AUROC over heads, mean $\pm$ standard deviation over five folds. Zero-shot on GoEmotions covers its 8 most frequent labels only (the Chosen probe on the same 8 labels: 0.902); ECtHR has no zero-shot questions. ModernBERT is multi-task on GoEmotions and ECtHR and per label on irony.}
\label{tab:e3}
\small
\begin{tabular}{lccc}
\toprule
Method & GoEmotions (18 heads) & ECtHR (8 heads) & Irony (1 head) \\
\midrule
Probe, Chosen & $0.888 \pm 0.003$ & $0.924 \pm 0.006$ & $0.853 \pm 0.007$ \\
Probe, Fixed & $0.888 \pm 0.004$ & $0.931 \pm 0.008$ & $0.842 \pm 0.010$ \\
ModernBERT, fine-tuned & $0.885 \pm 0.007$ & $0.927 \pm 0.005$ & $0.830 \pm 0.017$ \\
bge-large + head & $0.867 \pm 0.004$ & $0.892 \pm 0.008$ & $0.763 \pm 0.016$ \\
TF-IDF, tuned & $0.827 \pm 0.010$ & $0.935 \pm 0.007$ & $0.731 \pm 0.016$ \\
TF-IDF, basic & $0.798 \pm 0.010$ & $0.935 \pm 0.007$ & $0.706 \pm 0.020$ \\
Zero-shot, calibrated & $0.807 \pm 0.004$ & -- & $0.699 \pm 0.013$ \\
\bottomrule
\end{tabular}
\end{table}

\paragraph{What calibration adds.} Under full supervision, Platt scaling adds little to the Fixed probe (Table~\ref{tab:calib_main}, exploratory). The observed Brier score and log-loss improve most on the main benchmark, but the only interval that excludes zero is that of log-loss on GoEmotions.

\begin{table}[!h]
\centering
\caption{The Fixed probe with full supervision, raw and after Platt scaling: means over heads and five folds, corrected 95\% intervals of the difference (exploratory). Negative differences favour Platt scaling.}
\label{tab:calib_main}
\footnotesize\setlength{\tabcolsep}{4pt}
\begin{tabular}{lcccccc}
\toprule
 & \multicolumn{3}{c}{Brier $\downarrow$} & \multicolumn{3}{c}{Log-loss $\downarrow$} \\
\cmidrule(lr){2-4}\cmidrule(lr){5-7}
Dataset & Raw & Platt & Platt $-$ raw & Raw & Platt & Platt $-$ raw \\
\midrule
Main (11 heads) & 0.0571 & 0.0537 & $-0.0034$ [$-0.0092$, $+0.0023$] & 0.2010 & 0.1821 & $-0.0189$ [$-0.0467$, $+0.0089$] \\
GoEmotions (18) & 0.0381 & 0.0379 & $-0.0002$ [$-0.0004$, $+0.0001$] & 0.1394 & 0.1363 & $-0.0031$ [$-0.0056$, $-0.0005$] \\
ECtHR (8) & 0.0564 & 0.0565 & $+0.0001$ [$-0.0009$, $+0.0011$] & 0.1955 & 0.1920 & $-0.0034$ [$-0.0089$, $+0.0020$] \\
Irony (1) & 0.1616 & 0.1620 & $+0.0004$ [$-0.0005$, $+0.0013$] & 0.4884 & 0.4897 & $+0.0013$ [$-0.0018$, $+0.0045$] \\
\bottomrule
\end{tabular}
\end{table}

\subsection{Q1: small label budgets}
\label{sec:budget}
\begin{figure}[!h]
\centering
\includegraphics[width=0.86\linewidth]{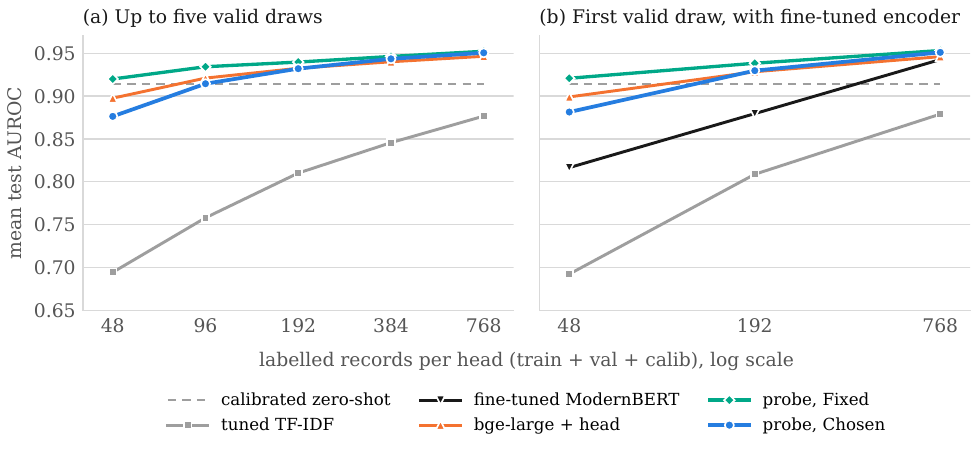}
\caption{Mean test AUROC over the nine main-benchmark labels with at least one valid draw at every budget in every fold (\texttt{obscene} and \texttt{identity\_attack} are left out; Appendix~\ref{app:draws}) by the labelled records per head, counting train, val and calib (log scale). A draw is valid when train, val and calib each contain both classes; the curves cover valid draws only (all attempted draws: Table~\ref{tab:lowbudget}b). (a)~Up to five valid draws per label, budget and fold, averaged over draws, then labels, then folds. (b)~The first valid draw per label and fold, adding a ModernBERT-base fine-tuned per label (a shared encoder was not tested). Zero-shot uses only the calib share.}
\label{fig:budget}
\end{figure}

In each fold and for each budget $B$, we draw $B$ labelled records from a head's own source outside the test fold, in whole near-duplicate groups, and split them about 60:20:20 into train, val and calib, so a budget counts every labelled record of a draw. Test is the fold's full test set. Invalid draws (Figure~\ref{fig:budget}) are skipped and their labels not counted, so the results are conditional on samples that can be split three ways. At 48 labels a quarter of the draws over all 11 labels were unusable (45 of 50 for the two rarest), but few for zero-shot prompting, which needs no train or val records. If unusable draws counted as chance, it would lead every probe on both benchmarks (Table~\ref{tab:lowbudget}b). The comparisons below use the nine labels of Figure~\ref{fig:budget} (202 of 225 draws valid).

\begin{table}[!ht]
\centering
\caption{The 48-label results at a glance (exploratory, except Chosen against Fixed on the new datasets). (a)~Test AUROC on usable draws of nine main-benchmark and eight new-data labels (in brackets: minus the Fixed probe). (b)~Usable draws, and AUROC over all attempted draws and labels if an unusable draw counts as chance (0.5; a scenario, not an estimate). Details: Tables~\ref{tab:budget_ties}, \ref{tab:budget_fixed_layer} and~\ref{tab:budget_alloc}.}
\label{tab:lowbudget}
\footnotesize\setlength{\tabcolsep}{3pt}
\begin{tabular}[t]{@{}lcc@{}}
\toprule
(a) Selection & Main & New \\
\midrule
Fixed (no selection) & 0.920 & 0.852 \\
Cross-validated layer & 0.914 ($-$0.006) & 0.851 ($-$0.002) \\
Highest val, ties deepest & 0.907 ($-$0.013) & 0.846 ($-$0.006) \\
Chosen (our rule) & 0.876 ($-$0.044) & 0.822 ($-$0.030) \\
\bottomrule
\end{tabular}\hfill
\begin{tabular}[t]{@{}lcccc@{}}
\toprule
(b) All attempted draws & \multicolumn{2}{c}{Main (of 275)} & \multicolumn{2}{c}{New (of 225)} \\
\midrule
Fixed, random split & 207 & 0.807 & 181 & 0.777 \\
Fixed, class-aware split & 230 & 0.841 & 218 & 0.822 \\
Fixed, all records reused & 220 & 0.839 & 208 & 0.854 \\
Zero-shot, all calibrate & 271 & 0.882 & 225 & 0.876 \\
\bottomrule
\end{tabular}
\end{table}

\paragraph{Budget curves (up to five valid draws).} With 48 labelled records per head the Fixed probe reaches 0.920 and calibrated zero-shot prompting 0.914; the Fixed probe is ahead in four of five folds at 48 and in all five from 96 on. It leads the embeddings and the Chosen probe in all five folds at every budget: at 48 labels, the former (0.898) by 0.022 (0.014 to 0.031 over folds) and the latter (0.876) by 0.044 (0.031 to 0.056). Draws in different folds share records, so we give ranges and no interval. Both leads stay positive when any one source or label is left out (Table~\ref{tab:budget_stability}), though the embeddings are ahead by 0.065 on the SST-2 label \texttt{positive}.

\paragraph{Two new datasets.} We repeated the comparison on text the study had not used, TREC question types and TweetEval emotion (Table~\ref{tab:budget_new}, Appendix~\ref{app:draws}). Before seeing any score we specified that a lead counts as replicated if it averages at least 0.01 AUROC at 48 labels and is positive in all five folds and on both datasets, a descriptive criterion and not a significance test. Over the eight usable labels the Fixed probe (0.852) meets it against the Chosen probe (by 0.030) and the embeddings (by 0.026). Calibrated zero-shot prompting (0.887), however, is ahead of the Fixed probe, by 0.035 and in all five folds. At 192 labels the Fixed probe leads it by 0.033, mostly on TREC, and its lead over the Chosen probe shrinks to 0.002.

\paragraph{Calibration depends on how the labels are spent (exploratory).} At 48 labels, with 7 to 9 calib records, every method of the budget curves is poorly calibrated, with an ECE of 0.134 to 0.151 (Table~\ref{tab:budgetcalib}), and changing the calibration map does not solve this (Table~\ref{tab:budget_maps}). Spending all 48 labels on calibration, tried after the planned test, clearly helps \emph{zero-shot prompting}: ECE falls from 0.149 to 0.072 and the Brier score from 0.128 to 0.101, in every fold and likewise on the new datasets (Table~\ref{tab:zs_calib}). For the \emph{Fixed probe}, refitting on all 48 records and calibrating on out-of-fold scores raises AUROC in every version, but the calibration gain depends on the procedure: in the strictest version ECE falls only to 0.108 and the Brier score is worse than without cross-fitting (0.124 against 0.118; Appendix~\ref{app:budgetcalib}, Table~\ref{tab:budget_controls}).

\paragraph{Fine-tuned encoders (first valid draw).} On the first valid draws (Figure~\ref{fig:budget}b, exploratory), the Fixed probe led per-label ModernBERT in all five folds, by 0.104 AUROC at 48 labels and 0.011 at 768 on average. We did not test a shared encoder at these budgets.

\paragraph{Which method with 48 labels?} When the probe and the embeddings may reuse all records, the probe's lead over bge-large shrinks, to 0.013 and 0.019, but holds in all five folds. The lead depends on the backbone: under the common split it is 0.017 with Granite 8B and absent with Granite 2B (exploratory; Table~\ref{tab:granite_checks}). The order of zero-shot prompting and the Fixed probe depends on the dataset, on how the labels are spent and on which samples count, so we recommend comparing the two.

\subsection{Q2: when does automatic selection help?}
\label{sec:failures}
\paragraph{Text.} The Chosen probe showed no significant AUROC gain over the Fixed probe on the main benchmark, GoEmotions, ECtHR or irony. Table~\ref{tab:ablation} (Appendix~\ref{app:ablation}) separates the two choices on the cached features of three of these datasets: only choosing the layer on irony, with last+mean pooling fixed, gave a gain whose interval excludes zero ($+$0.012 [0.003, 0.021]); the other effects of choosing the layer or the pooling alone were between $-$0.005 and $+$0.004. These results concern our rule on Qwen3-4B: on Qwen4-35B-A3B, selection did help on the main benchmark ($+$0.008 [0.001, 0.015]; Appendix~\ref{app:qwen4}).

\paragraph{Few labels: ties on val.} At 48 labels about ten val records cannot separate the candidates: a median of 12 of 18 tie for the best val AUROC on the main benchmark and 5 on the new datasets. Much of the loss comes from our rule's preference for shallow layers, not from searching as such (exploratory; Table~\ref{tab:lowbudget}a). Taking the highest val AUROC with ties to the shallowest layer loses about as much; with the pooling order held equal, sending ties deep recovers 61\% to 72\% of that loss, but no tie rule beat the Fixed probe on average (Table~\ref{tab:budget_ties}). Both Granite models agree: the Chosen probe trails the Fixed probe in all five folds, by 0.023 and 0.012, and going deep recovers most of the loss (Table~\ref{tab:granite_checks}). With last+mean pooling, choosing the layer by cross-validation over the train and val records comes close to the Fixed probe.

\paragraph{Images and video: saturated validation scores.} CIFAR-10 is saturated (Table~\ref{tab:vision}, Appendix~\ref{app:vision}). On the small UCF101 subset (42 to 55 val clips per fold; exploratory) the Chosen probe has the lowest F1 of all methods, 0.854, behind the Fixed probe's 0.958 by 0.104 [0.025, 0.183]. The median head had all 18 candidates within 0.00005 of the best val AUROC, and ties can account for most of the loss: the highest val AUROC gave 0.854 with ties sent shallow and 0.954 sent deep.

\subsection{Q3: when does a shared pass save computation?}
\label{sec:cost}
Automatic selection chose a layer below full depth for 39 of the 55 main-benchmark text heads, yet every main-benchmark, GoEmotions and ECtHR bank still needed full depth on every fold, because a bank serves at the depth of its deepest head: $L_{\text{bank}} = \max_j L_j$.

\paragraph{One layer for the whole bank.} We therefore tested a shared depth cap (the Shared layer probe) on cached features (exploratory). Its rule, a tolerance of 0.005 on the mean val AUROC (Table~\ref{tab:variants}), chose layers 18 to 25 of 36 (Appendix~\ref{app:ablation}). Test AUROC differs from full depth by $-$0.002 [$-$0.009, 0.006] on the main benchmark, 0.000 [$-$0.009, 0.010] on GoEmotions and $-$0.004 [$-$0.014, 0.006] on ECtHR, negative in four of five folds. None is significant, but every interval includes losses above 0.005. The mean hides differences between labels: averaged over folds, 10 of the 37 labels lose more than 0.005 and 7 more than 0.01, while others gain. If no layer truly differed from full depth, resampling the test records would give about 6 and 2 such labels (at most 9 and 4 in 95\% of resamples), fewer than observed, the first only just. This check holds the fitted heads and stopping layers fixed and does not show which labels truly lose (Appendix~\ref{app:ablation}).

\paragraph{Where the saving comes from.} Two later controls separate what the shared rule changes (Table~\ref{tab:depthrules}). With its point estimate but a layer per head, the banks take an estimated 84\%, 93\% and 88\% of the full-depth time on the main benchmark, GoEmotions and ECtHR, against 52\%, 58\% and 62\% with the shared rule. With one layer that must keep every head within the tolerance, the time is 84\%, 100\% and 90\%. Where this rule stopped early, no label loses more than 0.005 test AUROC averaged over folds, but in 4 of these 9 banks at least one label loses more than 0.01, against 14 of 15 with the limit on the mean. Test noise alone would give about 3 and 12 such banks, so one test set cannot show that a bank is safe (Table~\ref{tab:bank_risk}). The rule is also hard to pass: with our val sets it would stop early in only 45\%, 2\% and 59\% of resamples if no layer truly differed from full depth. Most of the saving thus comes from applying the tolerance to the mean, where gains on some labels can offset losses on others (Appendix~\ref{app:ablation}). On Granite the limit on the mean stopped the bank at half of the layers, and no label lost more than 0.01 averaged over folds (Appendix~\ref{sec:size}).

\paragraph{Fixed intermediate layers.} Choosing the depth on val did not beat simply fixing it. Layer 25 on every fold takes about 70\% of the full-depth time (Table~\ref{tab:cost_main}), and 2 of 37 labels lose more than 0.01; layer 29 takes about 81\%, and none does (Tables~\ref{tab:depthcap} and~\ref{tab:depthcap-shared}). Picking a layer from these test results would be post hoc, but they suggest that 16\% is not the inherent price of protecting every label.

\begin{table}[!h]
\centering
\caption{Quality and end-to-end cost of scoring all labels (exploratory). Serving only: extracting training features, fitting heads and adding labels later are not included. AUROC, F1 at the calibrated threshold and Brier score (lower is better): means over heads and five folds. ms: batched time per record from raw text to calibrated decisions, fold~0, one idle T4 (Table~\ref{tab:serve}); \emph{est.}: these timings averaged at the bank depths of the five folds. The shared-layer rules allow a loss of 0.005 val AUROC for every head or for the mean over heads (Table~\ref{tab:depthrules}). ModernBERT is the joint model on the main benchmark and multi-task elsewhere. LoRA was timed on GoEmotions only and not trained on ECtHR.}
\label{tab:cost_main}
\footnotesize\setlength{\tabcolsep}{2.8pt}
\begin{tabular}{lcccccccccccc}
\toprule
 & \multicolumn{4}{c}{Main (11 labels)} & \multicolumn{4}{c}{GoEmotions (18)} & \multicolumn{4}{c}{ECtHR (8)} \\
\cmidrule(lr){2-5}\cmidrule(lr){6-9}\cmidrule(lr){10-13}
System & AUROC & F1 & Brier & ms & AUROC & F1 & Brier & ms & AUROC & F1 & Brier & ms \\
\midrule
Probe, Fixed & 0.944 & 0.794 & 0.054 & 106.1 & 0.888 & 0.439 & 0.038 & 29.2 & 0.931 & 0.751 & 0.057 & 1094.3 \\
Probe, layer 25 & 0.948 & 0.792 & 0.053 & 73.7 & 0.895 & 0.437 & 0.037 & 20.4 & 0.928 & 0.754 & 0.057 & 762.3 \\
Shared, every head (est.) & 0.947 & 0.796 & 0.053 & 89.0 & 0.888 & 0.439 & 0.038 & 29.2 & 0.931 & 0.752 & 0.056 & 983.7 \\
Shared, mean (est.) & 0.943 & 0.782 & 0.057 & 55.7 & 0.888 & 0.429 & 0.038 & 16.8 & 0.927 & 0.753 & 0.058 & 678.3 \\
ModernBERT, shared & 0.955 & 0.805 & 0.054 & 6.1 & 0.885 & 0.454 & 0.036 & 1.5 & 0.927 & 0.769 & 0.056 & 70.8 \\
Qwen3-4B + LoRA & 0.971 & 0.843 & 0.041 & -- & 0.919 & 0.515 & 0.033 & 31.3 & -- & -- & -- & -- \\
\bottomrule
\end{tabular}
\end{table}

\paragraph{Cost of trained systems.} Table~\ref{tab:cost_main} compares quality with end-to-end inference time (exploratory; all depths and single-record times in Table~\ref{tab:serve}). Similar AUROC does not imply similar probabilities (Table~\ref{tab:depthquality}): neither depth rule shows a loss in F1 or Brier score whose interval excludes zero, but with the limit on the mean, log-loss is worse on the main benchmark by 0.010 [0.002, 0.017]. On GoEmotions and ECtHR, where every record carries every label, one encoder took 5.0\% and 6.5\% of the Fixed probe's time, with observed mean AUROCs within 0.005 of it; the joint encoder on the main benchmark took 5.7\%. With the shared layer, the bank still takes an estimated 9 to 11 times the encoder's batched time. With one main-benchmark text per call the encoder's lead narrows: median 18~ms, against 43~ms for the bank at layer 18 and 73~ms for the Fixed probe.

\paragraph{What the costs cover.} These are serving costs of trained, \emph{standalone} classifiers. Adding labels often, or reusing a pass that the system already runs (not measured), may change the preferred system: ten more heads on cached features took 23~s on a CPU for the Fixed probe (Table~\ref{tab:addcost}). \emph{Zero-shot prompting} with our template needs one prompted model run per label: for the 18 GoEmotions labels it took 15 times the Fixed probe's batched time, and 7 times with the text first and its key--value cache reused (exploratory; Appendix~\ref{app:baselines}).

\section{Practitioner checklist}
\label{sec:checklist}
\begin{table}[ht]
\centering
\caption{What to try first. Evidence is from Section~\ref{sec:results}; ``exploratory'' as in Table~\ref{tab:design}.}
\label{tab:checklist}
\footnotesize
\begin{tabular}{@{}p{0.18\linewidth}p{0.33\linewidth}p{0.43\linewidth}@{}}
\toprule
Situation & What to try first & Evidence \\
\midrule
Plenty of labels, and no LLM pass already running on the same prompt & One fine-tuned encoder shared by all labels, and sentence embeddings with a linear head. Compare a probe with embeddings on your task. If you can afford to fine-tune and run the backbone, also evaluate LoRA. & On GoEmotions and ECtHR one encoder came within 0.005 AUROC of the Fixed probe at 5\% to 7\% of its batched time. The Chosen probe led bge-large on all four text benchmarks, but not significantly on the main one. LoRA had a higher observed AUROC on all three datasets where we ran it, with an interval that excludes zero on two (exploratory). \\
\addlinespace
Few labelled records per head & Zero-shot prompting, calibrated on all the labels, if a question can describe the label and one LLM pass per label is affordable. Compare it with a probe fixed at full depth (last+mean pooling). Our low-budget fine-tuning comparisons cover per-label models only. Do not trust the probabilities of a head calibrated on fewer than ten records. & At 48 labels, zero-shot prompting was 0.006 AUROC behind the Fixed probe on the main benchmark and 0.035 ahead on two new datasets. It can use more of the samples, and it leads every probe on both benchmarks if unusable samples count as chance level (Table~\ref{tab:lowbudget}b; a scenario, not an estimate). But scoring 18 labels took 7 to 15 times the Fixed probe's time (exploratory). \\
\addlinespace
Many heads on one backbone, and backbone cost matters & Compare a prespecified intermediate layer with a shared depth selected under a validation AUROC tolerance. Check calibration, Brier score and F1 against full depth for each critical label. & One shared layer took an estimated 52\% to 62\% of the full-depth time with the limit on the mean, but 7 of 37 labels lost more than 0.01 AUROC; 84\% to 100\% with the limit on every head. Fixed layers 25 and 29 took about 70\% and 81\%, with 2 and 0 such labels (exploratory). \\
\addlinespace
Small or saturated validation set & Start from the Fixed probe. If you search, cross-validate over the training and validation records, keeping calibration and test records separate, and favour deeper layers when scores tie. & On video F1 was 0.854 with ties to the shallowest layer, 0.954 to the deepest and 0.958 for the Fixed probe. At 48 labels, sending ties deep recovered most of the AUROC lost by sending them shallow, and a cross-validated layer came within 0.006 of the Fixed probe (exploratory). \\
\bottomrule
\end{tabular}
\end{table}

The recommendations in Table~\ref{tab:checklist} follow from measured results but were not themselves tested. Always keep near-duplicates in one split, count val and calib labels in the budget, and check the positives in each split for rare labels. Calibrate on representative data: probabilities and thresholds inherit the calib split's prevalence. Judge a bank on labelled samples of its own traffic (Section~\ref{sec:crosssource}). On long documents, keep a tuned keyword baseline.

\section{Limitations}
\label{sec:limitations}
\paragraph{Data and statistics.} All text benchmarks are English-language; four of the five main-benchmark datasets predate 2016, and we did not test for pretraining contamination or reasoning-heavy labels. Both vision datasets are saturated and lack a fine-tuned baseline, so they do not rank methods. Near-duplicate detection is approximate, the label sets of GoEmotions, ECtHR, BeaverTails and AEGIS~2.0 depend on prevalence in the whole sample, and resampling from all official splits makes our numbers incomparable with published test-set results. Our intervals approximate the dependence within one grouped five-fold partition (Appendix~\ref{app:robust}); they ignore retraining variability, the choice of sources, multiplicity and our adaptive design. Of the exploratory additions of Table~\ref{tab:design}, only the small-budget comparison was repeated on new data under a plan fixed in advance (two datasets, one backbone); the others need confirmation. The small-budget encoders and LoRA use only the first valid draw, and the label-budget comparisons carry no intervals.

\paragraph{Models, baselines and deployment.} The small-budget and shared-depth results were checked on a second model family, one Granite pair, on the main benchmark only; Qwen4-35B-A3B ran on three text datasets, without timings, long documents or small budgets. Serving times are from one GPU type, and the direct timings (Table~\ref{tab:serve}) cover one fold. The encoders and LoRA use one recipe and one or two seeds; tuned recipes, or a shared encoder at small budgets, might change the comparisons. We did not measure latency under concurrent requests, serving memory or adversarial inputs.

\section{Conclusion}
\label{sec:conclusion}
\emph{With full supervision, start with lower-cost baselines.} A fine-tuned encoder shared by all labels reached a similar observed AUROC at 5\% to 7\% of the probe's batched time, and LoRA fine-tuning scored higher on the main benchmark; a standalone probe bank is not the default choice. \emph{With few labels, compare zero-shot prompting and the Fixed probe before searching over layers.} At 48 labelled records per head, on usable samples, the Fixed probe ranked better than the Chosen probe with all three models tested, and better than bge-large with two of them. Zero-shot prompting was slightly behind on the main benchmark and ahead on two new datasets, but needs one pass per label. Calibrating the probe reliably at this budget remains open. \emph{For many heads, choose depth for the whole bank under an explicit quality limit.} With our rule, a layer per head saved nothing. One shared layer cut estimated serving time by 38\% to 48\% with the limit on the mean, but by at most 16\% with the limit on every head. These limits apply only to validation AUROC, so check each label, the F1 scores and the probabilities on held-out data.

\section*{Broader impact statement}
Once a model's representations are available, fitting extra linear heads is cheap, which may lower the cost of adding classifications for content moderation and for routing or tagging user data. The same properties could make large-scale screening of people's messages cheaper, for good or ill. Toxicity labels inherit the biases of their annotators, and our probes are trained on those labels; heads for identity-related labels in particular should be audited for disparate error rates before use. Because the classified text is part of the model's prompt, prompt injection is a risk for moderation uses, and we recommend adversarial testing before deployment.

\section*{Use of AI assistants}
The library was originally designed, written and tested by the authors on text and video tasks. AI coding assistants were used to extend the test suite, fix and harden library code, write benchmark analysis scripts, draft and edit parts of the manuscript, and run pre-submission reviews. The authors designed the study, specified the experiments, checked the results and every number reported, and take full responsibility for the paper and code.

\bibliography{references,literati}

\begin{thebibliography}{57}
\providecommand{\natexlab}[1]{#1}
\providecommand{\url}[1]{\texttt{#1}}
\expandafter\ifx\csname urlstyle\endcsname\relax
  \providecommand{\doi}[1]{doi: #1}\else
  \providecommand{\doi}{doi: \begingroup \urlstyle{rm}\Url}\fi

\bibitem[Abdelfattah et~al.(2026)Abdelfattah, Nasiri, and
  Garraghan]{abdelfattah2026knnguard}
Mahmoud Abdelfattah, Hamid Nasiri, and Peter Garraghan.
\newblock {kNNGuard}: Turning {LLM} hidden activations into a training-free
  configurable guardrail.
\newblock \emph{arXiv preprint arXiv:2607.02072}, 2026.

\bibitem[Alain \& Bengio(2016)Alain and Bengio]{alain2016probes}
Guillaume Alain and Yoshua Bengio.
\newblock Understanding intermediate layers using linear classifier probes.
\newblock \emph{arXiv preprint arXiv:1610.01644}, 2016.

\bibitem[Almeida et~al.(2011)Almeida, G{\'o}mez~Hidalgo, and
  Yamakami]{almeida2011sms}
Tiago~A. Almeida, Jos{\'e}~Mar{\'i}a G{\'o}mez~Hidalgo, and Akebo Yamakami.
\newblock Contributions to the study of {SMS} spam filtering: New collection
  and results.
\newblock In \emph{Proceedings of the 11th ACM Symposium on Document
  Engineering}, pp.\  259--262, 2011.
\newblock \doi{10.1145/2034691.2034742}.

\bibitem[Bai et~al.(2025)Bai, Cai, Chen, et~al.]{bai2025qwen3vl}
Shuai Bai, Yuxuan Cai, Ruizhe Chen, et~al.
\newblock {Qwen3-VL} technical report.
\newblock \emph{arXiv preprint arXiv:2511.21631}, 2025.

\bibitem[Barbieri et~al.(2020)Barbieri, Camacho-Collados, Espinosa~Anke, and
  Neves]{barbieri2020tweeteval}
Francesco Barbieri, Jose Camacho-Collados, Luis Espinosa~Anke, and Leonardo
  Neves.
\newblock {TweetEval}: Unified benchmark and comparative evaluation for tweet
  classification.
\newblock In \emph{Findings of the Association for Computational Linguistics:
  EMNLP 2020}, pp.\  1644--1650, 2020.

\bibitem[Belinkov(2022)]{belinkov2022probing}
Yonatan Belinkov.
\newblock Probing classifiers: Promises, shortcomings, and advances.
\newblock \emph{Computational Linguistics}, 48\penalty0 (1):\penalty0 207--219,
  2022.

\bibitem[Berkowitz et~al.(2025)Berkowitz, Kivelson, Srinivasan, Gisladottir,
  Tsang, Cortina, Kuchi, Patock, Czarny, and Tatonetti]{berkowitz2025probing}
J.~Berkowitz, S.~Kivelson, A.~Srinivasan, U.~Gisladottir, K.~Tsang, J.~Cortina,
  Aditi Kuchi, Jake~R. Patock, R.~Czarny, and N.~Tatonetti.
\newblock Probing hidden states for calibrated, alignment-resistant predictions
  in {LLMs}.
\newblock medRxiv, 2025.
\newblock URL \url{https://doi.org/10.1101/2025.09.17.25336018}.

\bibitem[Borkan et~al.(2019)Borkan, Dixon, Sorensen, Thain, and
  Vasserman]{borkan2019civil}
Daniel Borkan, Lucas Dixon, Jeffrey Sorensen, Nithum Thain, and Lucy Vasserman.
\newblock Nuanced metrics for measuring unintended bias with real data for text
  classification.
\newblock In \emph{Companion Proceedings of The 2019 World Wide Web
  Conference}, pp.\  491--500, 2019.
\newblock \doi{10.1145/3308560.3317593}.

\bibitem[Buckmann \& Hill(2024)Buckmann and Hill]{buckmann2024tensofshot}
Marcus Buckmann and Edward Hill.
\newblock Logistic regression makes small {LLMs} strong and explainable
  ``tens-of-shot'' classifiers.
\newblock \emph{arXiv preprint arXiv:2408.03414}, 2024.

\bibitem[Chalkidis et~al.(2021)Chalkidis, Fergadiotis, Tsarapatsanis, Aletras,
  Androutsopoulos, and Malakasiotis]{chalkidis2021ecthr}
Ilias Chalkidis, Manos Fergadiotis, Dimitrios Tsarapatsanis, Nikolaos Aletras,
  Ion Androutsopoulos, and Prodromos Malakasiotis.
\newblock Paragraph-level rationale extraction through regularization: A case
  study on {European Court of Human Rights} cases.
\newblock In \emph{Proceedings of the 2021 Conference of the North American
  Chapter of the Association for Computational Linguistics}, pp.\  226--241,
  2021.

\bibitem[Chalkidis et~al.(2022)Chalkidis, Jana, Hartung, Bommarito,
  Androutsopoulos, Katz, and Aletras]{chalkidis2022lexglue}
Ilias Chalkidis, Abhik Jana, Dirk Hartung, Michael Bommarito, Ion
  Androutsopoulos, Daniel~Martin Katz, and Nikolaos Aletras.
\newblock {LexGLUE}: A benchmark dataset for legal language understanding in
  {English}.
\newblock In \emph{Proceedings of the 60th Annual Meeting of the Association
  for Computational Linguistics}, pp.\  4310--4330, 2022.

\bibitem[Cunningham et~al.(2025)Cunningham, Peng, Wei, Ong, Roger, Petrini,
  Wagner, Mikulik, and Sharma]{anthropic2025cheapmonitors}
Hoagy Cunningham, Alwin Peng, Jerry Wei, Euan Ong, Fabien Roger, Linda Petrini,
  Misha Wagner, Vladimir Mikulik, and Mrinank Sharma.
\newblock Cost-effective constitutional classifiers via representation re-use.
\newblock Anthropic Alignment Science Blog,
  \url{https://alignment.anthropic.com/2025/cheap-monitors/}, 2025.

\bibitem[Cunningham et~al.(2026)Cunningham, Wei, Wang,
  et~al.]{cunningham2026ccpp}
Hoagy Cunningham, Jerry Wei, Zihan Wang, et~al.
\newblock Constitutional classifiers++: Efficient production-grade defenses
  against universal jailbreaks.
\newblock \emph{arXiv preprint arXiv:2601.04603}, 2026.

\bibitem[de~Senneville et~al.(2026)de~Senneville, Bou, Anger, Grompone, and
  Facciolo]{desenneville2026decoder}
Adhemar de~Senneville, Xavier Bou, J{\'e}r{\'e}my Anger, Rafael Grompone, and
  Gabriele Facciolo.
\newblock Decoder-as-a-probe: Verbalizing and steering visual representations
  in {LVLMs}.
\newblock \emph{arXiv preprint arXiv:2611.34515}, 2026.

\bibitem[Demszky et~al.(2020)Demszky, Movshovitz-Attias, Ko, Cowen, Nemade, and
  Ravi]{demszky2020goemotions}
Dorottya Demszky, Dana Movshovitz-Attias, Jeongwoo Ko, Alan Cowen, Gaurav
  Nemade, and Sujith Ravi.
\newblock {GoEmotions}: A dataset of fine-grained emotions.
\newblock In \emph{Proceedings of the 58th Annual Meeting of the Association
  for Computational Linguistics}, pp.\  4040--4054, 2020.

\bibitem[Ghosh et~al.(2025)Ghosh, Varshney, Sreedhar, Padmakumar, Rebedea,
  Varghese, and Parisien]{ghosh-etal-2025-aegis2}
Shaona Ghosh, Prasoon Varshney, Makesh~Narsimhan Sreedhar, Aishwarya
  Padmakumar, Traian Rebedea, Jibin~Rajan Varghese, and Christopher Parisien.
\newblock {AEGIS}2.0: A diverse {AI} safety dataset and risks taxonomy for
  alignment of {LLM} guardrails.
\newblock In Luis Chiruzzo, Alan Ritter, and Lu~Wang (eds.), \emph{Proceedings
  of the 2025 Conference of the Nations of the {A}mericas Chapter of the
  {A}ssociation for {C}omputational {L}inguistics: Human Language Technologies
  (Volume 1: Long Papers)}, pp.\  5992--6026, Albuquerque, New Mexico, April
  2025. Association for Computational Linguistics.
\newblock ISBN 979-8-89176-189-6.
\newblock \doi{10.18653/v1/2025.naacl-long.306}.
\newblock URL \url{https://aclanthology.org/2025.naacl-long.306/}.

\bibitem[{Granite Team, IBM}(2025{\natexlab{a}})]{granite2025v33}
{Granite Team, IBM}.
\newblock {Granite 3.3 8B Instruct} model card.
\newblock Hugging Face model card,
  \url{https://huggingface.co/ibm-granite/granite-3.3-8b-instruct},
  2025{\natexlab{a}}.
\newblock Release date April 16, 2025 and Apache 2.0 licence as stated on the
  model card.

\bibitem[{Granite Team, IBM}(2025{\natexlab{b}})]{granite2025v33b2}
{Granite Team, IBM}.
\newblock {Granite 3.3 2B Instruct} model card.
\newblock Hugging Face model card,
  \url{https://huggingface.co/ibm-granite/granite-3.3-2b-instruct},
  2025{\natexlab{b}}.
\newblock Release date April 16, 2025 and Apache 2.0 licence as stated on the
  model card.

\bibitem[Guo et~al.(2017)Guo, Pleiss, Sun, and Weinberger]{guo2017calibration}
Chuan Guo, Geoff Pleiss, Yu~Sun, and Kilian~Q. Weinberger.
\newblock On calibration of modern neural networks.
\newblock In \emph{International Conference on Machine Learning (ICML)}, pp.\
  1321--1330, 2017.

\bibitem[Hu et~al.(2022)Hu, Shen, Wallis, Allen-Zhu, Li, Wang, Wang, and
  Chen]{hu2022lora}
Edward~J. Hu, Yelong Shen, Phillip Wallis, Zeyuan Allen-Zhu, Yuanzhi Li, Shean
  Wang, Lu~Wang, and Weizhu Chen.
\newblock {LoRA}: Low-rank adaptation of large language models.
\newblock In \emph{The Tenth International Conference on Learning
  Representations, ICLR 2022, Virtual Event, April 25-29, 2022}.
  OpenReview.net, 2022.
\newblock URL \url{https://dblp.org/rec/conf/iclr/HuSWALWWC22}.

\bibitem[Hu et~al.(2024)Hu, Piet, Zhao, Jiao, and Wagner]{hu2024muli}
Zhanhao Hu, Julien Piet, Geng Zhao, Jiantao Jiao, and David Wagner.
\newblock Toxicity detection for free.
\newblock In \emph{Advances in Neural Information Processing Systems 37}, 2024.

\bibitem[Jazbec et~al.(2024)Jazbec, Timans, Veljković, Sakmann, Zhang,
  Naesseth, and Nalisnick]{jazbec2024fast}
Metod Jazbec, Alexander Timans, Tin Veljković, Kaspar Sakmann, Dan Zhang,
  Christian Naesseth, and Eric Nalisnick.
\newblock Fast yet safe: Early-exiting with risk control.
\newblock In \emph{Advances in Neural Information Processing Systems 37}, pp.\
  129825--129854. Neural Information Processing Systems Foundation, Inc.
  (NeurIPS), 2024.
\newblock \doi{10.52202/079017-4124}.
\newblock URL \url{https://doi.org/10.52202/079017-4124}.

\bibitem[Ji et~al.(2023)Ji, Liu, Dai, Pan, Zhang, Bian, Chen, Sun, Wang, and
  Yang]{ji2023beavertails}
Jiaming Ji, Mickel Liu, Josef Dai, Xuehai Pan, Chi Zhang, Ce~Bian, Boyuan Chen,
  Ruiyang Sun, Yizhou Wang, and Yaodong Yang.
\newblock {BeaverTails}: Towards improved safety alignment of {LLM} via a
  human-preference dataset.
\newblock In \emph{Advances in Neural Information Processing Systems 36: Annual
  Conference on Neural Information Processing Systems 2023, NeurIPS 2023, New
  Orleans, LA, USA, December 10 - 16, 2023}, 2023.
\newblock URL \url{https://doi.org/10.52202/075280-1072}.

\bibitem[Jiang et~al.(2023)Jiang, Huang, Luan, Wang, and
  Zhuang]{jiang2023prompteol}
Ting Jiang, Shaohan Huang, Zhongzhi Luan, Deqing Wang, and Fuzhen Zhuang.
\newblock Scaling sentence embeddings with large language models.
\newblock \emph{arXiv preprint arXiv:2307.16645}, 2023.

\bibitem[Jiao et~al.(2024)Jiao, Liu, Tang, Matter, Pfeffer, and
  Anderson]{jiao2024spin}
Difan Jiao, Yilun Liu, Zhenwei Tang, Daniel Matter, J{\"u}rgen Pfeffer, and
  Ashton Anderson.
\newblock {SPIN}: Sparsifying and integrating internal neurons in large
  language models for text classification.
\newblock In \emph{Findings of the Association for Computational Linguistics:
  ACL 2024}, pp.\  4666--4682, 2024.

\bibitem[Jiao et~al.(2026)Jiao, Liu, Yuan, Tang, Du, Wu, and
  Anderson]{jiao2026siren}
Difan Jiao, Yilun Liu, Ye~Yuan, Zhenwei Tang, Linfeng Du, Haolun Wu, and Ashton
  Anderson.
\newblock {LLM} safety from within: Detecting harmful content with internal
  representations.
\newblock In \emph{Proceedings of the 64th Annual Meeting of the Association
  for Computational Linguistics (Volume 1: Long Papers)}, pp.\  39711--39727,
  2026.
\newblock \doi{10.18653/v1/2026.acl-long.1844}.

\bibitem[Kram{\'a}r et~al.(2026)Kram{\'a}r, Engels, Wang, Chughtai, Shah,
  Nanda, and Conmy]{kramar2026gemini}
J{\'a}nos Kram{\'a}r, Joshua Engels, Zheng Wang, Bilal Chughtai, Rohin Shah,
  Neel Nanda, and Arthur Conmy.
\newblock Building production-ready probes for {Gemini}.
\newblock \emph{arXiv preprint arXiv:2601.11516}, 2026.

\bibitem[Krizhevsky(2009)]{krizhevsky2009cifar}
Alex Krizhevsky.
\newblock Learning multiple layers of features from tiny images.
\newblock Technical report, University of Toronto, 2009.
\newblock URL
  \url{https://www.cs.toronto.edu/~kriz/learning-features-2009-TR.pdf}.

\bibitem[Li \& Roth(2002)Li and Roth]{li-roth-2002-learning}
Xin Li and Dan Roth.
\newblock Learning question classifiers.
\newblock In \emph{{COLING} 2002: The 19th International Conference on
  Computational Linguistics}, 2002.
\newblock URL \url{https://aclanthology.org/C02-1150/}.

\bibitem[Lin et~al.(2007)Lin, Lin, and Weng]{lin2007platt}
Hsuan-Tien Lin, Chih-Jen Lin, and Ruby~C. Weng.
\newblock A note on {Platt's} probabilistic outputs for support vector
  machines.
\newblock \emph{Machine Learning}, 68\penalty0 (3):\penalty0 267--276, 2007.
\newblock \doi{10.1007/s10994-007-5018-6}.

\bibitem[Lin et~al.(2023)Lin, Wang, Tong, Wang, Guo, Wang, and
  Shang]{lin-etal-2023-toxicchat}
Zi~Lin, Zihan Wang, Yongqi Tong, Yangkun Wang, Yuxin Guo, Yujia Wang, and
  Jingbo Shang.
\newblock {T}oxic{C}hat: Unveiling hidden challenges of toxicity detection in
  real-world user-{AI} conversation.
\newblock In Houda Bouamor, Juan Pino, and Kalika Bali (eds.), \emph{Findings
  of the {A}ssociation for {C}omputational {L}inguistics: {EMNLP} 2023}, pp.\
  4694--4702, Singapore, December 2023. Association for Computational
  Linguistics.
\newblock \doi{10.18653/v1/2023.findings-emnlp.311}.
\newblock URL \url{https://aclanthology.org/2023.findings-emnlp.311/}.

\bibitem[McKenzie et~al.(2025)McKenzie, Pawar, Blandfort, Bankes, Krueger,
  Lubana, and Krasheninnikov]{mckenzie2025highstakes}
Alex McKenzie, Urja Pawar, Phil Blandfort, William Bankes, David Krueger,
  Ekdeep~Singh Lubana, and Dmitrii Krasheninnikov.
\newblock Detecting high-stakes interactions with activation probes.
\newblock \emph{arXiv preprint arXiv:2506.10805}, 2025.

\bibitem[Metsis et~al.(2006)Metsis, Androutsopoulos, and
  Paliouras]{metsis2006enron}
Vangelis Metsis, Ion Androutsopoulos, and Georgios Paliouras.
\newblock Spam filtering with naive {Bayes} -- which naive {Bayes}?
\newblock In \emph{Third Conference on Email and Anti-Spam (CEAS)}, Mountain
  View, CA, USA, 2006.

\bibitem[Meyoyan \& Del~Corro(2026)Meyoyan and Del~Corro]{meyoyan2026bertology}
Gonzalo~Ariel Meyoyan and Luciano Del~Corro.
\newblock A {BERTology} view of {LLM} orchestrations: Token- and
  layer-selective probes for efficient single-pass classification.
\newblock In \emph{Proceedings of the 64th Annual Meeting of the Association
  for Computational Linguistics (Volume 1: Long Papers)}, pp.\  42226--42239,
  2026.
\newblock \doi{10.18653/v1/2026.acl-long.1955}.

\bibitem[Mohammad et~al.(2018)Mohammad, Bravo-Marquez, Salameh, and
  Kiritchenko]{mohammad-etal-2018-semeval}
Saif Mohammad, Felipe Bravo-Marquez, Mohammad Salameh, and Svetlana
  Kiritchenko.
\newblock {S}em{E}val-2018 task 1: Affect in tweets.
\newblock In Marianna Apidianaki, Saif~M. Mohammad, Jonathan May, Ekaterina
  Shutova, Steven Bethard, and Marine Carpuat (eds.), \emph{Proceedings of the
  12th {I}nternational {W}orkshop on {S}emantic {E}valuation}, pp.\  1--17, New
  Orleans, Louisiana, June 2018. Association for Computational Linguistics.
\newblock \doi{10.18653/v1/S18-1001}.
\newblock URL \url{https://aclanthology.org/S18-1001/}.

\bibitem[Nadeau \& Bengio(2003)Nadeau and Bengio]{nadeau2003inference}
Claude Nadeau and Yoshua Bengio.
\newblock Inference for the generalization error.
\newblock \emph{Machine Learning}, 52\penalty0 (3):\penalty0 239--281, 2003.

\bibitem[Platt(1999)]{platt1999}
John~C. Platt.
\newblock Probabilistic outputs for support vector machines and comparisons to
  regularized likelihood methods.
\newblock In \emph{Advances in Large Margin Classifiers}, pp.\  61--74. MIT
  Press, 1999.

\bibitem[Quaremba et~al.(2026)Quaremba, Yan, Black, Vrandecic, and
  Simperl]{quaremba2026mgt}
Gerrit Quaremba, Hanqi Yan, Elizabeth Black, Denny Vrandecic, and Elena
  Simperl.
\newblock Linear probing provides robust and efficient detection of
  machine-generated text.
\newblock \emph{arXiv preprint arXiv:2608.24780}, 2026.

\bibitem[{Qwen Team}(2026)]{qwen2026qwen4}
{Qwen Team}.
\newblock {Qwen4-35B-A3B} model card.
\newblock Hugging Face model card,
  \url{https://huggingface.co/Qwen/Qwen4-35B-A3B}, 2026.

\bibitem[Radford et~al.(2021)Radford, Kim, Hallacy, Ramesh, Goh, Agarwal,
  Sastry, Askell, Mishkin, Clark, Krueger, and Sutskever]{radford2021clip}
Alec Radford, Jong~Wook Kim, Chris Hallacy, Aditya Ramesh, Gabriel Goh,
  Sandhini Agarwal, Girish Sastry, Amanda Askell, Pamela Mishkin, Jack Clark,
  Gretchen Krueger, and Ilya Sutskever.
\newblock Learning transferable visual models from natural language
  supervision.
\newblock In \emph{International Conference on Machine Learning (ICML)}, pp.\
  8748--8763, 2021.

\bibitem[Sajjad et~al.(2023)Sajjad, Dalvi, Durrani, and
  Nakov]{sajjad2023effect}
Hassan Sajjad, Fahim Dalvi, Nadir Durrani, and Preslav Nakov.
\newblock On the effect of dropping layers of pre-trained transformer models.
\newblock \emph{Computer Speech \& Language}, 77:\penalty0 101429, 2023.
\newblock \doi{10.1016/j.csl.2022.101429}.
\newblock URL \url{https://doi.org/10.1016/j.csl.2022.101429}.

\bibitem[Schuster et~al.(2022)Schuster, Fisch, Gupta, Dehghani, Bahri, Tran,
  Tay, and Metzler]{schuster2022confident}
Tal Schuster, Adam Fisch, Jai Gupta, Mostafa Dehghani, Dara Bahri, Vinh Tran,
  Yi~Tay, and Donald Metzler.
\newblock Confident adaptive language modeling.
\newblock In \emph{Advances in Neural Information Processing Systems 35: Annual
  Conference on Neural Information Processing Systems 2022, NeurIPS 2022, New
  Orleans, LA, USA, November 28 - December 9, 2022}, 2022.
\newblock URL \url{https://doi.org/10.52202/068431-1269}.

\bibitem[Shu et~al.(2026)Shu, Li, and Xue]{shu2026streaming}
Huizhen Shu, Xuying Li, and Piao Xue.
\newblock Stop early, spend less: Hidden-state probes as a practical recipe for
  streaming moderation of {LLM} outputs.
\newblock \emph{arXiv preprint arXiv:2606.10487}, 2026.

\bibitem[Skean et~al.(2025)Skean, Arefin, Zhao, Patel, Naghiyev, LeCun, and
  Shwartz-Ziv]{skean2025layerbylayer}
Oscar Skean, Md~Rifat Arefin, Dan Zhao, Niket Patel, Jalal Naghiyev, Yann
  LeCun, and Ravid Shwartz-Ziv.
\newblock Layer by layer: Uncovering hidden representations in language models.
\newblock \emph{arXiv preprint arXiv:2502.02013}, 2025.

\bibitem[Socher et~al.(2013)Socher, Perelygin, Wu, Chuang, Manning, Ng, and
  Potts]{socher2013sst}
Richard Socher, Alex Perelygin, Jean Wu, Jason Chuang, Christopher~D. Manning,
  Andrew Ng, and Christopher Potts.
\newblock Recursive deep models for semantic compositionality over a sentiment
  treebank.
\newblock In \emph{Proceedings of the 2013 Conference on Empirical Methods in
  Natural Language Processing}, pp.\  1631--1642, 2013.
\newblock URL \url{https://aclanthology.org/D13-1170/}.

\bibitem[Soomro et~al.(2012)Soomro, Zamir, and Shah]{soomro2012ucf101}
Khurram Soomro, Amir~Roshan Zamir, and Mubarak Shah.
\newblock {UCF101}: A dataset of 101 human actions classes from videos in the
  wild.
\newblock \emph{arXiv preprint arXiv:1212.0402}, 2012.
\newblock \doi{10.48550/arXiv.1212.0402}.

\bibitem[Van~Hee et~al.(2018)Van~Hee, Lefever, and Hoste]{vanhee2018irony}
Cynthia Van~Hee, Els Lefever, and V{\'e}ronique Hoste.
\newblock {SemEval-2018} task 3: Irony detection in {English} tweets.
\newblock In \emph{Proceedings of the 12th International Workshop on Semantic
  Evaluation}, pp.\  39--50, 2018.

\bibitem[Warner et~al.(2024)Warner, Chaffin, Clavi{\'e}, Weller, Hallstr{\"o}m,
  Taghadouini, Gallagher, Biswas, Ladhak, Aarsen, Cooper, Adams, Howard, and
  Poli]{warner2024modernbert}
Benjamin Warner, Antoine Chaffin, Benjamin Clavi{\'e}, Orion Weller, Oskar
  Hallstr{\"o}m, Said Taghadouini, Alexis Gallagher, Raja Biswas, Faisal
  Ladhak, Tom Aarsen, Nathan Cooper, Griffin Adams, Jeremy Howard, and Iacopo
  Poli.
\newblock Smarter, better, faster, longer: A modern bidirectional encoder for
  fast, memory efficient, and long context finetuning and inference.
\newblock \emph{arXiv preprint arXiv:2412.13663}, 2024.

\bibitem[Xiao et~al.(2023)Xiao, Liu, Zhang, Muennighoff, Lian, and
  Nie]{xiao2023bge}
Shitao Xiao, Zheng Liu, Peitian Zhang, Niklas Muennighoff, Defu Lian, and
  Jian-Yun Nie.
\newblock {C-Pack}: Packed resources for general {Chinese} embeddings.
\newblock \emph{arXiv preprint arXiv:2309.07597}, 2023.

\bibitem[Xin et~al.(2020)Xin, Tang, Lee, Yu, and Lin]{xin-etal-2020-deebert}
Ji~Xin, Raphael Tang, Jaejun Lee, Yaoliang Yu, and Jimmy Lin.
\newblock {D}ee{BERT}: Dynamic early exiting for accelerating {BERT} inference.
\newblock In Dan Jurafsky, Joyce Chai, Natalie Schluter, and Joel Tetreault
  (eds.), \emph{Proceedings of the 58th Annual Meeting of the {A}ssociation for
  {C}omputational {L}inguistics}, pp.\  2246--2251, Online, July 2020.
  Association for Computational Linguistics.
\newblock \doi{10.18653/v1/2020.acl-main.204}.
\newblock URL \url{https://aclanthology.org/2020.acl-main.204/}.

\bibitem[Yang et~al.(2025)Yang, Li, Yang, et~al.]{yang2025qwen3}
An~Yang, Anfeng Li, Baosong Yang, et~al.
\newblock Qwen3 technical report.
\newblock \emph{arXiv preprint arXiv:2505.09388}, 2025.

\bibitem[Yousefiramandi \& Cooney(2025)Yousefiramandi and
  Cooney]{yousefiramandi2025causal}
Amirhossein Yousefiramandi and Ciaran Cooney.
\newblock Fine-tuning causal {LLMs} for text classification: Embedding-based
  vs. instruction-based approaches.
\newblock \emph{arXiv preprint arXiv:2512.12677}, 2025.

\bibitem[Zhang et~al.(2025)Zhang, Huang, Liu, Gao, and Hu]{zhang2025bertlike}
Junyan Zhang, Yiming Huang, Shuliang Liu, Yubo Gao, and Xuming Hu.
\newblock Do {BERT}-like bidirectional models still perform better on text
  classification in the era of {LLMs}?
\newblock \emph{arXiv preprint arXiv:2505.18215}, 2025.

\bibitem[Zhang et~al.(2015)Zhang, Zhao, and LeCun]{zhang2015agnews}
Xiang Zhang, Junbo Zhao, and Yann LeCun.
\newblock Character-level convolutional networks for text classification.
\newblock In \emph{Advances in Neural Information Processing Systems},
  volume~28, 2015.

\bibitem[Zhao et~al.(2025)Zhao, Yuan, Huang, Hu, Zhang, Yang, Yu, Liu, Zhou,
  Lin, Yang, Cheng, Tang, Jiang, Zhang, Xu, Yan, Sun, Zhang, Xie, Tang, Zhu,
  Zhang, Wu, Zhang, He, Tang, Xia, Liao, Shen, Yin, Zhou, Yu, Wang, Deng, Xu,
  Zhang, Liu, Li, Zhang, Jiang, Wan, and Zhou]{zhao2025qwen3guard}
Haiquan Zhao, Chenhan Yuan, Fei Huang, Xiaomeng Hu, Yichang Zhang, An~Yang,
  Bowen Yu, Dayiheng Liu, Jingren Zhou, Junyang Lin, Baosong Yang, Chen Cheng,
  Jialong Tang, Jiandong Jiang, Jianwei Zhang, Jijie Xu, Ming Yan, Minmin Sun,
  Pei Zhang, Pengjun Xie, Qiaoyu Tang, Qin Zhu, Rong Zhang, Shibin Wu, Shuo
  Zhang, Tao He, Tianyi Tang, Tingyu Xia, Wei Liao, Weizhou Shen, Wenbiao Yin,
  Wenmeng Zhou, Wenyuan Yu, Xiaobin Wang, Xiaodong Deng, Xiaodong Xu, Xinyu
  Zhang, Yang Liu, Yeqiu Li, Yi~Zhang, Yong Jiang, Yu~Wan, and Yuxin Zhou.
\newblock {Qwen3Guard} technical report, 2025.
\newblock URL \url{https://arxiv.org/abs/2510.14276}.

\bibitem[Zhao et~al.(2024)Zhao, Xu, Gupta, Asthana, Zheng, and
  Gould]{zhao2024firsttoknow}
Qinyu Zhao, Ming Xu, Kartik Gupta, Akshay Asthana, Liang Zheng, and Stephen
  Gould.
\newblock The first to know: How token distributions reveal hidden knowledge in
  large vision-language models?
\newblock \emph{arXiv preprint arXiv:2403.09037}, 2024.

\bibitem[Zhou et~al.(2020)Zhou, Xu, Ge, McAuley, Xu, and Wei]{zhou2020bert}
Wangchunshu Zhou, Canwen Xu, Tao Ge, Julian McAuley, Ke~Xu, and Furu Wei.
\newblock {BERT} loses patience: Fast and robust inference with early exit.
\newblock In \emph{Advances in Neural Information Processing Systems}, 2020.
\newblock URL
  \url{https://papers.nips.cc/paper_files/paper/2020/hash/d4dd111a4fd973394238aca5c05bebe3-Abstract.html}.

\end{thebibliography}
\bibliographystyle{tmlr}

\appendix
\makeatletter
\providecommand\FloatBarrier{\par\begingroup\let\@elt\relax
  \edef\@tempa{\@botlist\@deferlist\@dbldeferlist}%
  \ifx\@tempa\@empty\endgroup\else\endgroup\newpage
    \begingroup\let\@elt\relax\edef\@tempa{\@botlist\@deferlist\@dbldeferlist}%
    \ifx\@tempa\@empty\endgroup\else\endgroup\clearpage\fi\fi}
\makeatother
\section{Label-budget draws}
\label{app:draws}
Table~\ref{tab:draws_valid} gives the number of valid draws per label and budget in the label-budget experiment (Section~\ref{sec:budget}), out of 25 (five draws in each of five folds). A draw is valid when train, val and calib each contain both classes; invalid draws are skipped. At $B=48$ every valid draw has 29 train, 10 to 12 val and 7 to 9 calib records, and layer selection in these runs uses 200 bootstrap resamples. The learning curves of Figure~\ref{fig:budget} average over the nine labels with at least one valid draw at every budget in every fold. \texttt{obscene} and \texttt{identity\_attack}, the two rarest labels, miss that condition at the small budgets and are left out.
\begin{table}[!htbp]
\centering
\caption{Valid draws per main-benchmark label (rows) and label budget (columns: labelled records per head, counting train, val and calib), out of 25 (five draws in each of five folds). A draw is valid when train, val and calib each contain both classes. \texttt{obscene} and \texttt{identity\_attack} (3.8\% and 4.2\% positives) often lack a positive in some role at small budgets and lack a valid draw in at least one fold at some budget, so they are left out of the learning curves of Figure~\ref{fig:budget}.}
\label{tab:draws_valid}
\small
\begin{tabular}{lccccc}
\toprule
Label & 48 & 96 & 192 & 384 & 768 \\
\midrule
\texttt{sms\_spam} & 15 & 24 & 24 & 25 & 25 \\
\texttt{email\_spam} & 25 & 25 & 25 & 25 & 25 \\
\texttt{toxic} & 25 & 25 & 25 & 25 & 25 \\
\texttt{insult} & 24 & 25 & 25 & 25 & 25 \\
\texttt{obscene} & 3 & 10 & 17 & 23 & 25 \\
\texttt{identity\_attack} & 2 & 7 & 17 & 22 & 25 \\
\texttt{positive} & 25 & 25 & 25 & 25 & 25 \\
\texttt{news\_world} & 22 & 25 & 25 & 25 & 25 \\
\texttt{news\_sports} & 20 & 25 & 25 & 25 & 25 \\
\texttt{news\_business} & 23 & 25 & 25 & 25 & 25 \\
\texttt{news\_scitech} & 23 & 24 & 25 & 25 & 25 \\
\bottomrule
\end{tabular}

\end{table}
Table~\ref{tab:budget_robust} breaks the leads of Section~\ref{sec:budget} down by label and source. With any one source left out, the lead at 48 labels stays between 0.032 and 0.049 over the Chosen probe and between 0.011 and 0.033 over the embeddings. Of the 202 single draws at 48 labels, the Fixed probe is ahead of the Chosen probe in 87\%, of the embeddings in 84\% and of zero-shot prompting in 74\%.
Table~\ref{tab:budget_stability} summarises how much the leads at 48 labels vary over folds, sources, labels and draws.
\begin{table}[!htbp]
\centering
\caption{Small label budgets by label: AUROC of the Fixed probe minus the Chosen probe and minus the bge-large embeddings, valid draws averaged within each fold, then over folds (exploratory). Lower block: the mean over the nine labels with one source's labels left out (nothing is retrained). We give no intervals, since draws in different folds share records. The standard deviation of the difference between valid draws of the same label and fold has a median of 0.034 (Chosen) and 0.020 (embeddings) at 48 labels.}
\label{tab:budget_robust}
\small
\begin{tabular}{lcccc}
\toprule
 & \multicolumn{2}{c}{48 labels} & \multicolumn{2}{c}{192 labels} \\
\cmidrule(lr){2-3}\cmidrule(lr){4-5}
Fixed probe minus & Chosen & bge-large & Chosen & bge-large \\
\midrule
\texttt{sms\_spam} & $+0.002$ & $+0.014$ & $+0.001$ & $+0.008$ \\
\texttt{email\_spam} & $+0.009$ & $+0.014$ & $+0.003$ & $+0.006$ \\
\texttt{toxic} & $+0.061$ & $+0.085$ & $+0.003$ & $+0.027$ \\
\texttt{insult} & $+0.051$ & $+0.036$ & $+0.018$ & $-0.001$ \\
\texttt{positive} & $+0.034$ & $-0.065$ & $+0.001$ & $-0.016$ \\
\texttt{news\_world} & $+0.045$ & $+0.025$ & $+0.011$ & $+0.010$ \\
\texttt{news\_sports} & $+0.073$ & $+0.007$ & $+0.013$ & $+0.001$ \\
\texttt{news\_business} & $+0.063$ & $+0.048$ & $+0.005$ & $+0.016$ \\
\texttt{news\_scitech} & $+0.053$ & $+0.037$ & $+0.014$ & $+0.014$ \\
\midrule
Mean, nine labels & $+0.044$ & $+0.022$ & $+0.008$ & $+0.007$ \\
Without SMS Spam & $+0.049$ & $+0.023$ & $+0.008$ & $+0.007$ \\
Without Enron & $+0.048$ & $+0.023$ & $+0.008$ & $+0.007$ \\
Without Civil Comments & $+0.040$ & $+0.011$ & $+0.007$ & $+0.006$ \\
Without SST-2 & $+0.045$ & $+0.033$ & $+0.009$ & $+0.010$ \\
Without AG News & $+0.032$ & $+0.017$ & $+0.005$ & $+0.005$ \\
\bottomrule
\end{tabular}
\end{table}

\begin{table}[!htbp]
\centering
\caption{How stable are the Fixed probe's leads at 48 labels? AUROC of the Fixed probe minus each method: mean over valid draws, labels and folds, then the smallest and largest value over the five folds, over the means that leave out one source (on the new data, one dataset) or one label, and over single labels. SD: median standard deviation of the difference between valid draws of the same label and fold. The rows for the new datasets against Chosen and bge-large are the planned contrasts. Draws in different folds share records, so these ranges are descriptive and we give no interval.}
\label{tab:budget_stability}
\scriptsize\setlength{\tabcolsep}{3pt}
\begin{tabular}{lcccccccc}
\toprule
Fixed probe & & & Leave one & Leave one & & Labels & Draws & SD between \\
minus & Mean & Folds & source out & label out & Single labels & ahead & ahead & draws \\
\midrule
\multicolumn{9}{l}{\emph{Main benchmark, nine labels}} \\
Chosen & $+0.044$ & $+0.031$, $+0.056$ & $+0.032$, $+0.049$ & $+0.040$, $+0.049$ & $+0.002$, $+0.073$ & 9 of 9 & 176 of 202 & 0.034 \\
bge-large & $+0.022$ & $+0.014$, $+0.031$ & $+0.011$, $+0.033$ & $+0.015$, $+0.033$ & $-0.065$, $+0.085$ & 8 of 9 & 169 of 202 & 0.020 \\
Zero-shot & $+0.006$ & $-0.001$, $+0.014$ & $+0.000$, $+0.017$ & $+0.003$, $+0.017$ & $-0.077$, $+0.031$ & 8 of 9 & 149 of 202 & 0.015 \\
\midrule
\multicolumn{9}{l}{\emph{TREC and emotion, eight labels}} \\
Chosen & $+0.030$ & $+0.028$, $+0.035$ & $+0.024$, $+0.042$ & $+0.023$, $+0.039$ & $-0.027$, $+0.079$ & 6 of 8 & 111 of 167 & 0.041 \\
bge-large & $+0.026$ & $+0.013$, $+0.033$ & $+0.026$, $+0.027$ & $+0.021$, $+0.034$ & $-0.032$, $+0.063$ & 7 of 8 & 130 of 167 & 0.029 \\
Zero-shot & $-0.035$ & $-0.050$, $-0.022$ & $-0.046$, $-0.029$ & $-0.045$, $-0.025$ & $-0.105$, $+0.032$ & 1 of 8 & 49 of 167 & 0.036 \\
\bottomrule
\end{tabular}
\end{table}

\paragraph{Two new datasets.} The main small-budget result was known when we planned this test, but no score on the new datasets was; the plan is in the released code. We drew 4,000 records each from TREC question types \citep{li-roth-2002-learning} and TweetEval emotion \citep{barbieri2020tweeteval,mohammad-etal-2018-semeval}, with one head per class of at least 2\% prevalence (five and four heads), and used the folds, draws, validity rule, 256-token limit and fitting code of the main budget experiment. The rule: a lead replicates if it averages at least 0.01 AUROC over labels at 48 labels and is positive in all five folds and on both datasets. It applied to the Chosen probe and the embeddings; the comparison with zero-shot prompting was planned as descriptive. At 48 labels 181 of 225 draws were valid; \texttt{optimism} (9\% positives) had no valid draw in one fold and is left out, which leaves eight labels and 167 draws. On these draws the Fixed probe is ahead of the Chosen probe in 111, of the embeddings in 130 and of zero-shot prompting in 49. The lead over the Chosen probe is not uniform: two TREC labels go the other way (Table~\ref{tab:budget_new}). Mean AUROC at 48 labels is 0.852 for the Fixed probe, 0.822 for the Chosen probe, 0.826 for the embeddings and 0.887 for zero-shot prompting, and mean ECE is 0.112, 0.111, 0.112 and 0.119. Each zero-shot question was written once and not tuned; we did not check whether the backbone saw these public datasets in pretraining, which could favour zero-shot prompting. Across the five folds, the Fixed probe's mean lead at 48 labels ranges from 0.028 to 0.035 over the Chosen probe and from 0.013 to 0.033 over the embeddings, and it trails zero-shot prompting by 0.022 to 0.050.

\begin{table}[!htbp]
\centering
\caption{Small label budgets on two new datasets: Fixed probe minus each method in test AUROC, averaged over the valid draws of a fold and then over folds; the last row gives each of the eight labels equal weight. Datasets, labels, contrasts and decision rule were fixed before any score was computed.}
\label{tab:budget_new}
\small\setlength{\tabcolsep}{5pt}
\begin{tabular}{lcccccc}
\toprule
 & \multicolumn{3}{c}{48 labels} & \multicolumn{3}{c}{192 labels} \\
\cmidrule(lr){2-4}\cmidrule(lr){5-7}
Fixed probe minus & Chosen & bge-large & Zero-shot & Chosen & bge-large & Zero-shot \\
\midrule
TREC, \texttt{entity} & $+0.023$ & $+0.051$ & $-0.001$ & $+0.000$ & $+0.059$ & $+0.110$ \\
TREC, \texttt{description} & $-0.015$ & $+0.063$ & $+0.032$ & $-0.013$ & $+0.053$ & $+0.093$ \\
TREC, \texttt{human} & $+0.059$ & $+0.020$ & $-0.004$ & $-0.002$ & $+0.009$ & $+0.041$ \\
TREC, \texttt{location} & $+0.079$ & $-0.032$ & $-0.065$ & $+0.001$ & $+0.002$ & $+0.015$ \\
TREC, \texttt{number} & $-0.027$ & $+0.028$ & $-0.105$ & $+0.004$ & $+0.014$ & $-0.001$ \\
Emotion, \texttt{anger} & $+0.042$ & $+0.028$ & $-0.025$ & $+0.011$ & $+0.000$ & $+0.011$ \\
Emotion, \texttt{joy} & $+0.045$ & $+0.025$ & $-0.036$ & $+0.013$ & $+0.003$ & $+0.002$ \\
Emotion, \texttt{sadness} & $+0.038$ & $+0.026$ & $-0.077$ & $+0.001$ & $+0.018$ & $-0.005$ \\
\midrule
Mean, TREC & $+0.024$ & $+0.026$ & $-0.029$ & $-0.002$ & $+0.027$ & $+0.052$ \\
Mean, Emotion & $+0.042$ & $+0.027$ & $-0.046$ & $+0.009$ & $+0.007$ & $+0.003$ \\
Mean, all eight labels & $+0.030$ & $+0.026$ & $-0.035$ & $+0.002$ & $+0.020$ & $+0.033$ \\
\bottomrule
\end{tabular}
\end{table}

\FloatBarrier
\section{Robustness of the main comparisons and operational metrics}
\label{app:robust}
Table~\ref{tab:robust} repeats the primary main-benchmark contrasts with each source's labels left out of the average (nothing is retrained), and with the alternative interval denominator; Table~\ref{tab:operational} gives paired PR-AUC, F1 and Brier differences against the ModernBERT variants and the sentence embeddings (LoRA in Appendix~\ref{app:lora}). Positive differences favour the Chosen probe, except for Brier, where lower is better, so negative differences favour the probe.

Four further details complete Section~\ref{sec:results}. On the video subset, preferring the deepest instead of the shallowest layer on ties raised F1 by 0.100 [0.018, 0.182]. On the test records of the other four main-benchmark sources, the Fixed probe, both TF-IDF variants and the embeddings fire on 20\% to 24\% on average, against 23\% for the Chosen probe, and \texttt{email\_spam} fires on 64\% to 87\% of non-Enron texts for these methods; these are firing rates, not false-positive rates. On the mostly rare GoEmotions labels mean F1 is only 0.37 to 0.45 for the methods of Table~\ref{tab:e3} that cover all 18, and the encoder's is higher than the Chosen probe's by 0.023 [0.003, 0.042]. On ECtHR, limiting the tuned TF-IDF to the probe's 2,048 tokens, which cut 36\% of the cases, costs it 0.007 [0.004, 0.010] AUROC, and the fine-tuned encoder and the Chosen probe differ by 0.003 [$-$0.010, 0.016].

The corrected intervals use the variance $\hat\sigma^2 (1/5 + n_{\text{test}}/n_{\text{train}})$ of the five fold-level differences, with the ratio averaged over folds, and a $t$ quantile with 4 degrees of freedom \citep{nadeau2003inference}. The ratio counts training records only (0.358 on the main benchmark). Counting all development records (train, val and calib; 0.250) narrows the intervals by about 10\% and changes none of the four primary conclusions (Table~\ref{tab:robust}), but it would put the joint encoder's lead over the Chosen probe just above zero (0.0097 [0.0004, 0.0191]), so borderline secondary results depend on this convention.
\paragraph{Weighting.} The joint encoder's lead over the probes depends on the weighting. Without the rare label \texttt{obscene} the joint encoder differs from the Chosen probe by 0.001 [$-$0.007, 0.009] and from the Fixed one by $-$0.000 [$-$0.004, 0.004]. With equal weight per source dataset the order reverses: 0.964 for the Fixed probe, 0.963 for the Chosen one and 0.962 for the joint encoder, which then trails the Chosen probe by 0.002 [$-$0.006, 0.009] and the Fixed one by 0.0027 [0.0002, 0.0052] (unadjusted).

\paragraph{Heads on other sources.} Besides \texttt{email\_spam} (Section~\ref{sec:crosssource}), the heads that fire most often on other sources are \texttt{positive} (42\%) and \texttt{news\_scitech} (41\%). Some of these texts may truly be positive for the head, and for others the task is undefined.

\paragraph{Where the methods differ.} Averaged over folds, the probe's lead over the tuned TF-IDF is largest on \texttt{positive} (0.962 against 0.725), \texttt{toxic} (0.886 against 0.809) and \texttt{insult} (0.862 against 0.818); on the spam labels and \texttt{identity\_attack} the two are within 0.003, and TF-IDF is ahead on \texttt{obscene} (0.836 against 0.830). The per-label ModernBERT is ahead of the Chosen probe on \texttt{insult} (+0.051), \texttt{toxic} (+0.033) and \texttt{obscene} (+0.041), and behind on \texttt{positive} ($-$0.041) and \texttt{identity\_attack} ($-$0.027); the other six labels are within 0.008. \texttt{obscene} and \texttt{identity\_attack} have only 14 to 38 test positives per fold, so their per-label differences are noisy. SST-2 contributes about half of the lead over the tuned TF-IDF: without it the lead is 0.023 [0.004, 0.042]; dropping any other source leaves 0.046 to 0.051 (Table~\ref{tab:robust}). The ModernBERT variants' observed AUROC leads come from Civil Comments: without its four labels the per-source and the joint encoder each trail the Chosen probe by 0.010 [0.004, 0.016]. The joint encoder gains most on \texttt{obscene} (0.927 against 0.830 for the probe) and trails most on \texttt{positive} (0.919 against 0.962).

ECE, here and throughout, uses ten equal-width probability bins, each bin's absolute gap between mean predicted probability and observed frequency weighted by its share of test records \citep{guo2017calibration}.
\begin{table}[!htbp]
\centering
\caption{Main benchmark, Chosen probe minus baseline, AUROC, corrected 95\% intervals; last row: Holm-adjusted $p$-values of the primary family.}
\label{tab:robust}
\scriptsize\setlength{\tabcolsep}{3pt}
\begin{tabular}{lcccc}
\toprule
Labels & TF-IDF, tuned & Zero-shot & bge-large & ModernBERT, per source \\
\midrule
All 11 & $+0.042$ [$+0.020$, $+0.065$] & $+0.061$ [$+0.047$, $+0.074$] & $+0.009$ [$-0.005$, $+0.024$] & $-0.005$ [$-0.018$, $+0.007$] \\
No SMS Spam (10) & $+0.047$ [$+0.022$, $+0.071$] & $+0.064$ [$+0.048$, $+0.079$] & $+0.010$ [$-0.006$, $+0.026$] & $-0.006$ [$-0.021$, $+0.009$] \\
No Enron (10) & $+0.046$ [$+0.022$, $+0.071$] & $+0.064$ [$+0.050$, $+0.079$] & $+0.010$ [$-0.007$, $+0.026$] & $-0.006$ [$-0.020$, $+0.007$] \\
No Civil Comments (7) & $+0.050$ [$+0.038$, $+0.062$] & $+0.030$ [$+0.017$, $+0.042$] & $+0.005$ [$-0.003$, $+0.012$] & $+0.010$ [$+0.004$, $+0.016$] \\
No SST-2 (10) & $+0.023$ [$+0.004$, $+0.042$] & $+0.066$ [$+0.054$, $+0.078$] & $+0.011$ [$-0.003$, $+0.025$] & $-0.010$ [$-0.024$, $+0.004$] \\
No AG News (7) & $+0.051$ [$+0.017$, $+0.086$] & $+0.074$ [$+0.061$, $+0.087$] & $+0.010$ [$-0.009$, $+0.029$] & $-0.011$ [$-0.029$, $+0.006$] \\
All 11, ratio 0.25\textsuperscript{a} & $+0.042$ [$+0.022$, $+0.063$] & $+0.061$ [$+0.049$, $+0.072$] & $+0.009$ [$-0.004$, $+0.022$] & $-0.005$ [$-0.017$, $+0.006$] \\
\midrule
Holm $p$, all 11 & 0.019 & 0.001 & 0.301 & 0.307 \\
\bottomrule
\end{tabular}
\\[2pt]\textsuperscript{a}\,Interval ratio $n_{\text{test}}/n_{\text{train+val+calib}}$ instead of $n_{\text{test}}/n_{\text{train}}$.

\end{table}
\begin{table}[!htbp]
\centering
\caption{Chosen probe minus baseline, paired over five folds, corrected 95\% intervals.}
\label{tab:operational}
\scriptsize
\begin{tabular}{llccc}
\toprule
Dataset & Baseline & PR-AUC & F1 & Brier $\downarrow$ \\
\midrule
Main (11) & ModernBERT, per label & $-0.022$ [$-0.043$, $-0.001$] & $-0.017$ [$-0.055$, $+0.020$] & $-0.000$ [$-0.006$, $+0.005$] \\
 & ModernBERT, per source & $-0.024$ [$-0.068$, $+0.019$] & $-0.021$ [$-0.061$, $+0.019$] & $-0.000$ [$-0.007$, $+0.007$] \\
 & ModernBERT, joint & $-0.029$ [$-0.085$, $+0.027$] & $-0.015$ [$-0.053$, $+0.022$] & $+0.001$ [$-0.005$, $+0.007$] \\
 & bge-large & $+0.015$ [$-0.015$, $+0.044$] & $+0.018$ [$-0.037$, $+0.074$] & $-0.004$ [$-0.010$, $+0.002$] \\
GoEmotions (18) & ModernBERT, multi-task & $-0.019$ [$-0.042$, $+0.003$] & $-0.023$ [$-0.042$, $-0.003$] & $+0.002$ [$+0.001$, $+0.002$] \\
 & bge-large & $+0.067$ [$+0.037$, $+0.098$] & $+0.051$ [$+0.020$, $+0.081$] & $-0.003$ [$-0.004$, $-0.002$] \\
ECtHR (8) & ModernBERT, multi-task & $-0.004$ [$-0.052$, $+0.044$] & $-0.024$ [$-0.064$, $+0.016$] & $+0.001$ [$-0.001$, $+0.003$] \\
 & bge-large & $+0.076$ [$+0.034$, $+0.118$] & $+0.079$ [$+0.032$, $+0.125$] & $-0.012$ [$-0.015$, $-0.010$] \\
Irony (1) & ModernBERT, per label & $+0.025$ [$+0.006$, $+0.045$] & $+0.021$ [$-0.019$, $+0.061$] & $-0.011$ [$-0.021$, $-0.001$] \\
 & bge-large & $+0.090$ [$+0.060$, $+0.120$] & $+0.070$ [$+0.050$, $+0.090$] & $-0.041$ [$-0.051$, $-0.032$] \\
\bottomrule
\end{tabular}

\end{table}

\FloatBarrier
\section{Layer-and-pooling ablation, shared depth cap, cost of new heads, and calibration maps}
\label{app:ablation}
These analyses use the cached features of the five folds. Table~\ref{tab:ablation} crosses a fixed and a selected layer with a fixed and a selected pooling (Section~\ref{sec:failures}). The Chosen banks outside the three multi-head text datasets stopped early: the one-head irony banks at layer 18 or 22, the image banks at layer 14 or 22 of 28 and the video banks at layer 14 or 20. Reading the shallowest layer at the answer token alone was clearly worse on the main benchmark ($-$0.015) and on GoEmotions ($-$0.018).

\paragraph{One shared layer.} Table~\ref{tab:depthcap} reads every main-benchmark head from one shared layer (last+mean pooling), and Table~\ref{tab:depthcap-shared} does the same on GoEmotions and ECtHR. The Shared layer rule chose layer 18, the shallowest extracted, on four folds and layer 22 on one on the main benchmark; layer 18 on two folds and 22 on three on GoEmotions; and layer 18 on two folds and 25 on three on ECtHR. Averaged over folds, seven labels lose more than 0.01 AUROC against full depth: \texttt{news\_business} ($-$0.019), \texttt{identity\_attack} ($-$0.018) and \texttt{news\_scitech} ($-$0.011) on the main benchmark, \texttt{caring} ($-$0.028), \texttt{joy} ($-$0.018) and \texttt{disappointment} ($-$0.011) on GoEmotions, and Article~8 ($-$0.011) on ECtHR; the largest gains are on \texttt{obscene} ($+$0.026), \texttt{approval} ($+$0.024) and \texttt{realization} ($+$0.023). The median label changes by $-$0.002, $-$0.000 and $-$0.003 on the three datasets. These are the extremes of 37 noisy differences and carry no intervals.

\paragraph{A limit on every head.} Table~\ref{tab:depthrules} compares the shared layer with rules that apply the same tolerance to each head. Averaged over folds, 10 of 37 labels lose more than 0.005 test AUROC (7 more than 0.01) when only the mean must stay within the tolerance. When every head must, none of the 19 labels of the main benchmark and ECtHR does; on GoEmotions this rule always kept full depth, so its 18 labels cannot lose anything. Averages over folds hide single losses, so we also count label--fold pairs. With the limit on the mean, 65 of 185 pairs lose more than 0.005 and 42 more than 0.01 (22 of 55 on the main benchmark, 28 of 90 on GoEmotions and 15 of 40 on ECtHR above 0.005), at worst 0.068. With the limit on every head, 9 of the 87 pairs in folds that stopped early lose more than 0.005 and 6 more than 0.01, at worst 0.045. A fixed layer 25 has 41 of 185 pairs above 0.005 and 19 above 0.01. A fixed layer 18, 22, 25, 29 or 32 on every fold gives 16, 12, 8, 1 and 0 labels that lose more than 0.005 averaged over folds, and 7, 7, 2, 0 and 0 that lose more than 0.01.

\paragraph{How much of this is noise?} In a later check, with its reading rules written down before the run, we kept the fitted heads, resampled the val and test records of each fold 1,000 times in the whole groups used for the splits (near-duplicates and, on GoEmotions, threads), with the same resample for every label and layer, and centred each head's AUROC difference to full depth on its observed value, so that no layer truly differs from full depth. $C$ is not chosen again, and resamples that leave a label without one of its classes are dropped. For the label counts, each resample's differences are averaged over the five folds, which gives a distribution of counts per dataset; the three distributions are then combined as independent, so the totals are finer than 1,000 resamples alone would give. Training variability, the overlap between training sets and the choice of these thresholds after earlier results are not covered. For the test losses, each fold's stopping layer is held at the one the mean rule had chosen; for the behaviour of the rules, each rule is applied anew to every val resample. At the layers of the mean rule, noise alone then gives on average 5.7 labels above 0.005 and 2.0 above 0.01, with 95th percentiles of 9 and 4, against 10 and 7 observed; by our rule there are more losses than noise explains, the first count only just. This concerns the number of labels, not which of them truly lose. Validation noise also limits the rules themselves. With no true difference, the limit on the mean lets the bank stop early in over 99\% of the resamples, but the limit on every head in only 45\% on the main benchmark, 2\% on GoEmotions and 59\% on ECtHR. With 18 heads, some with few positive val records, one of them almost always fails by chance, so the full depth that this rule keeps on GoEmotions says little about the layers.

\paragraph{How often is a whole bank affected?} A user deploys one bank, and one bad label can be enough to reject it. Table~\ref{tab:bank_risk} therefore counts the banks with at least one label that loses more than a limit. We knew the observed counts, but not the noise level, when we wrote down the rule for reading them: a count is larger than noise only if it is above the 95th percentile of the same resampling. With the limit on the mean, 14 of 15 banks have a label that loses more than 0.01. But a bank has 8 to 18 chances of an unlucky label, and noise alone would give 11.6 such banks (95th percentile 14), so this count is not evidence of true losses. At 0.02 it is: 11 banks against 7.0 (10). With the limit on every head, 4 of the 9 banks that stopped early have a label above 0.01 and 2 above 0.02, both within noise, as are all counts for layers 25, 29 and 32 on every fold; layers 18 and 22 exceed it at 0.01, and layer 22 also at 0.02. ``Within noise'' does not mean safe: with test sets of this size, losses of 0.01 on single labels cannot be told from chance. A user who needs a limit on every label needs more test records for the rare labels.

\paragraph{F1 and probability quality.} The depth rules look only at AUROC. In a later check, with its rule for reading the intervals written down before the run, we compared F1, Brier score and log-loss of the one-layer banks with full depth (Table~\ref{tab:depthquality}). Every layer has its own Platt map and threshold. For neither rule does an interval for F1 or Brier score exclude zero. With the limit on the mean, log-loss is worse on the main benchmark, and the observed F1 is lower by 0.012 there and by 0.009 on GoEmotions. Layer 22 on every fold has a worse Brier score and log-loss on the main benchmark and a worse log-loss on ECtHR. Layers 25 and 29 have a slightly better Brier score and log-loss than full depth on GoEmotions, and show no loss whose interval excludes zero on any dataset. A wide interval that includes zero is not evidence that quality is preserved.

\paragraph{Other tolerances and Qwen4.} The size of the savings depends on the tolerance: with 0, 0.0025 and 0.01 instead of 0.005, limiting the mean takes 60\%, 54\% and 50\% of the full-depth time on the main benchmark, 64\%, 60\% and 55\% on GoEmotions and 92\%, 75\% and 54\% on ECtHR, whereas limiting every head takes 100\%, 96\% and 76\%, 100\%, 100\% and 89\%, and 100\%, 98\% and 81\%. Limiting every head thus always costs more, but on ECtHR the gap almost closes at a tolerance of 0, and at 0.01 the stricter rule saves up to 24\%. On GoEmotions with Qwen4-35B-A3B (Appendix~\ref{app:qwen4}) the limit on the mean chose layer 20 of 40 on every fold, and test AUROC differed from full depth by $+$0.006 [$-$0.005, 0.017].

\paragraph{Cost of new heads.} Table~\ref{tab:addcost} times fitting new heads on fold 0: time on a 4-core cloud CPU with nothing else running, features already cached, so the forward passes that fill the cache are not included; the probe's cache holds six layers (551~MB for 8,960 texts; 92~MB for one layer) and the embeddings 37~MB. The one and ten heads are the first one and ten benchmark tasks; the TF-IDF time includes vectorising the texts and fitting the calibration, but not the F1 threshold.

\paragraph{Calibration maps.} Table~\ref{tab:calibmaps} compares calibration maps fitted on calib for the Fixed probe. Platt scaling lowered the Fixed probe's ECE on CIFAR-10 (0.047 to 0.011) and the video subset (0.113 to 0.045), with intervals that exclude zero. On the main benchmark Platt scaling took ECE from 0.043 to 0.031 ($-$0.012 [$-$0.033, 0.010]), and it changed ECE by about 0.002 or less on GoEmotions and irony. Isotonic regression had a lower ECE than Platt scaling on the main benchmark (0.028 against 0.031) but twice its log-loss (0.364 against 0.182), and its log-loss was higher on all five datasets. No map had the lowest ECE everywhere, so the map should be chosen without test data and not on ECE alone. Undamped Newton steps for Platt scaling diverged on one of 65 score sets in an earlier run; the damped fit of Appendix~\ref{app:platt} did not fail on any.
\begin{table}[!htbp]
\centering
\caption{Which choice matters: each arm minus the Fixed probe (full depth, last+mean pooling), mean over heads, corrected 95\% intervals over five folds (exploratory, not adjusted for multiplicity). ``chosen'' uses the rule of Section~\ref{sec:method} (layer chosen with last+mean: the Layer-only probe; both chosen: the Chosen probe); ``best val'' takes the highest val AUROC (to $10^{-4}$) over all candidates, with ties going to the deepest layer and then to last, mean, last+mean (the tie experiment of Section~\ref{sec:failures}; the \texttt{argmax} arm in the released files does not round and breaks pooling ties in another order, and is not used here). Video is shown in F1 because its AUROC is saturated. ``Identical'': last+mean was chosen on every fold.}
\label{tab:ablation}
\scriptsize\setlength{\tabcolsep}{3pt}
\begin{tabular}{llcccc}
\toprule
Layer & Pooling & Main, AUROC & GoEmotions, AUROC & Irony, AUROC & Video, F1 \\
\midrule
chosen & last+mean & $+0.002$ [$-0.005$, $+0.009$] & $+0.004$ [$-0.002$, $+0.010$] & $+0.012$ [$+0.003$, $+0.021$] & $-0.029$ [$-0.078$, $+0.021$] \\
full & chosen & $-0.005$ [$-0.013$, $+0.003$] & $-0.004$ [$-0.011$, $+0.003$] & identical & $-0.004$ [$-0.049$, $+0.041$] \\
chosen & chosen & $+0.001$ [$-0.011$, $+0.012$] & $-0.000$ [$-0.008$, $+0.007$] & $+0.011$ [$-0.001$, $+0.023$] & $-0.104$ [$-0.183$, $-0.025$] \\
best val & best val & $-0.000$ [$-0.005$, $+0.005$] & $+0.001$ [$-0.008$, $+0.010$] & $+0.011$ [$+0.001$, $+0.021$] & $-0.004$ [$-0.049$, $+0.041$] \\
full & last & $-0.004$ [$-0.010$, $+0.002$] & $-0.011$ [$-0.015$, $-0.008$] & $-0.021$ [$-0.040$, $-0.003$] & $-0.004$ [$-0.049$, $+0.041$] \\
shallowest & last & $-0.015$ [$-0.024$, $-0.006$] & $-0.018$ [$-0.034$, $-0.002$] & $+0.000$ [$-0.025$, $+0.025$] & $-0.106$ [$-0.180$, $-0.032$] \\
\midrule
\multicolumn{2}{l}{Fixed probe} & 0.944 & 0.888 & 0.842 & 0.958 \\
\bottomrule
\end{tabular}

\end{table}
\begin{table}[!htbp]
\centering
\caption{One layer for all heads, main benchmark: mean $\pm$ standard deviation over five folds, corrected 95\% intervals for the difference from full depth, and batch-amortised backbone time on one T4, measured for each layer. Last row: Shared layer, chosen per fold; its time is estimated by averaging the measured times of the layers chosen in the five folds.}
\label{tab:depthcap}
\small
\begin{tabular}{lccc}
\toprule
Layer for all heads & Test AUROC & Minus full depth & ms per text \\
\midrule
18 & $0.943 \pm 0.005$ & $-0.001$ [$-0.009$, $+0.006$] & 57.13 \\
22 & $0.943 \pm 0.006$ & $-0.002$ [$-0.013$, $+0.010$] & 68.74 \\
25 & $0.948 \pm 0.007$ & $+0.003$ [$-0.005$, $+0.012$] & 77.61 \\
29 & $0.948 \pm 0.007$ & $+0.003$ [$-0.004$, $+0.011$] & 90.77 \\
32 & $0.947 \pm 0.007$ & $+0.003$ [$-0.001$, $+0.007$] & 99.53 \\
36 & $0.944 \pm 0.006$ & -- & 112.33 \\
\midrule
Shared layer (per fold) & $0.943 \pm 0.005$ & $-0.002$ [$-0.009$, $+0.006$] & 59.45 \\
\bottomrule
\end{tabular}

\end{table}
\begin{table}[!htbp]
\centering
\caption{One layer for all heads on GoEmotions and ECtHR, where every record carries every label: mean test AUROC over five folds, corrected 95\% intervals for the difference from full depth (exploratory, not adjusted for multiplicity), and end-to-end time per record on one T4 (ms; trained banks of fold 0, Table~\ref{tab:serve}). Last row: Shared layer, chosen per fold on val; its time is estimated by averaging the fold-0 timings of the layers chosen in the five folds.}
\label{tab:depthcap-shared}
\scriptsize\setlength{\tabcolsep}{3pt}
\resizebox{\linewidth}{!}{%
\begin{tabular}{lcccccc}
\toprule
 & \multicolumn{3}{c}{GoEmotions (18 heads)} & \multicolumn{3}{c}{ECtHR (8 heads)} \\
\cmidrule(lr){2-4}\cmidrule(lr){5-7}
Layer for all heads & AUROC & Minus full depth & ms & AUROC & Minus full depth & ms \\
\midrule
18 & $0.884$ & $-0.004$ [$-0.014$, $+0.006$] & 14.7 & $0.925$ & $-0.006$ [$-0.013$, $+0.002$] & 552.3 \\
22 & $0.891$ & $+0.003$ [$-0.000$, $+0.007$] & 18.3 & $0.922$ & $-0.009$ [$-0.016$, $-0.001$] & 675.5 \\
25 & $0.895$ & $+0.007$ [$+0.001$, $+0.012$] & 20.4 & $0.928$ & $-0.003$ [$-0.009$, $+0.003$] & 762.3 \\
29 & $0.895$ & $+0.007$ [$+0.002$, $+0.013$] & 23.7 & $0.933$ & $+0.002$ [$-0.002$, $+0.007$] & 886.5 \\
32 & $0.891$ & $+0.003$ [$-0.003$, $+0.009$] & 26.7 & $0.931$ & $+0.000$ [$-0.006$, $+0.007$] & 979.3 \\
36 & $0.888$ & -- & 29.2 & $0.931$ & -- & 1094.3 \\
\midrule
Shared layer (per fold) & $0.888$ & $+0.000$ [$-0.009$, $+0.010$] & 16.8 & $0.927$ & $-0.004$ [$-0.014$, $+0.006$] & 678.3 \\
\bottomrule
\end{tabular}}
\end{table}

\begin{table}[!htbp]
\centering
\caption{Which part of the shared rule saves time? Every rule uses last+mean pooling and a tolerance of 0.005 val AUROC. \emph{Bootstrap bound}: our selector, one layer per head (Layer-only). \emph{Point estimate}: each head takes the shallowest layer whose own val AUROC is at most 0.005 below its full-depth value. \emph{One layer, every head within tolerance}: the shallowest single layer that passes this test for every head. \emph{One layer, mean within tolerance}: the same test on the mean over heads (Shared layer). Bank depth: the deepest layer any head reads (of 36). Time: estimated share of the full-depth end-to-end time, from the fold-0 timings of Table~\ref{tab:serve} at the bank depths. Corrected 95\% intervals over five folds (exploratory, not adjusted for multiplicity).}
\label{tab:depthrules}
\scriptsize\setlength{\tabcolsep}{4pt}
\begin{tabular}{llcccc}
\toprule
Dataset & Layer chosen & Bank depth, folds 0--4 & AUROC & Minus full depth & Time \\
\midrule
Main (11) & Per head, bootstrap bound & 36, 36, 36, 36, 36 & $0.946$ & $+0.002$ [$-0.005$, $+0.009$] & 100\% \\
 & Per head, point estimate & 32, 32, 29, 29, 29 & $0.945$ & $+0.001$ [$-0.008$, $+0.009$] & 84\% \\
 & One layer, every head within tolerance & 32, 32, 29, 29, 29 & $0.947$ & $+0.003$ [$-0.005$, $+0.010$] & 84\% \\
 & One layer, mean within tolerance & 18, 18, 18, 18, 22 & $0.943$ & $-0.002$ [$-0.009$, $+0.006$] & 52\% \\
\addlinespace
GoEmotions (18) & Per head, bootstrap bound & 36, 36, 36, 36, 36 & $0.892$ & $+0.004$ [$-0.002$, $+0.010$] & 100\% \\
 & Per head, point estimate & 36, 29, 32, 32, 36 & $0.890$ & $+0.002$ [$-0.004$, $+0.008$] & 93\% \\
 & One layer, every head within tolerance & 36, 36, 36, 36, 36 & $0.888$ & full depth & 100\% \\
 & One layer, mean within tolerance & 18, 22, 22, 18, 22 & $0.888$ & $+0.000$ [$-0.009$, $+0.010$] & 58\% \\
\addlinespace
ECtHR (8) & Per head, bootstrap bound & 36, 36, 36, 36, 36 & $0.930$ & $-0.000$ [$-0.004$, $+0.003$] & 100\% \\
 & Per head, point estimate & 29, 36, 32, 29, 32 & $0.928$ & $-0.003$ [$-0.011$, $+0.006$] & 88\% \\
 & One layer, every head within tolerance & 29, 36, 32, 32, 32 & $0.931$ & $+0.000$ [$-0.006$, $+0.006$] & 90\% \\
 & One layer, mean within tolerance & 25, 25, 18, 25, 18 & $0.927$ & $-0.004$ [$-0.014$, $+0.006$] & 62\% \\
\bottomrule
\end{tabular}
\end{table}

\begin{table}[!htbp]
\centering
\caption{How often does a whole bank contain a label that got worse? One bank per dataset and fold (15 in all: main benchmark, GoEmotions, ECtHR; exploratory). ``Observed'': banks with at least one label whose test AUROC is more than 0.01 (or 0.02) below full depth. ``Noise'': the mean number of such banks when no label truly differs from full depth (1,000 centred resamples of the test records, heads as fitted); ``95\%'': the 95th percentile of that number. An observed count above it is more than test-sample noise explains. ``Worst label'': the largest loss of any label in any bank. Banks that keep full depth cannot lose anything.}
\label{tab:bank_risk}
\small\setlength{\tabcolsep}{4pt}
\begin{tabular}{lcccccccc}
\toprule
 & & \multicolumn{3}{c}{A label loses $>$0.01} & \multicolumn{3}{c}{A label loses $>$0.02} & \\
\cmidrule(lr){3-5}\cmidrule(lr){6-8}
Stopping layer & Stop early & Observed & Noise & 95\% & Observed & Noise & 95\% & Worst label \\
\midrule
Limit on the mean & 15 & 14 & 11.6 & 14 & 11 & 7.0 & 10 & $-0.068$ \\
Limit on every head & 9 & 4 & 2.8 & 5 & 2 & 1.0 & 2 & $-0.045$ \\
\midrule
Layer 18 on every fold & 15 & 15 & 12.0 & 14 & 10 & 7.8 & 10 & $-0.080$ \\
Layer 22 on every fold & 15 & 15 & 11.9 & 14 & 14 & 7.1 & 10 & $-0.048$ \\
Layer 25 on every fold & 15 & 10 & 10.1 & 13 & 8 & 5.2 & 8 & $-0.053$ \\
Layer 29 on every fold & 15 & 7 & 8.2 & 11 & 2 & 3.0 & 5 & $-0.045$ \\
Layer 32 on every fold & 15 & 5 & 5.5 & 8 & 2 & 1.6 & 4 & $-0.030$ \\
\bottomrule
\end{tabular}
\end{table}

\begin{table}[!htbp]
\centering
\caption{Does stopping early keep F1 and probability quality? One-layer banks minus full depth on the test folds, mean over heads, with corrected 95\% intervals over five folds (exploratory, not adjusted for multiplicity). Every layer has its own Platt map and F1 threshold, fitted on calib. For Brier score and log-loss, positive differences are losses.}
\label{tab:depthquality}
\footnotesize\setlength{\tabcolsep}{4pt}
\begin{tabular}{lccc}
\toprule
Stopping layer & F1 & Brier $\downarrow$ & Log-loss $\downarrow$ \\
\midrule
\multicolumn{4}{l}{\emph{Main benchmark}} \\
Limit on the mean & $-0.012$ [$-0.034$, $+0.011$] & $+0.0029$ [$-0.0012$, $+0.0070$] & $+0.0095$ [$+0.0019$, $+0.0171$] \\
Limit on every head & $+0.002$ [$-0.006$, $+0.010$] & $-0.0008$ [$-0.0030$, $+0.0014$] & $-0.0012$ [$-0.0068$, $+0.0044$] \\
Layer 18 & $-0.010$ [$-0.027$, $+0.007$] & $+0.0025$ [$-0.0021$, $+0.0071$] & $+0.0084$ [$-0.0005$, $+0.0172$] \\
Layer 22 & $-0.015$ [$-0.032$, $+0.002$] & $+0.0027$ [$+0.0003$, $+0.0050$] & $+0.0091$ [$+0.0053$, $+0.0129$] \\
Layer 25 & $-0.001$ [$-0.007$, $+0.004$] & $-0.0006$ [$-0.0037$, $+0.0024$] & $-0.0013$ [$-0.0081$, $+0.0054$] \\
Layer 29 & $-0.001$ [$-0.010$, $+0.008$] & $-0.0011$ [$-0.0037$, $+0.0015$] & $-0.0021$ [$-0.0092$, $+0.0051$] \\
Layer 32 & $+0.005$ [$-0.012$, $+0.022$] & $-0.0008$ [$-0.0028$, $+0.0013$] & $-0.0011$ [$-0.0066$, $+0.0044$] \\
\midrule
\multicolumn{4}{l}{\emph{GoEmotions}} \\
Limit on the mean & $-0.009$ [$-0.029$, $+0.010$] & $+0.0000$ [$-0.0005$, $+0.0006$] & $+0.0003$ [$-0.0022$, $+0.0027$] \\
Limit on every head & \multicolumn{3}{c}{full depth on every fold} \\
Layer 18 & $-0.015$ [$-0.047$, $+0.018$] & $+0.0003$ [$-0.0006$, $+0.0012$] & $+0.0016$ [$-0.0017$, $+0.0049$] \\
Layer 22 & $-0.010$ [$-0.020$, $+0.001$] & $-0.0001$ [$-0.0006$, $+0.0004$] & $-0.0005$ [$-0.0020$, $+0.0011$] \\
Layer 25 & $-0.002$ [$-0.020$, $+0.016$] & $-0.0006$ [$-0.0011$, $-0.0001$] & $-0.0025$ [$-0.0045$, $-0.0005$] \\
Layer 29 & $+0.000$ [$-0.020$, $+0.021$] & $-0.0005$ [$-0.0009$, $-0.0002$] & $-0.0025$ [$-0.0038$, $-0.0013$] \\
Layer 32 & $+0.008$ [$-0.005$, $+0.022$] & $-0.0002$ [$-0.0010$, $+0.0005$] & $-0.0010$ [$-0.0033$, $+0.0013$] \\
\midrule
\multicolumn{4}{l}{\emph{ECtHR}} \\
Limit on the mean & $+0.002$ [$-0.020$, $+0.024$] & $+0.0011$ [$-0.0025$, $+0.0048$] & $+0.0036$ [$-0.0062$, $+0.0134$] \\
Limit on every head & $+0.001$ [$-0.025$, $+0.026$] & $-0.0006$ [$-0.0032$, $+0.0021$] & $-0.0013$ [$-0.0082$, $+0.0056$] \\
Layer 18 & $-0.004$ [$-0.040$, $+0.032$] & $+0.0023$ [$-0.0008$, $+0.0054$] & $+0.0073$ [$-0.0017$, $+0.0162$] \\
Layer 22 & $-0.001$ [$-0.033$, $+0.032$] & $+0.0024$ [$-0.0003$, $+0.0051$] & $+0.0089$ [$+0.0013$, $+0.0164$] \\
Layer 25 & $+0.003$ [$-0.005$, $+0.010$] & $+0.0008$ [$-0.0006$, $+0.0021$] & $+0.0028$ [$-0.0003$, $+0.0059$] \\
Layer 29 & $+0.010$ [$-0.015$, $+0.035$] & $-0.0012$ [$-0.0030$, $+0.0007$] & $-0.0032$ [$-0.0080$, $+0.0016$] \\
Layer 32 & $+0.003$ [$-0.026$, $+0.033$] & $-0.0006$ [$-0.0031$, $+0.0019$] & $-0.0017$ [$-0.0089$, $+0.0055$] \\
\bottomrule
\end{tabular}
\end{table}

\begin{table}[!htbp]
\centering
\caption{Wall time to fit new heads on cached features, including the choice of $C$ (and of layer and pooling where stated) and Platt calibration; one run.}
\label{tab:addcost}
\small
\begin{tabular}{lcc}
\toprule
Method & 1 new head (s) & 10 new heads (s) \\
\midrule
bge-large + head & 0.2 & 2.9 \\
TF-IDF, tuned & 0.7 & 27.4 \\
Probe, Fixed & 1.1 & 23.3 \\
Probe, Chosen & 22.9 & 380.2 \\
\bottomrule
\end{tabular}

\end{table}
\begin{table}[!htbp]
\centering
\caption{Test ECE and log-loss of the Fixed probe by calibration map, mean over heads and five folds. Platt $-$ none: ECE, corrected 95\% interval. Log-loss uses natural logarithms and floors the probability of the observed outcome at $10^{-12}$, which bounds the penalty for the zeros and ones that isotonic regression returns.}
\label{tab:calibmaps}
\scriptsize\setlength{\tabcolsep}{3pt}
\begin{tabular}{lccccccccc}
\toprule
 & \multicolumn{5}{c}{ECE $\downarrow$} & \multicolumn{4}{c}{Log-loss $\downarrow$} \\
Dataset & None & Platt & Temperature & Isotonic & Platt $-$ none & None & Platt & Temperature & Isotonic \\
\midrule
Main (11) & 0.043 & 0.031 & 0.031 & 0.028 & $-0.012$ [$-0.033$, $+0.010$] & 0.201 & 0.182 & 0.197 & 0.364 \\
GoEmotions (18) & 0.013 & 0.014 & 0.013 & 0.014 & $+0.000$ [$-0.002$, $+0.002$] & 0.139 & 0.136 & 0.136 & 0.175 \\
Irony (1) & 0.033 & 0.035 & 0.036 & 0.044 & $+0.002$ [$-0.011$, $+0.016$] & 0.488 & 0.490 & 0.489 & 0.633 \\
CIFAR-10 (11) & 0.047 & 0.011 & 0.020 & 0.005 & $-0.036$ [$-0.062$, $-0.010$] & 0.065 & 0.020 & 0.049 & 0.053 \\
UCF101 (10) & 0.113 & 0.045 & 0.107 & 0.011 & $-0.068$ [$-0.079$, $-0.056$] & 0.231 & 0.058 & 0.232 & 0.121 \\
\bottomrule
\end{tabular}

\end{table}

\FloatBarrier
\section{Wording of the extraction prompt}
\label{app:prompt}
Does the shared state depend on the instruction? This ablation was added after the main results (exploratory). The main comparison, describe against classify with the Fixed probe, and its rule were written down before the runs: for this comparison, a gain or loss needs an absolute mean difference of at least 0.005 AUROC and a corrected 95\% interval that excludes zero; anything else is no clear difference.

\paragraph{Changes to the plan.} While the first arms were running, and before any score was seen, we added three arms, the comparisons for the three-pass average and a second criterion: a difference is practically nil only if its (unrounded) interval lies inside $\pm0.005$. The small-budget design was changed after the full-supervision results, but before any small-budget score was seen: the plan varied only the number of training labels, on five folds, whereas the reported runs count every labelled record and use fold 0 only. The other arms are secondary. The plan asked for a Holm adjustment over the secondary arms under full supervision; ours covers all ten comparisons with classify, including the main one. The plan also named GoEmotions and irony as a possible later stage, which we did not run.

\paragraph{Runs and results.} We re-extracted the main text benchmark with Qwen3-4B under nine other user messages and one three-pass average (which reuses three one-aspect messages), holding the chat template, the text and the read-out fixed (the one-word arm also changes the answer opener), and refitted the Fixed probe on the same five folds; re-extracting the classification prompt reproduced the stored AUROC in every fold. Table~\ref{tab:prompt} gives six of the eleven arms; the other five (classify by attributes, three one-aspect messages, one joint-aspect message) are in the repository with full results. The main comparison showed no clear difference (describe: $-0.003$ [$-0.011$, $0.005$]), so the data exclude neither losses up to 0.011 nor a gain of about 0.005. No arm met the criterion for a gain, and no arm differed significantly from the classification prompt after the Holm adjustment (smallest adjusted $p = 0.37$). The largest unadjusted signal was the one-aspect ``intent'' message, which was lower by 0.006 [0.001, 0.011] (unadjusted $p = 0.037$). Among the ten comparisons with classify, only classify-by-attributes was practically nil ($-0.001$ [$-0.002$, $0.001$]). Neither the verb ($-0.002$ [$-0.007$, $0.003$]) nor naming the attributes ($-0.001$ [$-0.005$, $0.002$]) had a significant effect (adjusted $p = 0.71$ for both, a separate family of two). The average of three one-aspect passes did not differ significantly from one pass that names all three aspects ($-0.000$ [$-0.003$, $0.002$]) or from the classification prompt ($-0.001$ [$-0.005$, $0.004$]); its observed AUROC was above that of each of its three parts, but only the difference from ``intent'' excludes zero (0.0049 [0.0036, 0.0062], unadjusted).

\paragraph{Few labels.} We saw some larger losses (fold 0 only, the label-budget routine of Section~\ref{sec:budget}: five attempted draws per label, a budget that counts train, val and calib records, bootstrap over labels, so these intervals do not include fold-to-fold variation and are not comparable to the corrected ones): at a budget of 192 labels per head, where all eleven labels had valid draws, the description prompt lost 0.006 [0.002, 0.011] and no instruction 0.015 [0.006, 0.025]. Under full supervision we therefore found no clear difference between the description and classification prompts; one model and one wording per arm do not show that wording never matters.

\begin{table}[!htbp]
\centering
\small
\caption{Extraction prompt, main text benchmark, Qwen3-4B, Fixed probe: mean test AUROC over five folds and the difference from the classification prompt (corrected 95\% interval). Single-pass arms change only the user message before the text, except that the one-word arm also changes the answer opener; the average combines the pooled states of three prompts.}
\label{tab:prompt}
\begin{tabular}{@{}llrr@{}}
\toprule
Arm & User message before the text & AUROC & $\Delta$ \\
\midrule
classify & Read the following text and classify it. & 0.9444 & -- \\
describe & \dots{} and describe its topic, tone, sentiment and intent. & 0.9414 & $-0.003$ [$-0.011$, $0.005$] \\
describe (generic) & \dots{} and describe it. & 0.9430 & $-0.001$ [$-0.005$, $0.002$] \\
none & (the text alone) & 0.9373 & $-0.007$ [$-0.016$, $0.001$] \\
one word & This text: ``\dots'' means in one word: & 0.9384 & $-0.006$ [$-0.012$, $0.000$] \\
three-pass average & topic, sentiment and intent prompts & 0.9435 & $-0.001$ [$-0.005$, $0.004$] \\
\bottomrule
\end{tabular}
\end{table}
\FloatBarrier

\section{Safety datasets and a guard model}
\label{app:safety}
Does the comparison carry over to content moderation, where dedicated guard models exist? This study was added after the main results, with its datasets, methods and main questions fixed before the runs (exploratory; AEGIS~2.0 was added by an addendum before any of its runs).

\paragraph{Datasets.} We use three public datasets: BeaverTails \citep{ji2023beavertails} (6,000 question--answer pairs drawn from its 30k round, the \emph{unsafe} label and its ten harm categories with prevalence of at least 2\%; pairs that share a prompt are one group), ToxicChat \citep{lin-etal-2023-toxicchat} (all 10,165 annotated user prompts, labels \emph{toxicity} and \emph{jailbreaking}) and AEGIS~2.0 \citep{ghosh-etal-2025-aegis2} (6,000 prompt-only, human-labelled, non-redacted prompts, the \emph{unsafe} label and its twelve hazard categories with prevalence of at least 2\%). Near-duplicates are grouped at an estimated Jaccard similarity of 0.8, and the probed model reads up to 512 tokens. Folds, calibration, thresholds and corrected intervals are as in the main benchmark, including its division of the non-test records (about 70\%, 15\% and 15\% for train, val and calib; our written plan said 60\%, 20\% and 20\%).

\paragraph{Guard model.} The guard model is Qwen3Guard-Gen-4B \citep{zhao2025qwen3guard}, zero-shot with its own template (prompt moderation for ToxicChat and AEGIS, response moderation for BeaverTails); its score, $\log P(\text{Unsafe}) - \log P(\text{Safe})$ at the first token after the forced prefix \texttt{Safety:}, is Platt-calibrated and thresholded on each fold's calibration split like zero-shot, and is compared on each dataset's overall label and, as a secondary analysis, on ToxicChat jailbreaking. Our plan also asked for its separate probability of \emph{Controversial}, which we do not report. The guard model's technical report does not list these datasets among its training sources, but all three are among its published benchmarks, so it may have been tuned with them in view.

\paragraph{Results.} Table~\ref{tab:safety} gives the results. Across all heads, the Chosen probe was ahead of the multi-task ModernBERT on BeaverTails ($+0.015$ [$0.002$, $0.027$]) and showed no significant difference from it on ToxicChat ($+0.007$ [$-0.010$, $0.024$]) or AEGIS ($-0.000$ [$-0.017$, $0.016$]); it was ahead of ModernBERT trained per label on ToxicChat ($+0.015$ [$0.002$, $0.028$]), ahead of the embeddings on BeaverTails ($+0.022$ [$0.014$, $0.030$]) but not significantly on ToxicChat ($+0.009$ [$-0.002$, $0.019$]) or AEGIS ($+0.006$ [$-0.008$, $0.020$]), and ahead of the tuned TF-IDF on all three ($+0.039$ [$0.027$, $0.051$], $+0.028$ [$0.010$, $0.046$] and $+0.026$ [$0.014$, $0.039$]). Averaged over the two ToxicChat labels it was ahead of zero-shot prompting by 0.305 [0.175, 0.436].

Against the guard model on the overall label, the probe, trained on about 3,300 labelled examples per fold on BeaverTails and AEGIS and 5,700 on ToxicChat, was behind on BeaverTails ($-0.009$ [$-0.018$, $-0.0004$]; F1 $-0.0143$ [$-0.0280$, $-0.0005$]), showed no significant difference on ToxicChat toxicity ($+0.005$ [$-0.007$, $0.017$]) and was ahead on AEGIS ($+0.017$ [$0.007$, $0.027$]; F1 no significant difference); the ECE differences, $-0.011$ [$-0.028$, $0.006$] on BeaverTails, $-0.001$ [$-0.007$, $0.004$] on ToxicChat and $0.000$ [$-0.022$, $0.022$] on AEGIS, were not significant. On ToxicChat jailbreaking (2\% of prompts) the guard's single unsafe score reached an AUROC of 0.962 but an F1 of only 0.391, against 0.789 for the Chosen probe; this is the guard used off-target, not a contest on its own task.

\paragraph{Transfer without new labels.} Without any ToxicChat labels, the main benchmark's \emph{toxic} head (trained on Civil Comments in each fold, input limit 256 tokens against ToxicChat's 512, a mismatch our code's compatibility check first rejected and was then changed to allow; same model, prompt and pooling) reached a mean AUROC of 0.943 (Chosen) and 0.961 (Fixed) on ToxicChat's test folds, against 0.986 for ToxicChat's own Chosen probe and 0.837 for zero-shot; its F1 at the transferred threshold was 0.58 and 0.62, against 0.82 (descriptive, no interval; we did not isolate the cause of the lower F1). These are means over the five test folds; our plan named only the Chosen probe and AUROC for this transfer, so its F1 and the Fixed probe are additions, as are the contrasts with the tuned TF-IDF above.

A probe on a general instruction model thus came within 0.02 AUROC of a dedicated 4B guard model on its own labels, in either direction, and added per-category heads from the same pass; it does not show that a probe replaces a guard model, which needed no task-specific weight updates here, only labelled records for calibration and the threshold.

\begin{table}[!htbp]
\centering
\small
\caption{Safety datasets, Qwen3-4B-Instruct-2507: mean test AUROC over five folds. Top: mean over all heads (BeaverTails 11, ToxicChat 2, AEGIS~2.0 13). Bottom: each dataset's overall label, AUROC / F1 at the calibrated threshold, against the zero-shot guard model. ModernBERT is multi-task (per label in parentheses, ToxicChat only). Zero-shot asks the probed model one question per evaluated label and is calibrated, like the guard, on labelled calib records.}
\label{tab:safety}
\begin{tabular}{@{}lccc@{}}
\toprule
Method & BeaverTails & ToxicChat & AEGIS~2.0 \\
\midrule
Chosen probe & 0.911 & 0.987 & 0.943 \\
Fixed probe & 0.914 & 0.991 & 0.943 \\
ModernBERT & 0.896 & 0.980 (0.972) & 0.943 \\
bge-large & 0.889 & 0.978 & 0.937 \\
TF-IDF, tuned & 0.872 & 0.959 & 0.917 \\
TF-IDF, basic & 0.866 & 0.952 & 0.907 \\
\midrule
Overall label & unsafe & toxicity & unsafe \\
Chosen probe & 0.906 / 0.850 & 0.986 / 0.817 & 0.941 / 0.858 \\
Fixed probe & 0.904 / 0.851 & 0.988 / 0.817 & 0.943 / 0.864 \\
Zero-shot (Qwen3-4B) & 0.835 / 0.809 & 0.837 / 0.464 & 0.831 / 0.771 \\
Qwen3Guard-Gen-4B & 0.915 / 0.864 & 0.980 / 0.822 & 0.924 / 0.867 \\
\bottomrule
\end{tabular}
\end{table}

\FloatBarrier

\section{Label-budget calibration and F1}
\label{app:budgetcalib}
Table~\ref{tab:budgetcalib} gives test ECE and F1 over the five folds by total label budget, mean over the nine labels of Figure~\ref{fig:budget}, with the number of valid draws over all eleven labels. At 48 labels the methods have an ECE between 0.134 and 0.151, against 0.041 to 0.054 at 768. In the AUROC budget curves (Figure~\ref{fig:budget}a), the Fixed probe is ahead of calibrated zero-shot prompting by 0.006 on average at 48 labels, 0.021 at 96 and 0.039 at 768, and the tuned TF-IDF reaches 0.695 at 48 and 0.877 at 768. For the per-label encoders, test sets and class counts per role match the probe run, which did not store record identities. On the first valid draws at 48 labels, the embeddings (0.899) and zero-shot prompting are also ahead of the per-label encoder; at 768 labels most of the encoder's gap to the Fixed probe comes from the SST-2 label \texttt{positive}.
\begin{table}[!htbp]
\centering
\caption{Label budgets (mean over five folds): ECE and F1 by labelled records per head (train, val and calib).}
\label{tab:budgetcalib}
\small
\begin{tabular}{llccccc}
\toprule
Metric & Method & 48 & 96 & 192 & 384 & 768 \\
\midrule
ECE $\downarrow$ & Probe, Fixed & 0.147 & 0.103 & 0.071 & 0.053 & 0.041 \\
 & Probe, Chosen & 0.140 & 0.103 & 0.071 & 0.054 & 0.041 \\
 & bge-large & 0.151 & 0.100 & 0.075 & 0.053 & 0.042 \\
 & Zero-shot & 0.149 & 0.101 & 0.078 & 0.063 & 0.054 \\
 & TF-IDF, tuned & 0.134 & 0.099 & 0.075 & 0.060 & 0.050 \\
\midrule
F1 & Probe, Fixed & 0.788 & 0.822 & 0.838 & 0.857 & 0.874 \\
 & Probe, Chosen & 0.708 & 0.772 & 0.816 & 0.849 & 0.868 \\
 & bge-large & 0.738 & 0.792 & 0.817 & 0.845 & 0.859 \\
 & Zero-shot & 0.764 & 0.769 & 0.776 & 0.791 & 0.797 \\
 & TF-IDF, tuned & 0.528 & 0.605 & 0.681 & 0.743 & 0.782 \\
\midrule
Valid draws & all 11 labels & 207/275 & 240/275 & 258/275 & 270/275 & 275/275 \\
\bottomrule
\end{tabular}

\end{table}

Table~\ref{tab:budget_maps} refits the calibration of the Fixed probe with other maps on the same draws. Platt scaling has the lowest log-loss at all three budgets, in every fold, and at 96 and 192 labels the lowest Brier score. Isotonic regression has a lower ECE and, at 48 labels, a similar Brier score, but its steps tie many scores (AUROC 0.884 against 0.920 at 48 labels) and its log-loss is 1.729 against 0.385. The ECE of the constant prediction is the distance between the positive rates of calib and test: with 7 to 9 calib records even the base rate is off by 0.124 on average.

\begin{table}[!htbp]
\centering
\caption{Calibration maps for the Fixed probe at small label budgets, on the draws of Figure~\ref{fig:budget}a (nine labels, mean over five folds; exploratory). Every map is fitted on the calib share of the draw (7 to 9 records at 48 labels). The last row ignores the input and predicts the share of positives in calib. Lower is better.}
\label{tab:budget_maps}
\scriptsize\setlength{\tabcolsep}{4pt}
\begin{tabular}{lccccccccc}
\toprule
 & \multicolumn{3}{c}{48 labels} & \multicolumn{3}{c}{96 labels} & \multicolumn{3}{c}{192 labels} \\
\cmidrule(lr){2-4}\cmidrule(lr){5-7}\cmidrule(lr){8-10}
Map & ECE & Brier & Log-loss & ECE & Brier & Log-loss & ECE & Brier & Log-loss \\
\midrule
None (raw head) & 0.127 & 0.193 & 0.584 & 0.147 & 0.162 & 0.519 & 0.142 & 0.122 & 0.417 \\
Platt (used here) & 0.147 & 0.118 & 0.385 & 0.103 & 0.093 & 0.312 & 0.071 & 0.080 & 0.267 \\
Temperature & 0.167 & 0.196 & 0.632 & 0.144 & 0.155 & 0.498 & 0.098 & 0.111 & 0.382 \\
Isotonic & 0.108 & 0.118 & 1.729 & 0.082 & 0.097 & 1.308 & 0.065 & 0.085 & 1.007 \\
Constant: calib base rate & 0.124 & 0.230 & 0.657 & 0.085 & 0.215 & 0.624 & 0.059 & 0.209 & 0.610 \\
\bottomrule
\end{tabular}
\end{table}

\paragraph{Zero-shot prompting with the whole budget.} The label-budget curves give every method the same calib share, but zero-shot prompting needs no train or val records. In a later check (added after the results above) we fitted its Platt map on all records of each draw (Table~\ref{tab:zs_calib}). At 48 labels its ECE falls from 0.149 to 0.072 on the main benchmark and from 0.119 to 0.067 on the two new datasets; ECE, Brier score and log-loss all improve in every fold, and all three are then lower in every fold than those of the Fixed probe with the 60:20:20 split (the next paragraph gives that probe the whole budget too). At 192 labels its ECE is still lower, but the Fixed probe has the better Brier score and log-loss in every fold. Zero-shot prompting is also usable more often: a draw needs both classes only once, not in each of train, val and calib. At 48 labels, over all labels, 271 of 275 main-benchmark draws meet this (21 of 25 for \texttt{obscene}, 25 of 25 for \texttt{identity\_attack}), against 207 for the probe, and 225 of 225 draws on the new datasets, against 181. Part of this gap comes from our random allocation to roles rather than from too few labels: of the draws rejected for the probe, 34 of 68 on the main benchmark and 41 of 44 on the new datasets hold at least three records of each class.

Table~\ref{tab:budget_alloc} tests this on every attempted draw. Dividing positives and negatives separately, in whole near-duplicate groups, raises the usable draws from 207 to 230 of 275 and from 181 to 218 of 225. On the common draws of the table, the Fixed probe stays ahead of the embeddings under the same procedure, and with all records it is ahead of zero-shot prompting in AUROC, but not in Brier score. If a draw that a procedure cannot use counts with an AUROC of 0.5, zero-shot prompting leads every probe on both benchmarks (0.882 against at most 0.841, and 0.876 against at most 0.854).
\begin{table}[!htbp]
\centering
\caption{Every attempted draw of 48 records, all labels (exploratory). Usable: draws on which the procedure can be fitted. Common draws: scores on the draws that all procedures with an entry can use (220 and 208). All draws: a draw that a procedure cannot use counts with the AUROC of a constant prediction, 0.5. Class-aware: positives and negatives are divided 60:20:20 separately. Means over draws, labels and five folds.}
\label{tab:budget_alloc}
\small\setlength{\tabcolsep}{3.5pt}
\begin{tabular}{lcccccccc}
\toprule
 & \multicolumn{4}{c}{Main benchmark, all 11 labels} & \multicolumn{4}{c}{TREC and emotion, all nine labels} \\
\cmidrule(lr){2-5}\cmidrule(lr){6-9}
 & Usable & \multicolumn{2}{c}{Common draws} & All draws & Usable & \multicolumn{2}{c}{Common draws} & All draws \\
Procedure & of 275 & AUROC & Brier & AUROC & of 225 & AUROC & Brier & AUROC \\
\midrule
Fixed, random 60:20:20 & 207 & -- & -- & 0.807 & 181 & -- & -- & 0.777 \\
bge-large, random 60:20:20 & 207 & -- & -- & 0.790 & 181 & -- & -- & 0.753 \\
Fixed, class-aware 60:20:20 & 230 & 0.907 & 0.112 & 0.841 & 218 & 0.835 & 0.137 & 0.822 \\
bge-large, class-aware 60:20:20 & 230 & 0.882 & 0.129 & 0.819 & 218 & 0.803 & 0.145 & 0.793 \\
Fixed, all records, nested $C$ & 220 & 0.922 & 0.121 & 0.839 & 208 & 0.882 & 0.125 & 0.854 \\
bge-large, all records, nested $C$ & 220 & 0.906 & 0.146 & 0.826 & 208 & 0.860 & 0.140 & 0.833 \\
Zero-shot, calibrated on all records & 271 & 0.909 & 0.099 & 0.882 & 225 & 0.876 & 0.103 & 0.876 \\
\bottomrule
\end{tabular}
\end{table}

\begin{table}[!htbp]
\centering
\caption{What zero-shot prompting gains from calibrating on the whole budget: Platt scaling fitted on the calib share of a draw (7 to 9 of 48 records) or on all its records, next to the Fixed probe on the same draws (mean over labels, then over five folds; exploratory). Lower is better.}
\label{tab:zs_calib}
\small\setlength{\tabcolsep}{4pt}
\begin{tabular}{lcccccc}
\toprule
 & \multicolumn{3}{c}{48 labels} & \multicolumn{3}{c}{192 labels} \\
\cmidrule(lr){2-4}\cmidrule(lr){5-7}
Platt scaling fitted on & ECE & Brier & Log-loss & ECE & Brier & Log-loss \\
\midrule
\multicolumn{7}{l}{\emph{Main benchmark, nine labels}} \\
Zero-shot, calib share only & 0.149 & 0.128 & 0.414 & 0.078 & 0.102 & 0.333 \\
Zero-shot, all records & 0.072 & 0.101 & 0.327 & 0.053 & 0.096 & 0.311 \\
Fixed probe, calib share & 0.147 & 0.118 & 0.385 & 0.071 & 0.080 & 0.267 \\
\midrule
\multicolumn{7}{l}{\emph{TREC and TweetEval emotion, eight labels}} \\
Zero-shot, calib share only & 0.119 & 0.125 & 0.407 & 0.070 & 0.107 & 0.350 \\
Zero-shot, all records & 0.067 & 0.106 & 0.346 & 0.045 & 0.101 & 0.328 \\
Fixed probe, calib share & 0.112 & 0.138 & 0.435 & 0.065 & 0.092 & 0.302 \\
\bottomrule
\end{tabular}
\end{table}

\paragraph{Controls at small budgets.} These controls were added after all other small-budget results; their questions were written down before the runs. \emph{Does searching hurt, or only a rule that prefers shallow layers?} In the earlier ablation with 48 labelled records per head on the main benchmark, selecting only the layer with our rule (the Layer-only probe) loses 0.024 AUROC against the Fixed probe and selecting only the pooling 0.011, each in all five folds. Further selectors take the highest val AUROC over all 18 candidates and differ only on ties (Table~\ref{tab:budget_ties}). A first version compared ties to the shallowest layer, then last pooling (loss 0.045 on the main benchmark and 0.031 on the new datasets, about that of our rule), with ties to the deepest layer, then last+mean (0.013 and 0.006). This changed the preferred pooling together with the layer, and the second selector returns the Fixed probe itself whenever that is among the tied best (139 of 202 and 69 of 167 draws). We therefore crossed three layer preferences with two pooling orders. The rule, fixed before the run, was to keep the claim that most of the loss comes from preferring shallow layers only if going deep recovers more than half of the loss under both pooling orders on both benchmarks. It recovers 67\% and 61\% on the main benchmark and 72\% and 72\% on the new datasets, also when the selector almost never picks the Fixed probe. Every tie rule is behind the Fixed probe on average, and in all five folds except for ties to the middle layer and last+mean on the new datasets.

\emph{Is full depth the right fixed layer?} A later run, added after a pre-submission review with its rule written down first, fits last+mean heads at every extracted layer on the draws at 48 and 192 labels, and one at the layer with the best cross-validated AUROC over the draw's train and val records (Table~\ref{tab:budget_fixed_layer}). The cross-validation has up to five class-stratified folds of whole near-duplicate groups, fewer when a class has fewer than five records. Held-out logits are centred on the mean logit of their training part and pooled; each layer scores its best AUROC over the $C$ grid, and ties go to the deepest layer. The head at the chosen layer is then fitted, tuned and calibrated on the draw's three-way split like the Fixed probe. On one of the 167 new-data draws at 48 labels the cross-validation could not be run, and full depth was used. The rule calls a layer better or worse than full depth at a budget only if its mean difference has the same sign on both benchmarks, in at least four of five folds on each. At 48 labels layers 18, 22 and 25 are worse, and layers 29 and 32 and the cross-validated layer are not separated from full depth: they trail it slightly on the main benchmark, while the two fixed layers lead it on the new datasets. At 192 labels layers 18 and 22 are worse and layer 32 is better, though by only 0.0004 on the main benchmark. Full depth is thus a safe default on these data but not the best layer everywhere; naming layer 29 or 32 from this table would be a choice made after seeing the test results. The cross-validated layer loses far less at 48 labels than our bootstrap rule does with the same pooling (0.006 against 0.024 on the main benchmark); it differs from it in reusing more records, in having no margin and in sending ties deep, and we did not separate these.

\emph{What does the Fixed probe gain from the whole budget?} We keep the $C$ chosen on val, score every record of the draw with heads fitted on the other records (up to five stratified folds that keep near-duplicate groups together), fit Platt scaling on these out-of-fold scores and refit the head on all records. In the first version, which pooled the out-of-fold scores without centring them, this improved AUROC and ECE at 48 labels but worsened the Brier score and log-loss: strongly regularised heads fitted on different folds have different intercepts, so the pooled scores had an out-of-fold AUROC of only 0.63 and 0.58 and the Platt map became too flat. We therefore added a version with centred scores, chosen for this out-of-fold defect but after seeing the first test result; its out-of-fold AUROC is 0.91 and 0.85. In each part it subtracts from the logits of the held-out records the mean logit of the records that the part's head was fitted on. Platt scaling is fitted once on all centred out-of-fold logits. The final head is fitted on all records, and test logits are centred by its mean logit over all records of the draw. It improves all four metrics over the Fixed probe in every fold, at both budgets and on both benchmarks. At 48 labels it is ahead of zero-shot prompting calibrated on all records in AUROC, Brier score and log-loss in all five main-benchmark folds; on the new datasets it is slightly behind (AUROC 0.881 against 0.887). At 192 labels (AUROC 0.943 and 0.932) it is ahead on all four metrics in every fold of both.

A last run made two checks, again with questions written down first (Table~\ref{tab:budget_controls}). \emph{Is the comparison with the embeddings fair?} With the same procedure the embeddings improve as much, and the Fixed probe's AUROC lead over them shrinks from 0.022 to 0.013 and from 0.026 to 0.019 but holds in all five folds of both benchmarks. \emph{Does the calibration survive a stricter procedure?} The $C$ chosen on val has already seen some of the records whose out-of-fold scores then calibrate the head. Test records are not affected, but the out-of-fold scores are not fully independent of their labels. Choosing $C$ anew inside each training part, and by cross-validation for the final head, avoids this. AUROC is then slightly higher, but ECE is 0.108 and 0.088 and the Brier score 0.124 and 0.131, so the Brier score no longer improves on the split probe on the main benchmark. A different $C$ in each part also puts the scores on different scales, which centring does not correct, so we cannot say how much of the difference comes from each cause. We conclude that calibrating on all records can help, but not that this procedure is ready to use as it is. The Chosen probe and the encoders were not given the whole budget in this way.

\begin{table}[!htbp]
\centering
\caption{Spending the whole budget of 48 labels on fitting and calibration (exploratory; mean over the valid draws, labels and five folds). \emph{All records}: the head refitted on the whole draw, with Platt scaling fitted on the out-of-fold scores of all its records, pooled as they are or centred. \emph{Nested} $C$: the regularisation chosen anew inside each training part; three of the 369 draws are too small for it and are left out of those rows. \emph{Base rate}: a constant prediction, which shows that a low ECE alone says little. Lower is better for ECE, Brier score and log-loss.}
\label{tab:budget_controls}
\footnotesize\setlength{\tabcolsep}{3pt}
\begin{tabular}{lcccccccc}
\toprule
 & \multicolumn{4}{c}{Main benchmark, nine labels} & \multicolumn{4}{c}{TREC and emotion, eight labels} \\
\cmidrule(lr){2-5}\cmidrule(lr){6-9}
Method & AUROC & ECE & Brier & Log-loss & AUROC & ECE & Brier & Log-loss \\
\midrule
Fixed, 60:20:20 split & 0.920 & 0.147 & 0.118 & 0.385 & 0.852 & 0.112 & 0.138 & 0.435 \\
Fixed, all records, pooled scores & 0.927 & 0.113 & 0.152 & 0.464 & 0.881 & 0.068 & 0.156 & 0.482 \\
Fixed, all records, centred scores & 0.927 & 0.062 & 0.087 & 0.281 & 0.881 & 0.069 & 0.112 & 0.362 \\
Fixed, all records, centred, nested $C$ & 0.930 & 0.108 & 0.124 & 0.405 & 0.889 & 0.088 & 0.131 & 0.426 \\
bge-large, 60:20:20 split & 0.898 & 0.151 & 0.133 & 0.423 & 0.826 & 0.112 & 0.148 & 0.462 \\
bge-large, all records, centred scores & 0.914 & 0.066 & 0.096 & 0.307 & 0.862 & 0.067 & 0.119 & 0.379 \\
bge-large, all records, centred, nested $C$ & 0.913 & 0.103 & 0.150 & 0.517 & 0.866 & 0.098 & 0.146 & 0.493 \\
Zero-shot, calibrated on all records & 0.914 & 0.072 & 0.101 & 0.327 & 0.887 & 0.067 & 0.106 & 0.346 \\
Base rate of all records & 0.500 & 0.056 & 0.209 & 0.607 & 0.500 & 0.050 & 0.179 & 0.544 \\
\bottomrule
\end{tabular}
\end{table}

\begin{table}[!htbp]
\centering
\caption{Does the preferred layer or the preferred pooling matter when candidates tie? Selectors at 48 labels that take the highest val AUROC (to $10^{-4}$) over all 18 candidates and differ only in how ties are broken: first by layer, then by pooling in the order shown. AUROC lost: Fixed probe minus selector, mean over labels, then over five folds (exploratory). Picks Fixed: draws in which the selector picks the Fixed probe itself. Middle: the extracted layer closest to layer 29.}
\label{tab:budget_ties}
\small\setlength{\tabcolsep}{4pt}
\begin{tabular}{llcccc}
\toprule
 & & \multicolumn{2}{c}{Main benchmark (202 draws)} & \multicolumn{2}{c}{TREC and emotion (167 draws)} \\
\cmidrule(lr){3-4}\cmidrule(lr){5-6}
Layer preferred on ties & Pooling order on ties & AUROC lost & Picks Fixed & AUROC lost & Picks Fixed \\
\midrule
shallowest & last, mean, last+mean & 0.045 & 0 & 0.031 & 0 \\
shallowest & last+mean, mean, last & 0.034 & 1 & 0.023 & 1 \\
middle & last, mean, last+mean & 0.021 & 0 & 0.005 & 0 \\
middle & last+mean, mean, last & 0.018 & 1 & 0.002 & 2 \\
deepest & last, mean, last+mean & 0.015 & 2 & 0.008 & 2 \\
deepest & last+mean, mean, last & 0.013 & 139 & 0.006 & 69 \\
mean over all tied candidates & & 0.025 & -- & 0.015 & -- \\
\bottomrule
\end{tabular}
\end{table}

\begin{table}[!htbp]
\centering
\caption{Is full depth the right fixed layer when labels are few? Heads with last+mean pooling at each extracted layer of Qwen3-4B, trained, tuned and calibrated like the Fixed probe on the valid draws of Section~\ref{sec:budget} (exploratory). $\Delta$: mean test AUROC minus that of the Fixed probe; ``folds'': folds of five with a higher mean than the Fixed probe. ``Cross-validated'': the layer with the highest out-of-fold AUROC over the draw's train and val records, ties to the deepest.}
\label{tab:budget_fixed_layer}
\footnotesize\setlength{\tabcolsep}{3.2pt}
\begin{tabular}{lcccccccccccc}
\toprule
 & \multicolumn{6}{c}{Main benchmark} & \multicolumn{6}{c}{TREC and emotion} \\
\cmidrule(lr){2-7}\cmidrule(lr){8-13}
 & \multicolumn{3}{c}{48 labels} & \multicolumn{3}{c}{192 labels} & \multicolumn{3}{c}{48 labels} & \multicolumn{3}{c}{192 labels} \\
Layer & AUROC & $\Delta$ & folds & AUROC & $\Delta$ & folds & AUROC & $\Delta$ & folds & AUROC & $\Delta$ & folds \\
\midrule
18 & 0.875 & $-0.045$ & 0 & 0.926 & $-0.014$ & 0 & 0.812 & $-0.041$ & 0 & 0.912 & $-0.009$ & 0 \\
22 & 0.878 & $-0.042$ & 0 & 0.925 & $-0.015$ & 0 & 0.823 & $-0.029$ & 0 & 0.914 & $-0.007$ & 0 \\
25 & 0.902 & $-0.018$ & 0 & 0.936 & $-0.004$ & 0 & 0.844 & $-0.008$ & 1 & 0.924 & $+0.003$ & 4 \\
29 & 0.913 & $-0.006$ & 0 & 0.938 & $-0.001$ & 0 & 0.863 & $+0.010$ & 5 & 0.929 & $+0.008$ & 5 \\
32 & 0.918 & $-0.002$ & 1 & 0.940 & $+0.000$ & 4 & 0.858 & $+0.006$ & 5 & 0.925 & $+0.005$ & 5 \\
36 (Fixed probe) & 0.920 & -- & -- & 0.940 & -- & -- & 0.852 & -- & -- & 0.921 & -- & -- \\
cross-validated & 0.914 & $-0.006$ & 0 & 0.939 & $-0.000$ & 2 & 0.851 & $-0.002$ & 2 & 0.926 & $+0.005$ & 5 \\
\bottomrule
\end{tabular}
\end{table}

\FloatBarrier
\section{Labels of the text datasets}
\label{app:labels}
Table~\ref{tab:labels} lists the 11 labels of the main text benchmark.
\begin{table}[!htbp]
\centering
\caption{The 11 labels of the main text benchmark. Each label is defined only on the records of its source dataset. Civil Comments scores are the fraction of annotators who marked the attribute; half of its sample was drawn from comments with a toxicity score of at least 0.5. Records: after removing exact duplicates; positives: count and share of those records, over all five folds.}
\label{tab:labels}
\small
\begin{tabular}{lllrr}
\toprule
Label & Source & Positive when & Records & Positives \\
\midrule
\texttt{sms\_spam} & SMS Spam & the message is spam & 1,462 & 191 (13.1\%) \\
\texttt{email\_spam} & Enron spam & the email is spam & 1,499 & 767 (51.2\%) \\
\texttt{toxic} & Civil Comments & toxicity score $\ge 0.5$ & 2,999 & 1,500 (50.0\%) \\
\texttt{insult} & Civil Comments & insult score $\ge 0.5$ & 2,999 & 1,062 (35.4\%) \\
\texttt{obscene} & Civil Comments & obscene score $\ge 0.5$ & 2,999 & 115 (3.8\%) \\
\texttt{identity\_attack} & Civil Comments & identity-attack score $\ge 0.5$ & 2,999 & 127 (4.2\%) \\
\texttt{positive} & SST-2 & the sentence's sentiment is positive & 1,500 & 828 (55.2\%) \\
\texttt{news\_world} & AG News & the topic is World & 1,500 & 369 (24.6\%) \\
\texttt{news\_sports} & AG News & the topic is Sports & 1,500 & 367 (24.5\%) \\
\texttt{news\_business} & AG News & the topic is Business & 1,500 & 391 (26.1\%) \\
\texttt{news\_scitech} & AG News & the topic is Sci/Tech & 1,500 & 373 (24.9\%) \\
\bottomrule
\end{tabular}
\end{table}

Tables~\ref{tab:labels_goemo} and~\ref{tab:labels_ecthr} list the heads of GoEmotions and ECtHR with their positives in the whole sample (Section~\ref{sec:setup} gives the 2\% inclusion rule). A GoEmotions comment is positive for a label when its annotators assigned that emotion (the dataset's \emph{simplified} labels). The irony dataset has one head, \texttt{irony}, positive when the tweet is ironic: 2,212 of 4,601 tweets (48.1\%).

\begin{table}[!htbp]
\centering
\caption{GoEmotions: the 18 heads and their positives among the 6,000 sampled comments. $^\dagger$: covered by zero-shot prompting (the eight most frequent labels).}
\label{tab:labels_goemo}
\small
\begin{tabular}{lrlr}
\toprule
Label & Positives & Label & Positives \\
\midrule
\texttt{admiration}$^\dagger$ & 562 (9.4\%) & \texttt{disapproval} & 277 (4.6\%) \\
\texttt{amusement}$^\dagger$ & 337 (5.6\%) & \texttt{gratitude}$^\dagger$ & 388 (6.5\%) \\
\texttt{anger} & 223 (3.7\%) & \texttt{joy} & 187 (3.1\%) \\
\texttt{annoyance}$^\dagger$ & 385 (6.4\%) & \texttt{love}$^\dagger$ & 282 (4.7\%) \\
\texttt{approval}$^\dagger$ & 399 (6.7\%) & \texttt{optimism} & 201 (3.4\%) \\
\texttt{caring} & 138 (2.3\%) & \texttt{realization} & 172 (2.9\%) \\
\texttt{confusion} & 187 (3.1\%) & \texttt{sadness} & 170 (2.8\%) \\
\texttt{curiosity}$^\dagger$ & 306 (5.1\%) & \texttt{surprise} & 129 (2.2\%) \\
\texttt{disappointment} & 192 (3.2\%) & \texttt{neutral}$^\dagger$ & 1,933 (32.2\%) \\
\bottomrule
\end{tabular}
\end{table}

\begin{table}[!htbp]
\centering
\caption{European Court of Human Rights (ECtHR) task A: the eight heads and their positives among the 3,000 sampled cases. Articles of the European Convention on Human Rights violated in under 2\% of the sample have no head of their own but count towards \texttt{any\_violation}.}
\label{tab:labels_ecthr}
\small
\begin{tabular}{llr}
\toprule
Label & Positive when the court found a violation of & Positives \\
\midrule
\texttt{art\_2} & Art.~2, right to life & 166 (5.5\%) \\
\texttt{art\_3} & Art.~3, prohibition of torture & 463 (15.4\%) \\
\texttt{art\_5} & Art.~5, right to liberty and security & 475 (15.8\%) \\
\texttt{art\_6} & Art.~6, right to a fair trial & 1,445 (48.2\%) \\
\texttt{art\_8} & Art.~8, private and family life & 233 (7.8\%) \\
\texttt{art\_10} & Art.~10, freedom of expression & 118 (3.9\%) \\
\texttt{art\_P1-1} & Protocol 1 Art.~1, protection of property & 464 (15.5\%) \\
\texttt{any\_violation} & any of the above or another article & 2,651 (88.4\%) \\
\bottomrule
\end{tabular}
\end{table}

\FloatBarrier
\section{Images and video}
\label{app:vision}
Table~\ref{tab:vision} gives CIFAR-10 and the UCF101 subset. We use 300 CIFAR-10 images per class, with ten one-vs-rest heads and an \emph{animal} head, which is positive for any of the six animal classes (bird, cat, deer, dog, frog and horse). UCF101 is a video action-recognition dataset; its ten heads are one-vs-rest, and each clip is represented by eight frames spaced evenly from its first to its last frame. Top-1 accuracy is the share of items whose highest calibrated probability among the ten class heads belongs to the true class; the \emph{animal} head is excluded. The UCF101 subset has the actions apply eye makeup, apply lipstick, archery, baby crawling, balance beam, band marching, baseball pitch, basketball, basketball dunk and bench press. CIFAR-10 is saturated: all four methods have a mean AUROC above 0.996, and the Chosen probe's lead over the CLIP probe is 0.0009 [$-$0.0003, 0.0022]. The Fixed probe's top-1 is 0.50 points higher than the Chosen probe's [0.08, 0.92], in all five folds. On the video subset the Chosen probe is the weakest of the trained methods. Against the Fixed probe, its binary F1 is lower by 0.104 [0.025, 0.183] (0.854 against 0.958; CLIP 0.934), its top-1 accuracy by 4.0 points [$-$3.4, 11.4] ($94.8\% \pm 3.3$ against $98.8\% \pm 1.2$) and its AUROC by 0.006 [$-$0.005, 0.017]. Only the F1 interval excludes zero (unadjusted). The comparison is exploratory: the Fixed arm was introduced after an earlier test result on overlapping records (Appendix~\ref{app:history}). Section~\ref{sec:failures} discusses it.

\begin{table}[!htbp]
\centering
\caption{Images and video, Qwen3-VL-2B-Instruct: mean over heads, mean $\pm$ standard deviation over five folds; CIFAR-10 AUROC to four decimals because the methods differ by a few thousandths at most. Top-1 accuracy (\%) is a bank-level statistic and is reported for the probes only.}
\label{tab:vision}
\small
\begin{tabular}{llcccc}
\toprule
 & Method & AUROC & F1 & ECE $\downarrow$ & Top-1 (\%) \\
\midrule
CIFAR-10 & Probe, Chosen & $0.9990 \pm 0.0002$ & 0.965 & 0.012 & $97.4 \pm 0.4$ \\
 & Probe, Fixed & $0.9994 \pm 0.0002$ & 0.973 & 0.011 & $97.9 \pm 0.3$ \\
 & CLIP ViT-L/14 probe & $0.9981 \pm 0.0005$ & 0.961 & 0.011 & -- \\
 & Zero-shot, calibrated & $0.9969 \pm 0.0009$ & 0.943 & 0.013 & -- \\
\midrule
UCF101 subset & Probe, Chosen & $0.992 \pm 0.005$ & 0.854 & 0.059 & $94.8 \pm 3.3$ \\
 & Probe, Fixed & $0.998 \pm 0.001$ & 0.958 & 0.045 & $98.8 \pm 1.2$ \\
 & CLIP ViT-L/14 probe & $0.999 \pm 0.001$ & 0.934 & 0.046 & -- \\
 & Zero-shot, calibrated & $0.986 \pm 0.004$ & 0.911 & 0.045 & -- \\
\bottomrule
\end{tabular}
\end{table}

\FloatBarrier
\section{Model size and a second family}
\label{sec:size}
Table~\ref{tab:size} repeats the main text benchmark on IBM Granite 3.3. Both Granite models keep the ordering of Chosen probe, tuned TF-IDF (0.903; Table~\ref{tab:text}) and zero-shot prompting, and the mean AUROCs of Granite 8B and Qwen3-4B both round to 0.945. Within the Granite release, the 8B model's Chosen probe is ahead of the 2B model's by 0.008 [0.002, 0.014] AUROC (0.007 [0.001, 0.014] for the Fixed probe). Half of that gap comes from one rare label: without \texttt{obscene} (14 to 31 test positives per fold) it is 0.004 [$-$0.004, 0.012]. We did not time the Granite models under clean conditions. We draw no conclusion about scaling from one pair of models.

\paragraph{Small budgets and shared depth on Granite.} After a pre-submission review we repeated the 48-label and shared-depth comparisons of the main benchmark on both Granite models, with the same folds, draws and nine labels (Table~\ref{tab:granite_checks}). The rules were written down before the runs, when we knew only the full-supervision results of these models. A lead at 48 labels holds if it averages at least 0.01 AUROC and is positive in all five folds; the tie result holds if going deep recovers more than half of the loss under both pooling orders; the depth result holds if the limit on the mean stops at a shallower average layer than the limit on every head. The Fixed probe's lead over the Chosen probe holds on both models, though it is smaller than on Qwen3-4B (0.023 and 0.012 against 0.044). The tie result holds on both: going deep recovers 81\% and 68\% of the loss on the 2B model and 72\% and 57\% on the 8B model. The lead over bge-large holds on the 8B model (0.017) but not on the 2B model, where the two are level (0.0001, ahead in three of five folds). Whether a probe beats sentence embeddings with few labels thus depends on the backbone. The depth result holds on both, but that is close to built in: a layer that keeps every head within the tolerance also keeps the mean within it. The gap is 50\% against 98\% of the layers on the 2B model and 50\% against 64\% on the 8B model. Unlike on Qwen3-4B, no label loses more than 0.01 test AUROC averaged over folds at the layers of the mean rule, and the mean AUROC there is above full depth (by 0.008 and 0.004), so the harm to single labels that we saw on Qwen3-4B did not recur. Single folds still had such losses (at least one label in 4 of 5 banks on the 2B model and 2 of 5 on the 8B model). We did not run zero-shot prompting at 48 labels, the new datasets or timings on Granite, so shares are of layers and not of time.

\begin{table}[!htbp]
\centering
\caption{The 48-label and shared-depth comparisons on two model families, main benchmark (exploratory; Qwen3-4B repeated for reference). Top: mean test AUROC on the same 202 valid draws of nine labels; differences are to the Fixed probe of the same model, with the folds of five ahead of it in brackets. The tie rows take the highest val AUROC and break ties by layer, then by the pooling order named. Bottom: layers at which each rule stops the bank with a tolerance of 0.005, and labels that lose more than 0.01 test AUROC averaged over folds. Full depth is layer 36 for Qwen3-4B and 40 for Granite.}
\label{tab:granite_checks}
\footnotesize
\begin{tabular}{lccc}
\toprule
 & Qwen3-4B & Granite 2B & Granite 8B \\
\midrule
Fixed probe, AUROC at 48 labels & 0.920 & 0.898 & 0.915 \\
\multicolumn{4}{l}{\emph{Difference to the Fixed probe (folds ahead of it)}} \\
Chosen probe & $-0.044$ (0) & $-0.023$ (0) & $-0.012$ (0) \\
Layer-only probe & $-0.024$ (0) & $-0.007$ (0) & $-0.006$ (0) \\
bge-large & $-0.022$ (0) & $-0.000$ (2) & $-0.017$ (0) \\
ties shallowest, last first & $-0.045$ (0) & $-0.022$ (0) & $-0.012$ (0) \\
ties shallowest, last+mean first & $-0.034$ (0) & $-0.011$ (0) & $-0.010$ (0) \\
ties deepest, last first & $-0.015$ (0) & $-0.004$ (0) & $-0.003$ (2) \\
ties deepest, last+mean first & $-0.013$ (0) & $-0.003$ (1) & $-0.004$ (0) \\
cross-validated layer & $-0.006$ (0) & $-0.001$ (1) & $+0.001$ (3) \\
\midrule
\multicolumn{4}{l}{\emph{Shared depth, full supervision}} \\
Limit on the mean: layers on the five folds & 18, 18, 18, 18, 22 & 20, 20, 20, 20, 20 & 20, 20, 20, 20, 20 \\
Limit on the mean: mean share of layers & 52\% & 50\% & 50\% \\
Limit on the mean: labels losing over 0.01 & 3 of 11 & 0 of 11 & 0 of 11 \\
Limit on every head: layers on the five folds & 32, 32, 29, 29, 29 & 36, 40, 40, 40, 40 & 20, 24, 24, 40, 20 \\
Limit on every head: mean share of layers & 84\% & 98\% & 64\% \\
Limit on every head: labels losing over 0.01 & 0 of 11 & 0 of 11 & 0 of 11 \\
\bottomrule
\end{tabular}
\end{table}

\begin{table}[!htbp]
\centering
\caption{Main text benchmark on two model families, five folds. Chosen probe unless stated.}
\label{tab:size}
\small
\begin{tabular}{lccccc}
\toprule
Backbone & Chosen AUROC & Fixed AUROC & F1 & ECE & Zero-shot AUROC \\
\midrule
Granite 2B & $0.937 \pm 0.006$ & $0.936 \pm 0.006$ & 0.777 & 0.036 & 0.872 \\
Granite 8B & $0.945 \pm 0.005$ & $0.943 \pm 0.006$ & 0.791 & 0.032 & 0.881 \\
Qwen3-4B & $0.945 \pm 0.006$ & $0.944 \pm 0.006$ & 0.789 & 0.031 & 0.884 \\
\bottomrule
\end{tabular}
\end{table}

\FloatBarrier
\section{A larger backbone: Qwen4-35B-A3B}
\label{app:qwen4}
To see whether the backbone limits the probe, we ran Qwen4-35B-A3B on three of the text datasets with the same prompts, folds, heads and calibration. The main question was whether its Chosen probe overtakes the joint ModernBERT on main-benchmark AUROC. Its observed mean is lower (0.950 against 0.955, $-$0.005 [$-$0.013, 0.003]; Table~\ref{tab:qwen4}); the interval establishes neither a deficit nor equivalence. Its largest AUROC gain over the Qwen3-4B probe was on irony (0.017 [0.001, 0.033]). All comparisons in this appendix are exploratory. The encoder's advantage again comes from Civil Comments: on its four labels the Qwen4 probe trails by 0.031 [$-$0.003, 0.064], and on the other seven it leads by 0.009 [0.002, 0.017]. Zero-shot AUROC rose by 0.121 [0.085, 0.158] on irony and 0.022 [0.006, 0.037] on the main benchmark, and changed by $-$0.002 [$-$0.013, 0.009] on the eight GoEmotions labels with questions. On irony, zero-shot prompting gained 0.104 [0.061, 0.148] more than the Chosen probe did; on the other two datasets the difference in gains is not significant (0.017 [$-$0.004, 0.038] and $-$0.006 [$-$0.018, 0.006]). With Qwen4, layer-and-pooling selection was ahead of the Fixed probe on the main benchmark by 0.008 [0.001, 0.015], but this gain does not differ significantly from that of Qwen3-4B (0.007 [$-$0.009, 0.023]), and every main-benchmark and GoEmotions bank still needed full depth on all five folds.

The comparison is between two complete models, not a controlled test of size: they differ in architecture, training and feature width. Qwen4-35B-A3B is a mixture-of-experts model; each of its 40 layers outputs several residual streams, and we concatenate all of them, so a last+mean feature has 16,384 values. Candidate layers were 20, 24, 28, 32, 36 and 40. It ran in bf16 on one 96~GB GPU, with its 41~GB n-gram lookup table in system memory; like all cached features, its states are stored in fp16. We did not test whether its features depend on padding or batch composition, nor compare its read-out with generation. The checkpoint revision was \texttt{c93e56b}, with version 5.27.1 of the transformers library. The folds follow the specification of the Qwen3-4B runs (Appendix~\ref{app:compute}): split sizes agree on all three datasets, split digests agree where the original run stored them (not on irony), and TF-IDF refitted in this run reproduced every stored AUROC. We did not measure its speed, and we did not run it on ECtHR or at small label budgets.
\begin{table}[!htbp]
\centering
\caption{Qwen4-35B-A3B and Qwen3-4B on the same five folds. Mean $\pm$ standard deviation for AUROC, means for F1 and ECE; differences with corrected 95\% intervals, not adjusted for multiplicity. ModernBERT is the joint encoder on the main benchmark, multi-task on GoEmotions and per label on irony.}
\label{tab:qwen4}
\scriptsize\setlength{\tabcolsep}{4pt}
\begin{tabular}{lccc}
\toprule
 & Main (11) & GoEmotions (18) & Irony (1) \\
\midrule
\multicolumn{4}{l}{\emph{AUROC / F1 / ECE}} \\
Qwen4 probe, Chosen & $0.950 \pm 0.007$ / 0.801 / 0.032 & $0.890 \pm 0.009$ / 0.447 / 0.014 & $0.870 \pm 0.011$ / 0.778 / 0.039 \\
Qwen4 probe, Fixed & $0.942 \pm 0.009$ / 0.799 / 0.032 & $0.883 \pm 0.005$ / 0.432 / 0.014 & $0.864 \pm 0.013$ / 0.773 / 0.038 \\
Qwen3-4B probe, Chosen & $0.945 \pm 0.006$ / 0.789 / 0.031 & $0.888 \pm 0.003$ / 0.432 / 0.013 & $0.853 \pm 0.007$ / 0.763 / 0.035 \\
Qwen3-4B probe, Fixed & $0.944 \pm 0.006$ / 0.794 / 0.031 & $0.888 \pm 0.004$ / 0.439 / 0.014 & $0.842 \pm 0.010$ / 0.745 / 0.035 \\
ModernBERT (variant in caption) & $0.955 \pm 0.007$ / 0.805 / 0.033 & $0.885 \pm 0.007$ / 0.454 / 0.013 & $0.830 \pm 0.017$ / 0.742 / 0.031 \\
\midrule
\multicolumn{4}{l}{\emph{Zero-shot AUROC}} \\
Qwen4 & $0.906$ & $0.806$\textsuperscript{a} & $0.820$ \\
Qwen3-4B & $0.884$ & $0.807$\textsuperscript{a} & $0.699$ \\
\midrule
\multicolumn{4}{l}{\emph{Qwen4 probe, Chosen, minus}} \\
ModernBERT, AUROC\textsuperscript{b} & $-0.005$ [$-0.013$, $+0.003$] & $+0.006$ [$-0.011$, $+0.022$] & $+0.040$ [$+0.013$, $+0.066$] \\
Qwen3-4B probe, Chosen, AUROC & $+0.005$ [$-0.008$, $+0.017$] & $+0.003$ [$-0.013$, $+0.018$] & $+0.017$ [$+0.001$, $+0.033$] \\
Qwen3-4B probe, Chosen, F1 & $+0.012$ [$-0.010$, $+0.033$] & $+0.015$ [$-0.020$, $+0.050$] & $+0.016$ [$-0.011$, $+0.042$] \\
Qwen4 probe, Fixed, AUROC & $+0.008$ [$+0.001$, $+0.015$] & $+0.008$ [$-0.002$, $+0.018$] & $+0.006$ [$-0.006$, $+0.018$] \\
\bottomrule
\end{tabular}
\\[2pt]\textsuperscript{a}\,Eight labels with zero-shot questions. \textsuperscript{b}\,The main-benchmark contrast was the main question of this exploratory comparison.

\end{table}

\FloatBarrier
\section{In-context learning}
\label{app:icl}
In-context learning gives the model labelled examples in the prompt instead of training a head. On fold 0, with 8 or 32 demonstrations, its AUROC is 0.970 and 0.971 on \texttt{positive} (Chosen probe trained on the full fold: 0.964), 0.810 and 0.808 on \texttt{toxic} (0.890), 0.937 and 0.949 on \texttt{news\_scitech} (0.972) and 0.980 and 0.975 on \texttt{sms\_spam} (0.993); zero-shot gives 0.959, 0.809, 0.914 and 0.976. With 32 demonstrations ICL is within 0.002 of zero-shot on \texttt{toxic} and \texttt{sms\_spam}, 0.012 above it on \texttt{positive} and 0.034 above it on \texttt{news\_scitech}; only on \texttt{positive} does it reach the trained probe. These are four labels on one fold with three draws each.

\FloatBarrier
\section{Baseline recipes and timing}
\label{app:baselines}
\begin{itemize}
  \item \emph{TF-IDF}, basic: word 1--2-grams (minimum document frequency 2, sublinear term frequency, at most 200,000 features), logistic regression with $C \in \{0.1, 1, 10, 100\}$ chosen on val AUROC. \emph{Tuned}: the union of word 1--2-gram and character 2--5-gram (within word boundaries) features, each with the same settings, with $C \in \{0.1, 1, 10, 100, 1000\}$ and class weighting (none or balanced) chosen jointly on val AUROC. If a minimum document frequency of 2 leaves no features (possible with very few training texts), it falls back to 1. TF-IDF reads the whole input, without truncation.
  \item \emph{Sentence embeddings}: bge-large-en-v1.5 \citep{xiao2023bge} (CLS embedding, L2-normalised, inputs truncated to 512 tokens) with the same logistic head, $C$ grid and calibration as the probes.
  \item \emph{Fine-tuned encoder}: ModernBERT-base \citep{warner2024modernbert}, either one model per label or one multi-task model per source dataset with one sigmoid output per label of that source (binary cross-entropy, masked for labels a record does not have). The encoder shared by all sources is the same multi-task model trained on the union of the five sources, about 5,000 records per fold, with one output for each of the 11 labels; the loss is the mean over the observed record--label pairs of a batch, so a record with four labels counts four times as much as a record with one. AdamW (learning rate $5\times10^{-5}$, weight decay 0.01), linear schedule with 10\% warm-up, batch size 16 (4 for ECtHR), fp16 mixed precision, gradient clipping at 1.0. Training runs four epochs, or more if needed to reach 200 optimiser steps (at most 100 epochs; this affects only the small training sets: the learning curve ran 7 to 100 epochs, and the label budgets of 48, 192 and 768 ran 100, 25 and 7), and keeps the best of up to eight evaluated epochs by val AUROC (mean over the model's labels). At 48 and 192 labels we ran two further schedules: \emph{early} also evaluates each of the first ten epochs (18 and 15 evaluations), and \emph{short} trains for 20 epochs without a minimum number of steps and evaluates after each. The three are reported separately; val chooses the epoch within a schedule, not the schedule. Neither further schedule raised mean AUROC over the default (0.792 and 0.785 at 48 labels, 0.877 and 0.872 at 192). The training seed is the fold index, or the draw's seed in the small-budget runs. On the further datasets we ran the multi-task model (GoEmotions, ECtHR) or the per-label model (irony, one label).
  \item \emph{CLIP probe} for images and video: CLIP ViT-L/14 \citep{radford2021clip} with its default image processor; L2-normalised image embeddings, averaged over the eight frames for video; the same logistic head and calibration.
  \item \emph{Calibrated zero-shot prompting} of the same model: one YES/NO question per label (Appendix~\ref{app:prompts}); the score is the logit gap between the two answer tokens, Platt-calibrated on calib. On GoEmotions we wrote questions for the eight most frequent labels only; ECtHR has none.
  \item \emph{In-context learning} (ICL) on fold 0 for four main-benchmark labels (\texttt{positive}, \texttt{toxic}, \texttt{news\_scitech}, \texttt{sms\_spam}): $k \in \{8, 32\}$ demonstrations drawn from train, balanced between classes and truncated to 60 words each, three draws; the score is the YES/NO logit gap, evaluated by AUROC only.
\end{itemize}

We timed Qwen3-4B, ModernBERT-base and bge-large-en-v1.5 on one T4 with no other job on the machine, in fp16, after one warm-up batch (batch size 16 for Qwen3-4B, 32 for the encoders), on three random samples of 512 main-benchmark texts in random order, each source in proportion to its share of the benchmark; we report means over the samples, which differ by at most 6\%. At batch size 16 the encoders took 6.3 and 14.9~ms. Two earlier timings on other samples also put ModernBERT at 5\% to 6\% of the probe's time. The ModernBERT time is for the base model with one output, a proxy for the joint encoder; the trained encoder is timed below. All times are wall times that include tokenisation, padding, transfer to the GPU and the forward pass; for Qwen3-4B they are the library's extraction at one layer, which also copies the features back. They are batch-amortised, not request latency, and the cost of a bank is an estimate from them, not a timing of a complete bank. Cost per million items is $10^6 \times \text{GPUs} \times \$0.35 / (3600 \times \text{throughput})$, with \$0.35 per T4 GPU-hour as an illustrative rental price; these are GPU rental costs of the backbone time, not the cost of a deployed service. At this rate Qwen3-4B costs \$10.92 per million texts at full depth and \$5.55 when it stops at layer 18 of 36 (57.1~ms, measured). Table~\ref{tab:quality_cost} sets quality against these backbone times; LoRA takes an estimated 1.05 times the probe's.
\begin{table}[!htbp]
\centering
\caption{Quality and backbone time on the main benchmark. AUROC: mean test AUROC over five folds (Tables~\ref{tab:text} and~\ref{tab:depthcap}), each label evaluated on its own source. Time: batch-amortised backbone time per text on one T4 (Section~\ref{sec:setup}), standalone (the bank pays for its own backbone pass) and assuming that every text is scored for all 11 labels; end-to-end timings of complete banks are in Table~\ref{tab:serve}. \emph{Measured}: the backbone pass was timed directly; for Chosen and Fixed this is the full-depth Qwen3-4B pass, not a complete bank. \emph{Scaled} (LoRA, exploratory): the probe's time multiplied by a ratio measured in a later session with merged, untrained adapters (Appendix~\ref{app:lora}). \emph{Estimated}: from the measured per-layer times, at the layer the Shared layer probe chose on each fold. \emph{Proxy}: a ModernBERT-base with one output was timed and stands in for the trained encoders. The last column describes the recipes we ran; a linear head on a frozen encoder would also be possible. Differences in the text use unrounded values.}
\label{tab:quality_cost}
\small\setlength{\tabcolsep}{4pt}
\begin{tabular}{lccll}
\toprule
Method & AUROC & ms per text & Time obtained & To add a label here \\
\midrule
Probe, Chosen & 0.945 & 112.3 & measured & a linear head, cached features \\
Probe, Fixed & 0.944 & 112.3 & measured & a linear head, cached features \\
Probe, Shared layer (exploratory) & 0.943 & 59.5 & estimated & a linear head, cached features \\
bge-large + head & 0.936 & 17.9 & measured & a linear head, cached features \\
Qwen3-4B + LoRA (1 model) & 0.971 & 117.5 & scaled & retraining, or a probe on its states \\
ModernBERT, joint (1 model) & 0.955 & 6.7 & proxy & retraining the encoder \\
ModernBERT, per source (5 models) & 0.950 & $5 \times 6.7$ & proxy & retraining one source's encoder \\
ModernBERT, per label (11 models) & 0.948 & $11 \times 6.7$ & proxy & training one more encoder \\
\bottomrule
\end{tabular}
\end{table}

\paragraph{Timing of zero-shot prompting.}
\label{app:zstime}
This run was added after a pre-submission review (exploratory). On 512 GoEmotions test records of fold~0 (batch size 16, fp16, one otherwise idle T4, median of three passes) we timed zero-shot prompting for all 18 labels, with the question template of the paper extended to every label, up to the YES/NO score. One full prompt per label took 483~ms per record, against 32~ms for the Fixed probe in the same run (14.9 times; medians of 1,072 and 67~ms with one record per call). With the text placed before the question, the text can be run once and its key--value cache reused for every label. This took 223~ms (6.9 times; 278~ms per single record). It is another prompt: its AUROC on the timed records was 0.796, against 0.779 for the paper's template, both uncalibrated, and 0.867 for the Fixed probe. On 64 records its scores differed from those without the cache by 0.03 log-odds on average (at most 0.21). This is our own implementation, not a tuned serving system, which may be faster. The ratio falls with fewer labels, while the probe's time hardly depends on their number.

\paragraph{Direct timing of trained systems.} Table~\ref{tab:serve} was added later (exploratory). Every system was trained on fold 0 with its recipe from the main comparison (LoRA: Appendix~\ref{app:lora}) and scores all labels of a record in one pass. The clock covers tokenisation, the forward pass, the copy to the CPU, the linear heads, Platt calibration and the thresholds. In each batched pass the probe banks and the encoder were timed in a newly drawn random order, and single records in a fixed system order; LoRA, with trained adapters merged into the weights, was timed after them, because two 4B models do not fit on one T4. All systems of a dataset use the same records and batch size. The live probe probabilities differ from those on the cached features by less than 0.0005 on average. On GoEmotions the first batched pass was faster than the later ones for every probe bank (25.0~ms against 29.2 and 29.7~ms at full depth); on the other two datasets the passes agree within 4\%. The machine served one request at a time, so these times do not show latency under load.
\begin{table}[!htbp]
\centering
\caption{Direct timing of trained systems (fold 0, one otherwise idle T4, fp16 backbones), from raw records to calibrated probabilities and decisions for every label. ``ms'': wall time per record in batches (16; 2 for ECtHR), median over three passes over 512 test records (two passes over 64 for ECtHR). ``p50 / p95'': median and 95th percentile of the time for one record per call (ms; 200 records, 50 for ECtHR). LoRA was timed on GoEmotions only.}
\label{tab:serve}
\small\setlength{\tabcolsep}{4pt}
\begin{tabular}{lcccccc}
\toprule
 & \multicolumn{2}{c}{Main (11 labels)} & \multicolumn{2}{c}{GoEmotions (18)} & \multicolumn{2}{c}{ECtHR (8)} \\
\cmidrule(lr){2-3}\cmidrule(lr){4-5}\cmidrule(lr){6-7}
System & ms & p50 / p95 & ms & p50 / p95 & ms & p50 / p95 \\
\midrule
Probe bank, all heads at layer 18 & 53.4 & 43 / 104 & 14.7 & 39 / 41 & 552.3 & 678 / 1387 \\
Probe bank, all heads at layer 22 & 64.9 & 49 / 126 & 18.3 & 45 / 48 & 675.5 & 830 / 1696 \\
Probe bank, all heads at layer 25 & 73.7 & 54 / 145 & 20.4 & 49 / 51 & 762.3 & 943 / 1931 \\
Probe bank, all heads at layer 29 & 85.5 & 61 / 170 & 23.7 & 56 / 60 & 886.5 & 1104 / 2237 \\
Probe bank, all heads at layer 32 & 94.4 & 66 / 188 & 26.7 & 60 / 65 & 979.3 & 1216 / 2468 \\
Probe, Fixed (layer 36) & 106.1 & 73 / 211 & 29.2 & 67 / 71 & 1094.3 & 1365 / 2777 \\
Probe, Chosen & 106.3 & 76 / 211 & 30.3 & 70 / 74 & 1101.0 & 1360 / 2770 \\
ModernBERT, joint or multi-task & 6.1 & 18 / 22 & 1.5 & 18 / 20 & 70.8 & 43 / 99 \\
Qwen3-4B + LoRA, merged & -- & -- & 31.3 & 60 / 63 & -- & -- \\
\bottomrule
\end{tabular}
\end{table}

\FloatBarrier
\section{LoRA fine-tuning of the probed model}
\label{app:lora}
One model serves all 11 main-benchmark labels, so one forward pass scores every label, as for a probe bank. The frozen Qwen3-4B-Instruct-2507 gets LoRA adapters (rank 8, $\alpha = 16$, dropout 0.05) on the attention and MLP projections (q, k, v, o, gate, up and down) of every layer, and a linear layer with one output per label reads the final hidden state at the last token of the answer opener. The input is the probe's: the same chat prompt and opener, with the record clipped to the same 256 tokens. The loss is the mean binary cross-entropy over the observed record--label pairs of a batch, as for the joint encoder. Training runs two epochs with batch size 8, learning rate $10^{-4}$ for the adapters and $10^{-3}$ for the linear layer, with gradient checkpointing on one T4. Four times an epoch we compute the mean val AUROC over labels and keep the best checkpoint; Platt scaling and the F1 threshold are fitted on calib, and test is scored once. On the main benchmark the split digests match those of the probes in every fold. Training took 4,419 to 4,679~s per fold. Against the Chosen probe, LoRA was ahead by 0.017 [0.005, 0.028] with equal weight per source and by 0.017 [0.008, 0.026] without \texttt{obscene}; its PR-AUC was 0.898, its F1 0.843 ($+$0.054 [0.020, 0.088]) and its ECE 0.031 ($-$0.001 [$-$0.010, 0.009]). We tried no other recipe.

\paragraph{Follow-up runs.} The run above was added after the probe results were known. Before any further LoRA run started, we wrote down the follow-up runs below, the question each answers and, for the new datasets, the decision rule, with the recipe above untuned (seed 0 unless stated). The small-budget runs trained longer than planned, the serving time in Table~\ref{tab:quality_cost} is scaled rather than measured, and one fold of the run with AG News held out failed; all are described below. All ran on one T4, except the held-out-source runs below. Table~\ref{tab:lora_followup} collects the AUROCs.

\emph{Second seed (main benchmark).} Question, fixed before the run: does the advantage over the Chosen probe keep its sign in every fold? With seed 1 and otherwise the same run, LoRA reached $0.969 \pm 0.002$, ahead of the Chosen probe by 0.024 [0.013, 0.036] and in all five folds (by 0.018 to 0.033). Seed 1 minus seed 0 is $-$0.0016 (between $-$0.0023 and $-$0.0005 per fold). As planned, the seeds are reported side by side and not pooled; the headline number stays that of seed 0. Seed 1 was also ahead of the Fixed probe by 0.025 [0.015, 0.035] and of the joint encoder by 0.015 [0.004, 0.025], with an ECE of 0.029.

\emph{GoEmotions and irony.} Question, fixed before the run: is LoRA's mean test AUROC above the Chosen probe's? The main-benchmark advantage counts as replicated on a dataset only if the corrected 95\% interval of the paired difference (unadjusted) excludes zero there. ECtHR was not run: its 2,048-token inputs do not fit the T4 budget. One LoRA model serves all 18 GoEmotions labels; irony has one label. On GoEmotions LoRA reached $0.919 \pm 0.003$ against 0.888 for the Chosen probe, $+$0.032 [0.025, 0.038], so the advantage replicated there. It was also ahead of the multi-task ModernBERT by 0.035 [0.021, 0.048] and of the embeddings by 0.052 [0.048, 0.056], with an ECE of 0.013 (Chosen probe 0.013). On irony it reached $0.867 \pm 0.011$ against 0.853, $+$0.014 [$-$0.001, 0.029]: positive in all five folds, but the interval includes zero, so under the rule the advantage did not replicate on irony. It was ahead of the per-label ModernBERT by 0.036 [0.011, 0.061], and its ECE was 0.042 (Chosen probe 0.035).

\emph{Small label budgets (main benchmark).} Question, fixed before the run: is the Fixed probe still ahead of LoRA at 48 labels? One LoRA model per label was trained at 48 and 192 labels on the first valid draw per label, budget and fold, rebuilt from the seed that the per-label ModernBERT comparison used (Section~\ref{sec:budget}), for the same nine labels and five folds. The plan gave two epochs for every run. Two epochs over the roughly 29 training records of a 48-label draw are only 8 steps, so we departed from it and, as for the encoder, lengthened training to at least 200 optimiser steps (about 50 epochs at 48 labels and 14 at 192), with a linear schedule warmed up over 6\% of the steps and eight val checks spread evenly over the run, the best one kept. At 48 labels the Fixed probe stayed ahead of LoRA, 0.921 against 0.912, in all five folds; at 192 labels LoRA was ahead, 0.943 against 0.938, and the Fixed probe led in one fold. LoRA was ahead of the per-label ModernBERT by 0.096 at 48 labels and 0.064 at 192; calibrated zero-shot prompting, which uses only the calib share, reached 0.914 on these draws at both budgets. LoRA's ECE was 0.149 and 0.068 (Fixed probe 0.141 and 0.069). As for the encoder, we give no intervals.

\emph{Serving time.} As planned, the adapters were merged into the weights and the model timed exactly as the other backbones (three samples of 512 main-benchmark texts, batch size 16, fp16, one T4; Appendix~\ref{app:baselines}), in one session together with the frozen full-depth probe pass as a control, on the same token IDs and batches, in the same order. Per text, the probe pass took 106.6~ms, the LoRA model with separate adapter modules 124.0~ms and the merged model (with its linear output layer) 111.5~ms; the merged model's time over the probe's was 1.144, 0.992 and 1.016 on the three samples and 1.046 (about 1.05) for the means. The plan was to put the measured time in Table~\ref{tab:quality_cost}. That session's probe time differs from the table's (112.3~ms), so the table instead gives LoRA $112.3 \times 1.046 = 117.5$~ms. The adapters timed were untrained; their values do not change the computation, and trained adapters gave a similar ratio on GoEmotions (1.07; Table~\ref{tab:serve}).

\begin{table}[!htbp]
\centering
\caption{LoRA runs (exploratory). The main-benchmark run with seed 0 is the original one; the questions of all other runs were fixed before they started. Mean test AUROC over heads and five folds; Chosen and Fixed are the probes. Budget rows: first valid draw per label and fold, nine labels, the encoder's draws; ``Fixed ahead'' counts the folds in which the Fixed probe's mean is above LoRA's.}
\label{tab:lora_followup}
\small\setlength{\tabcolsep}{4pt}
\begin{tabular}{lcccccl}
\toprule
Run & LoRA & Chosen & Fixed & bge-large & ModernBERT & LoRA $-$ Chosen \\
\midrule
Main, seed 0 & 0.971 & 0.945 & 0.944 & 0.936 & 0.955 (joint) & $+0.026$ [$0.014$, $0.038$] \\
Main, seed 1 & 0.969 & 0.945 & 0.944 & 0.936 & 0.955 (joint) & $+0.024$ [$0.013$, $0.036$] \\
GoEmotions (18 heads) & 0.919 & 0.888 & 0.888 & 0.867 & 0.885 (multi-task) & $+0.032$ [$0.025$, $0.038$] \\
Irony (1 head) & 0.867 & 0.853 & 0.842 & 0.763 & 0.830 (per label) & $+0.014$ [$-0.001$, $0.029$] \\
\midrule
 & & & & & & Fixed ahead \\
48 labels & 0.912 & 0.881 & 0.921 & 0.899 & 0.817 (per label) & 5 of 5 folds \\
192 labels & 0.943 & 0.930 & 0.938 & 0.928 & 0.879 (per label) & 1 of 5 folds \\
\bottomrule
\end{tabular}
\end{table}

\emph{A new label on adapted states.} Question, as fixed before the run: does adapting the model to some labels help or hurt a probe for a label it was not trained on? For each source in turn, LoRA was trained with the same recipe on the other four sources' labels only, and the Fixed probe was fitted on the adapted model's states for the held-out source's labels, against the Fixed probe on the frozen model (same folds, split digests checked). Difference in mean test AUROC over the held-out source's labels (adapted minus frozen, corrected 95\% intervals): SMS $-0.000$ [$-0.001$, $0.001$], Enron $-0.000$ [$-0.003$, $0.003$], AG News $+0.000$ [$-0.004$, $0.005$], SST-2 $-0.004$ [$-0.018$, $0.010$] and Civil Comments $-0.009$ [$-0.027$, $0.010$]; the only label whose interval excludes zero is \emph{toxic}, $-0.007$ [$-0.013$, $-0.001$] (not adjusted for multiplicity). AG News has four folds: the run for fold~0 failed on a model download and was not repeated; its interval is computed as for the others from the four available paired differences (1/4 in place of 1/5 in the variance factor, a $t$ quantile with 3 degrees of freedom, test-to-train ratio 0.358 as in the main benchmark; an approximation for this two-stage transfer). We found no significant benefit from adapting: no source-level interval excludes zero, and the loss on \emph{toxic} is an unadjusted exploratory signal. These runs test transfer to unseen sources, not a new label within an adaptation source. These runs used RTX 3090 GPUs (24~GB).

\FloatBarrier
\section{Study history}
\label{app:history}
The evaluation as a whole was iterative. The Fixed probe, the joint and small-budget encoders, the TF-IDF refit on the probe's prefix, the layer-and-pooling ablation, the calibration-map comparison, the shared depth cap (on GoEmotions and ECtHR later than on the main benchmark, with the same rule), the two controls that apply the shared rule's tolerance to each head, the resampling check of the depth rules, the breakdown of the small-budget results by label and source, the calibration maps at small budgets, the small-budget test on two new datasets (planned before its runs, Appendix~\ref{app:draws}), the use of the whole small budget for calibration, the small-budget tie-breaking controls, the class-aware splits and the nested choice of $C$ at 48 labels, the fixed and cross-validated layers at small budgets, the timing of zero-shot prompting, the direct timings of trained systems, the Qwen4 backbone and the LoRA fine-tuning (added after the original probe comparisons; its follow-up questions were written down before those runs, with departures reported in Appendix~\ref{app:lora}) and the prompt-wording ablation (plan and later amendments in Appendix~\ref{app:prompt}) were added after earlier results, all but the test on new datasets on the same or overlapping records, so their comparisons are exploratory unless Table~\ref{tab:design} says otherwise; the four primary contrasts are a reporting family, not a preregistered one.

The Fixed probe was added after an earlier single-split run, in which the chosen video heads did poorly on test; its layer and pooling were fixed before the five-fold runs reported here, but the earlier test records are among the records of these folds, so comparisons between the Fixed and the Chosen probe are exploratory, except for the planned replication on two new datasets (Table~\ref{tab:design}). The label sets of GoEmotions and ECtHR were defined by prevalence in the whole sample (Section~\ref{sec:setup}).

Some analyses that support no claim of this paper were run and are not reported here: the rest of the earlier single-split run (Qwen3-8B and Qwen3-VL-8B, a validation-size study, calibration maps and an unmatched encoder learning curve; archived in the code repository), a single-label early-exit pilot on SST-2 with its own split and prompt, and a post hoc count of false alerts on GoEmotions.

\begin{table}[!htbp]
\centering
\caption{Reporting categories. These are reporting categories, not a preregistered analysis plan; the text above describes how the study developed.}
\label{tab:design}
\small
\begin{tabular}{@{}p{0.2\linewidth}p{0.76\linewidth}@{}}
\toprule
Category & Comparisons \\
\midrule
Primary & The four main-benchmark AUROC contrasts of the Chosen probe against the tuned TF-IDF, zero-shot prompting, bge-large and the per-source (multi-task) encoder; Holm-adjusted $p$-values. \\
Secondary & Other comparisons on the five folds not listed below; unadjusted intervals. \\
Planned replication & Small label budgets on TREC and TweetEval emotion: Fixed against Chosen probe and against bge-large at 48 labels, rule fixed before the runs; descriptive, no intervals. \\
Exploratory & Every other comparison involving the Fixed probe, including those with the Chosen probe; all video results; the joint and small-budget encoders; the TF-IDF refit on the probe's prefix; the layer-and-pooling ablation; the calibration-map comparison; the use of the whole small budget for calibration (zero-shot prompting, the Fixed probe and the embeddings), also on the replication datasets; the tie-breaking controls, the class-aware splits and the fixed and cross-validated layers at small budgets; the timing of zero-shot prompting; the shared depth cap, its controls, their resampling check, the bank-level counts and their F1 and proper scores; raw against Platt-scaled probabilities; the direct timings of trained systems; the fitting times of new heads; ICL; the Qwen4 backbone; the small-budget and shared-depth checks on Granite; LoRA fine-tuning of Qwen3-4B; the prompt-wording ablation; the safety datasets and guard model. \\
\bottomrule
\end{tabular}
\end{table}

\FloatBarrier
\section{Folds and near-duplicate detection}
\label{app:folds}
Near-duplicates are found by MinHash estimates of Jaccard similarity over word shingles within a source (at least 0.7 over 3-shingles, plus substring containment for the short SMS and SST-2 texts, on the main benchmark; at least 0.8 on the three further datasets). Detection is approximate: MinHash candidates are joined into connected components without exact verification, so similar pairs can be missed and a group can join less similar records. In the main benchmark 248 records fall into 107 multi-record groups, almost all in SST-2, Enron and SMS. Groups are ordered by a hash of their identifier and dealt in turn to the five test folds, and the remaining (non-test) groups of each fold are divided among train, val and calib with relative weights 60:13:13, that is, about 70\%, 15\% and 15\% of the non-test records (within each class for images and video). A released script checks that the test folds are disjoint and cover every record and that no group spans two roles. On the video subset each fold has 216 to 232 train, 42 to 55 val, 47 to 53 calib and 79 to 87 test clips. The released group file and dataset builders define the splits.

\FloatBarrier
\section{Details of the selection rule}
\label{app:selection}
The bootstrap draws 300 resamples of val records (200 in the label-budget runs of Section~\ref{sec:budget}; seed 0; resamples that lack one class are redrawn) and takes the 2.5th percentile of the paired $\Delta$AUROC values as the lower bound, that is, the lower end of the two-sided 95\% percentile interval, not a one-sided 5th percentile. Across poolings the rule is lexicographic: the highest val AUROC rounded to $10^{-4}$ wins, then the shallower layer; poolings are visited in the order last, mean, last+mean, and a later pooling replaces the current best only if it is strictly better under this order (higher rounded AUROC, or equal rounded AUROC at a shallower layer), so an exact tie on rounded val AUROC and layer goes to \emph{last}, then \emph{mean}. This order is a fixed convention, not a quality or cost ranking (last and mean cost the same forward pass).

\FloatBarrier
\section{Search spaces and input}
\label{app:search}
\begin{table}[!htbp]
\centering
\caption{Choices each method makes on validation data in the main comparisons, and the input it reads. $C$ grids: seven values $10^{-5}$ to 10 for the logistic heads. ModernBERT: the default recipe; the two further schedules at 48 and 192 labels evaluate 15 to 20 epochs (Appendix~\ref{app:baselines}).}
\label{tab:search}
\small
\begin{tabular}{lll}
\toprule
Method & Chosen on val & Input read \\
\midrule
Probe, Chosen & up to 6 layers $\times$ 3 poolings $\times$ 7 $C$ (bootstrap rule) & as the probed model \\
Probe, Fixed & 7 $C$ & as the probed model \\
bge-large + head & 7 $C$ & 512 tokens \\
CLIP probe & 7 $C$ & image, or 8 frames \\
TF-IDF, basic & 4 $C$ & whole input \\
TF-IDF, tuned & 5 $C$ $\times$ 2 class weightings & whole input \\
ModernBERT & best of up to 8 epochs (default recipe) & 256 tokens (2,048 ECtHR) \\
Zero-shot & none (one authored question per label) & as the probed model \\
ICL & none ($k \in \{8, 32\}$, three draws) & demonstrations cut to 60 words \\
Qwen3-4B + LoRA & best of 8 checkpoints by mean val AUROC & as the probed model \\
\bottomrule
\end{tabular}
\end{table}
The probed model reads up to 256 tokens on the main benchmark, GoEmotions and irony and 2,048 on ECtHR; on the three safety datasets it reads up to 512 (Appendix~\ref{app:safety}).

\FloatBarrier
\section{Prompts}
\label{app:prompts}
In the five-fold text evaluation, except in the prompt ablation (Appendix~\ref{app:prompt}), every probe prompt and every prompt of the zero-shot baseline contains an instruction or question, a blank line, the line \texttt{Text:} and the record's text. Probe prompts: ``Read the following text and classify it.'', ``Read the following comment and classify the emotions it expresses.'' (GoEmotions), ``Read the facts of this court case and classify it.'' (ECtHR), ``Read the following tweet and classify it.'' (irony and TweetEval emotion), ``Read the following question and classify it.'' (TREC), ``Read the following conversation and classify it.'' (BeaverTails; ToxicChat and AEGIS~2.0 use the main benchmark's), ``Look at the image and classify it.'' and ``Watch the video and classify the action.'', each followed by the answer opener \texttt{\{"label": "}. Zero-shot prompts ask one YES/NO question per label, followed by ``Answer YES or NO.'' and the opener \texttt{\{"answer": "}; for example ``Is this comment toxic (rude, disrespectful or unreasonable)?'', ``Does this comment express admiration?'', ``Is this tweet ironic?'', ``Is this question asking for a place?'' and ``Is this a photo of a cat?''. In-context prompts begin with ``Here are labelled examples.'', list the demonstrations as ``Text: \ldots'' and ``Answer: YES'' or ``NO'', then give the label's zero-shot question for the new text.

\FloatBarrier
\section{Compute and reproduction}
\label{app:compute}
All GPU work except the Qwen4 extraction (Appendix~\ref{app:qwen4}) and the held-out-source LoRA runs ran on NVIDIA T4 GPUs (16~GB); the held-out-source runs (Appendix~\ref{app:lora}) took 52,604 GPU-seconds on RTX 3090 GPUs (24~GB).
 For the standard prompt, one extraction per dataset and backbone stores the hidden states at all candidate layers, the zero-shot scores for every record--label pair that has a zero-shot question and, for images and video, the CLIP embeddings; the sentence embeddings are stored separately. Every probe, TF-IDF, embedding and zero-shot result of the fold evaluation, including the label-budget curve, then comes from refitting on a CPU.

\paragraph{GPU time.} Each item is separate from the others; the safety runs are not listed, and the main-benchmark, Granite and vision extractions come from the earlier run.
\begin{itemize}\setlength{\itemsep}{1pt}\setlength{\parskip}{0pt}
  \item Fold evaluation (extraction for the three further datasets, the bge-large embeddings, the original ModernBERT fine-tuning, in-context learning and the backbone timings): 381 minutes of wall-clock time on two T4s. The two further encoder schedules at small budgets took about an hour more.
  \item LoRA training over the five folds: 22,899 GPU-seconds (about 382 T4-minutes), run on two T4s. The follow-up runs (Appendix~\ref{app:lora}): 67,918 GPU-seconds of training (about 1,132 T4-minutes: second seed 22,657, GoEmotions 4,479, irony 3,575, small budgets 37,207) plus 526~s for the timing.
  \item Prompt-wording re-extractions (Appendix~\ref{app:prompt}; 10 single-pass arms, the three-pass average reusing three of them, 8,960 texts at 71 to 84~ms per text on a Kaggle T4): approximately 6,900 GPU-seconds (about 115 T4-minutes).
  \item Direct timing of trained systems (Table~\ref{tab:serve}): 82 minutes of wall-clock time on two T4s. The training jobs on fold 0 (2,547~s for the three encoders and 1,196~s for LoRA, each including calibration) ran on both GPUs in parallel, and the timing itself ran on one otherwise idle T4.
  \item Timing of zero-shot prompting: 26 minutes of wall-clock time on a machine with two T4s, one of them used, including set-up.
  \item The Qwen4 machine was rented for 86 minutes.
\end{itemize}

\paragraph{Versions and checks.} The main CPU analyses used one library version, with later releases for AEGIS~2.0 and the Qwen4 depth cap. CPU files (\texttt{folds\_*}, \texttt{budget\_*}) record the version and commit. GPU scripts log encoder, ICL and timing settings. Two scripts generate fold means, paired differences, intervals and the main tables in Appendices~\ref{app:draws}--\ref{app:ablation}. The summary script excludes dataset statistics and earlier runs. It checks folds and tasks against stored results for the main comparisons and repeated controls.

Scripts verify that each dataset's five test folds partition its records and that no group spans roles. Across all five folds of the four text datasets, reconstructed encoder splits match probe records by role, and stored test sizes and base rates agree per label. For full supervision, the record match applies only to the reconstructed splits because the encoder runs saved no record lists. ECtHR grouping now reproduces the probe split deterministically and matches stored encoder test sizes and base rates. Previously, Python's hash seed selected one of two layouts. Selection uses the 2.5th percentile of paired differences as the lower bound (300 bootstrap resamples of val records, 200 for the budget curve, seed 0, margin 0.005). Scripts, group files and per-head results are available at~\url{https://github.com/viveksinghUB/probehead} (commit \texttt{cd619ae}).

\FloatBarrier
\section{Why the answer-token state}
\label{app:readout}
For a prompt asking for YES or NO, such as the zero-shot prompts of Appendix~\ref{app:prompts}, the model's YES-minus-NO logit gap is linear in the \emph{normalised} final state: with $\vh_L$ the final residual state, $\mathrm{norm}$ the final normalisation, unembedding rows $\vw_{\text{YES}}, \vw_{\text{NO}}$ and logit scale $s$,
\begin{equation}
P(\text{YES} \mid \text{YES or NO}) = \sigma\big((\vw_{\text{YES}} - \vw_{\text{NO}})^\top \mathrm{norm}(\vh_L) / s\big),
\label{eq:yesno}
\end{equation}
where $s = 1$ for Qwen and Granite divides its logits by a fixed scale. The logit gap inside $\sigma$ is linear in $\mathrm{norm}(\vh_L)$.

We checked this identity against generation for six model--benchmark evaluations of an earlier single-split run, which cover four Qwen checkpoints: on 16 test items per evaluation, the read-out and the model's own probability differ by less than 0.004 (the largest difference for Qwen3-4B is 0.000302). The check uses the generation path (the model's ordinary forward pass, which returns its output logits), not the feature-extraction path (the pass that caches the states $\vh_\ell$ for the heads), and was not run for Granite or Qwen4. A learned head is motivated by this identity but is not the same function: it reads the unnormalised state, is fitted to the label of interest and may read an earlier layer.

\FloatBarrier
\section{Fitting Platt scaling}
\label{app:platt}
Platt scaling uses smoothed targets $(N_+ + 1)/(N_+ + 2)$ for positive and $1/(N_- + 2)$ for negative calib records, where $N_+$ and $N_-$ are the numbers of positive and negative records in calib, so that separable calib data cannot drive the slope to infinity. We fit it by damped Newton steps from the base-rate model with a backtracking line search, in the spirit of \citet{lin2007platt}, because the undamped fit is not safe (Appendix~\ref{app:ablation}). Two fallbacks exist. If the calib scores are all equal (or collapse to one value after rescaling), the map returns the calib prevalence for every input, which discards any ranking on later data. If the scores vary but the fitted slope is not positive, the slope is replaced by a tiny positive value ($10^{-6}$ on standardised scores) and the intercept by the log-odds of the calib prevalence, which keeps the head's ranking.

\end{document}